%% file: main.tex
\documentclass[outline]{metastyle}

\usepackage[numbers,sort&compress,square]{natbib}
\usepackage{multirow}
\usepackage{mathrsfs}
\usepackage{textcomp}
\usepackage{tikz}
\usepackage{fancyhdr}

\renewcommand{\headrulewidth}{0.4pt}
\renewcommand{\headrule}{\hbox to\headwidth{\color{msaccent!25}\leaders\hrule height \headrulewidth\hfill}}
\fancypagestyle{plain}{\fancyhf{}\fancyfoot[C]{\footnotesize\sffamily\color{gray!80}\thepage}\renewcommand{\headrulewidth}{0pt}}

\logo{%
  \begin{tikzpicture}[baseline=-0.5ex]
    \node[draw=msaccent, line width=0.8pt, fill=msboxbg, rounded corners=3pt,
          inner xsep=8pt, inner ysep=3.5pt, font=\sffamily\bfseries\footnotesize,
          text=msaccent] {%
      \textcolor{msteal}{\rule[0.25ex]{4.5pt}{4.5pt}}\hspace{5pt}WaterCraft\hspace{4pt}\textcolor{msaccent!35}{|}\hspace{4pt}Technical Report%
    };
  \end{tikzpicture}%
}

\title{WaterCraft: Proprioceptive Fluid-Field Inference Enables Autonomous Marine Navigation}

\author[1,4]{Runwei Guan}
\author[5]{Di Tian}
\author[3]{Xiaoyu Sun}
\author[1]{Shaofeng Liang}
\author[14]{Xiaolou Sun}
\author[15]{Francis Liang}
\author[9]{Yixuan Pan}
\author[5]{Hongqing Lu}
\author[9]{Zixu Han}
\author[9]{Hongyi Li}
\author[9]{Fengyu Luo}
\author[6]{Xiaobin Li}
\author[10]{Zhongliang Guo}
\author[4]{Dongming Wu}
\author[16]{Daizong Liu}
\author[11]{Shanliang Yao}
\author[12]{Xiaohui Zhu}
\author[17]{Hongde Qin}
\author[2]{Ryan Wen Liu}
\author[3]{Liye Zhang}
\author[7]{Chun Pong Lau}
\author[8]{Henghui Ding}
\author[4]{Xiangyu Yue}
\author[1,13]{Hui Xiong}

\affiliation[1]{HKUST (Guangzhou)}
\affiliation[2]{School of Marine Science \& Technology, WHUT}
\affiliation[3]{SDUST}
\affiliation[4]{Multimedia Lab, CUHK}
\affiliation[5]{School of Transportation Science \& Engineering, HIT}
\affiliation[6]{School of Navigation, WHUT}
\affiliation[7]{CityUHK}
\affiliation[8]{Fudan University}
\affiliation[9]{School of Civil Engineering, HIT}
\affiliation[10]{University of Aberdeen}
\affiliation[11]{Yancheng Institute of Technology}
\affiliation[12]{XJTLU}
\affiliation[13]{HKUST}
\affiliation[14]{Cainiao Logistics Robotics, Alibaba}
\affiliation[15]{Faculty of Computing, HIT}
\affiliation[16]{Wuhan University}
\affiliation[17]{Harbin Engineering University}

\abstract{Autonomous surface vessels support environmental monitoring and maritime operations, yet reliable autonomy at the air-water interface remains elusive. Whereas terrestrial and vision-language policies assume a rigid no-slip ground, underactuated vessels drift across unseen currents, wind and waves amid glare, darkness and fog, leaving real-time control without flow sensors unresolved. Here we show that a vessel can infer effective currents and residual wind-wave wrenches directly from thrust-to-motion residuals for autonomous marine navigation. WaterCraft integrates degradation-aware perception, timescale-separated physical memory and proprioceptive fluid inference to decouple calm-water intent from drift compensation under closed-loop reinforcement learning. We introduce USVDrive, a dual-domain benchmark of 17,181 simulated and real-world trajectories, on which WaterCraft outperforms real-time driving, vision-language, latent-action and modular baselines across all task regimes. On real-waterway recordings lacking flow or depth sensors, including multi-vessel encounters, WaterCraft transfers zero-shot, whereas ablating fluid inference raises trajectory error by 147\%. Frontier cloud models generalize visually yet fail stabilization owing to uncalibrated propulsion and multi-second latencies, whereas WaterCraft learns emergent up-current crabbing in storm cross-flows and runs in 12 to 16 ms on an embedded Jetson AGX Orin 64GB module. These findings show that autonomy in deformable media requires coupling perception and control to fluid physics rather than scaling rigid-ground models alone.}

\date{December 2026}
\metadata[Project \& Code]{Coming soon upon public release}
\metadata[USVDrive v1.0 Dataset]{Coming soon upon public release}
\begin{document}
\maketitle
\thispagestyle{plain}

\input{sections/01_introduction}
\input{sections/02_benchmark}
\input{sections/03_method}
\input{sections/04_experiments}
\input{sections/05_discussion}

\clearpage
\bibliographystyle{unsrtnat}
\bibliography{references}

\input{sections/06_appendix}

\end{document}

%% file: sections/01_introduction.tex
\section{Introduction}
\label{sec:intro}

Autonomous surface vessels are increasingly vital for ocean observation, environmental monitoring, offshore inspection and maritime logistics~\cite{zhang2021system,masmitja2023dynamic,skaugset2025autonomous,zhao2025intelligent,wang2026self,win2026albatross}. Yet autonomous navigation at the air-water interface remains far less mature than terrestrial autonomy. On land, wheeled and legged vehicles interact with rigid, static substrates without continuous background advection, so heading aligns closely with velocity and perception operates relative to a stationary ground plane. On water, by contrast, an underactuated surface vessel moves within coupled, time-varying fluid force fields comprising subsurface currents, wind gusts and surface waves~\cite{fossen2021handbook,foltz2026hurricane}. Because twin-thruster vessels lack direct lateral propulsion, holding a course across a cross-current requires angling the bow into the flow, continuously decoupling heading from ground-track trajectory~\cite{fossen2015tcst}. Simultaneously, wave-induced roll, pitch and heave destabilize onboard cameras and lidar amid sun glare, darkness and fog.

Recent advances in visuomotor imitation~\cite{shafiullah2022bet,zhao2023act,chi2024diffusion}, generalist vision-language-action (VLA) policies~\cite{brohan2023rt2,openx2024icra,ghosh2024octo,kim2024openvla,kim2025openvlaoft,rss2025_avisionlanguagea,shukor2025smolvla,bu2025univla}, end-to-end three-dimensional driving planners~\cite{liu2023bevfusion,chitta2023transfuser,tian2024drivevlm,liao2025diffusiondrive,zhou2026opendrivevla} and latent world-action models~\cite{ye2026world,xia2026drivelaw,wang2026vlaworld} have delivered strong generalization across structured terrestrial benchmarks. Meanwhile, frontier cloud foundation models show broad semantic reasoning, early underwater VLA efforts have begun scaling simulated marine manipulation~\cite{gu2025usim}, and recent surface-vessel language studies pair semantic waypoint selection with decoupled low-level controllers or model-based reinforcement learning~\cite{jin2025unmanned,lin2026language,wu2026rivervln,buchholz2026world}. However, existing paradigms either inherit rigid-ground assumptions or sever semantic planning from vessel hydrodynamics. Multi-view and three-dimensional driving planners project observations onto a flat static ground plane and treat geometric trajectories as directly executable without sideslip. Discrete or noise-initialized visuomotor decoders generate high-frequency thrust oscillations that accelerate actuator wear and propeller cavitation. Generic latent models devote capacity to unpredictable surface reflections while remaining blind to invisible subsurface currents. Cloud foundation models, in turn, lack calibrated propulsion dynamics and incur multi-second latencies that exceed wave and cross-current disturbance timescales.

Studies of stratospheric balloon flight~\cite{bellemare2020autonomous}, swimming in vortical and chemical flows~\cite{jiao2025sensing,xiong2025chemotactic}, peripheral underwater sensing~\cite{deldottore2026peripheral} and anti-disturbance marine control~\cite{fossen2015tcst,zhao2026domain} show that fluid navigation demands local flow awareness rather than imperfect global forecasts. In marine robotics, however, direct flow measurement typically relies on acoustic Doppler current profilers (ADCPs), anemometers or specialized bioinspired flow-sensor arrays~\cite{park2026bioinspired}, hardware absent from most compact, low-cost surface vessels. Compounding this gap, existing real-world maritime multimodal datasets focus on passive obstacle segmentation, radar perception, harbour tracking, text-guided visual grounding and waterway scene captioning~\cite{bovcon2019mastr1325,cheng2021usvinland,chung2023pohangcanal,zust2023lars,yao2024waterscenes,guan2025watervg,guan2025nanomvg,guan2026dayu,wang2026multimodal,dalhaug2026maritime} rather than paired language, perception, hydrodynamics and closed-loop control across changing sea states. Whether an underactuated vessel without flow sensors can infer effective fluid disturbances from hull motion alone, withstand optical degradation and bridge the simulation-to-reality gap in real time therefore remains an open scientific question.

\begin{figure}[t]
\centering
\includegraphics[width=\textwidth]{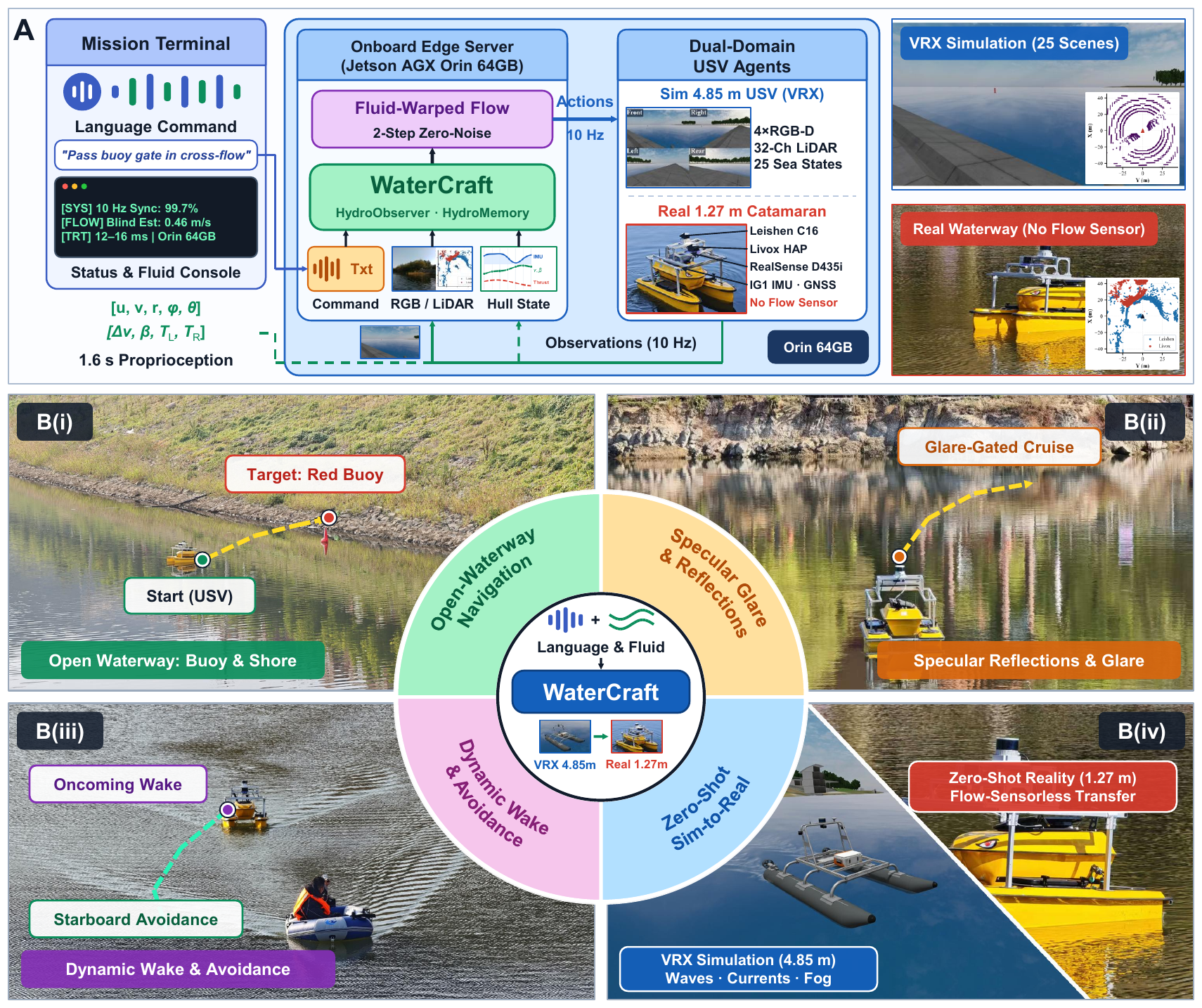}
\caption{\textbf{WaterCraft fluid-coupled autonomy framework and dual-domain maritime evaluation.} \textbf{A}, Onboard-ready autonomy pipeline combining natural-language commands, RGB and gravity-leveled lidar perception and 1.6 s hull thrust-to-motion proprioception across a simulated 4.85 m vessel (25 sea-state scenarios), a flow-sensorless 1.27 m real inland-lake catamaran and embedded NVIDIA Jetson AGX Orin 64GB profiling. \textbf{B}, Representative maritime regimes spanning open-waterway transit (\textbf{B(i)}), specular sun-glare gating (\textbf{B(ii)}), oncoming wake and starboard avoidance (\textbf{B(iii)}) and zero-shot flow-sensorless transfer from simulation to real-waterway recordings (\textbf{B(iv)}).}
\label{fig:system_overview}
\end{figure}

To address this question, we draw on hydrodynamic proprioception, analogous to experienced mariners reading unseen currents through helm response and to privileged proprioceptive adaptation and perceptive fusion in rough-terrain legged locomotion~\cite{lee2020learning,kumar2021rma,miki2022learning}. First, we establish USVDrive, a dual-domain benchmark integrating multi-sea-state hydrodynamic simulation in Virtual RobotX~\cite{bingham2019toward} with field trajectories recorded by a compact inland-lake vessel lacking current, wind and depth sensors under strict zero-leakage protocols. Second, we introduce WaterCraft (Fig.~\ref{fig:system_overview}), a fluid-coupled surface autonomy framework uniting gravity-aligned, degradation-gated perception with causal proprioceptive inference of effective drift currents and residual wind-wave wrenches from short-horizon thrust-to-motion residuals. Trained via privileged flow-sensor dropout and hydrodynamic self-supervision, WaterCraft incorporates timescale-separated physical memory that retains persistent currents while rejecting transient gusts and glare-corrupted observations. Its flow-adapted controller decouples calm-water intent from feedforward drift compensation and is refined through closed-loop hydrodynamic reinforcement learning (RL) under a crab-angle-exempt maritime objective. Benchmarking WaterCraft across six autonomy paradigms, physics probes, multi-second optical blackouts, few-shot adaptation, 0.5 B to 8.0 B backbone scaling and embedded NVIDIA Jetson AGX Orin 64GB profiling establishes a physically grounded foundation for real-time navigation across uncertain fluid interfaces.

\paragraph{Summary of Contributions.}
Our core technical and empirical contributions span four coupled layers:
\begin{itemize}
  \item \textbf{USVDrive v1.0 Dual-Domain Benchmark (Section~\ref{sec:benchmark})}: 17,181 synchronized 10 Hz multimodal trajectories (9.10M frames, 17 task categories, 16,121 unique natural-language instructions) pairing 25 Virtual RobotX hydrodynamic sea states with 88 flow-sensorless, depth-free real catamaran voyages including 10 held-out second-waterway multi-vessel COLREGs encounters (Group E), governed by five zero-leakage protocols and the 84,632-window HydroArena closed-loop testbed.
  \item \textbf{Proprioceptive Fluid Inference and Timescale-Separated Memory (Section~\ref{sec:method})}: Wave-leveled lidar perception with 11-dimensional optical and glare gating, HydroFieldObserver inferring unseen currents and wind-wave wrenches purely from 1.6 s thrust-to-motion residuals, and geo-fixed HydroMemory separating 41.1 s currents from 7.0 s wind gusts with 100.0\% glare-blackout rejection (+0.59 ms overhead).
  \item \textbf{Fluid-Warped Two-Step Flow Control and ReinFlow-GRPO (Section~\ref{sec:method})}: Replacing isotropic Gaussian noise with kinematically and hydrodynamically warped maneuver anchors bridged in two deterministic zero-noise DiT steps, refined online via closed-loop ReinFlow-GRPO under a crab-angle-exempt Maritime Surface Driving Score (MSDS).
  \item \textbf{Comprehensive 54-Configuration Validation and 62 to 83 Hz Edge Autonomy (Section~\ref{sec:experiments})}: Sweeping all 11 Sea-OOD tasks in closed-loop storm safety, enabling strict zero-shot transfer onto single-boat patrols and multi-vessel COLREGs encounters, exposing the physical causality wall of frontier cloud models and running in 12 to 16 ms on an embedded NVIDIA Jetson AGX Orin 64GB module.
\end{itemize}

%% file: sections/02_benchmark.tex
\section{USVDrive Dual-Domain Benchmark}
\label{sec:benchmark}

\begin{figure}[t]
\centering
\includegraphics[width=\textwidth]{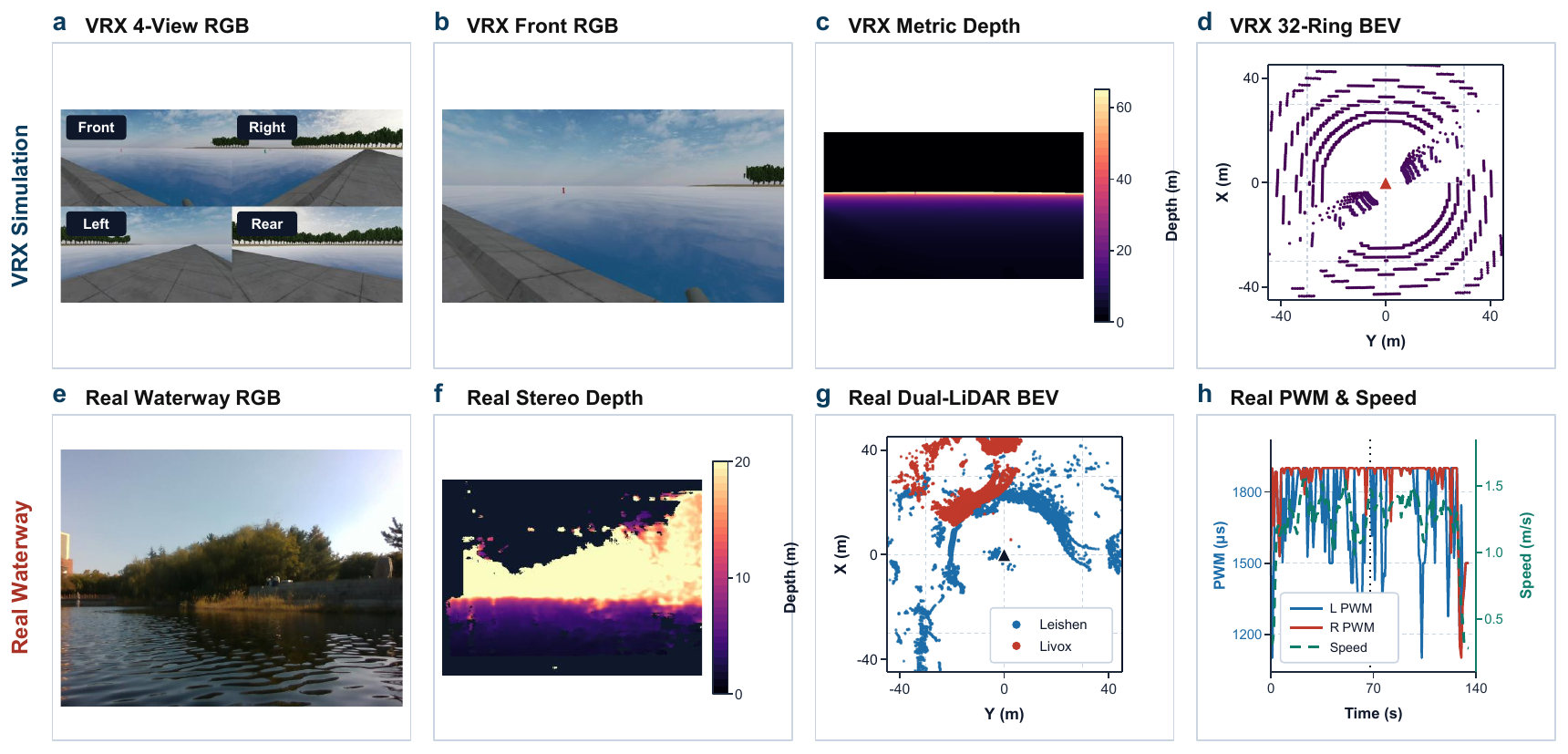}
\caption{\textbf{Synchronized multimodal observations in USVDrive v1.0.} \textbf{a} to \textbf{d}, Simulated 4.85 m WAM-V four-view RGB (\textbf{a}), front RGB (\textbf{b}), metric depth (\textbf{c}) and 32-ring lidar bird-eye view (\textbf{d}). \textbf{e} to \textbf{h}, Real 1.27 m inland-lake catamaran forward RGB (\textbf{e}), stereo depth showing near-bow water dropout (\textbf{f}), fused dual-lidar bird-eye view (\textbf{g}, Leishen blue circles and Livox red circles) and twin-thruster PWM (blue and red solid lines) with groundspeed telemetry (dashed green line, \textbf{h}).}
\label{edfig:usvdrive_plate}
\end{figure}

\begin{figure}[t]
\centering
\includegraphics[width=\textwidth]{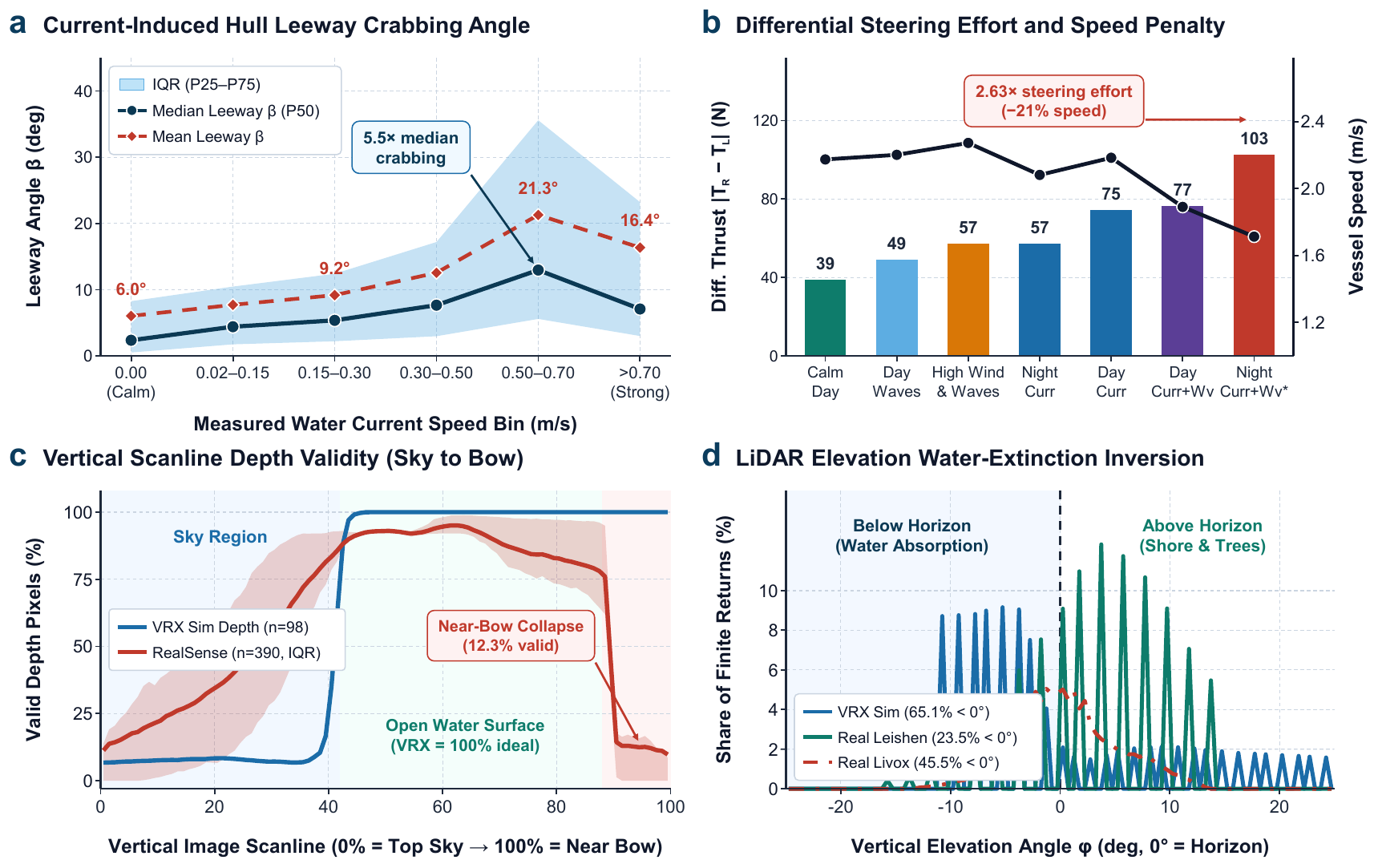}
\caption{\textbf{Hydrodynamic forcing and real-water sensor physics in USVDrive v1.0.} \textbf{a}, Median (solid navy circles), mean (dashed red diamonds) and interquartile range (shaded blue band) hull leeway crabbing angle across water current bins, reaching a 5.5-fold median amplification. \textbf{b}, Differential steering thrust (bars) rises 2.63 times under compound currents and waves while vessel speed (solid black circles) drops by 21\%. \textbf{c}, Vertical scanline depth validity in simulation ($n = 98$, blue curve) versus real stereo sensing ($n = 390$, red curve with shaded interquartile band) showing 12.3\% near-bow collapse. \textbf{d}, Lidar vertical elevation distribution illustrating water-surface absorption inversion between simulation (blue) and real Leishen (teal) and Livox (dot-dashed red) returns.}
\label{edfig:usvdrive_physics}
\end{figure}

USVDrive v1.0 contains 17,181 synchronized multimodal trajectories totaling 9,100,578 frames at 10 Hz across 17 task categories and 16,121 unique natural-language instructions totaling 399,073 words (Figs.~\ref{edfig:usvdrive_plate} and~\ref{edfig:usvdrive_physics} and Figs.~\ref{fig:si_scene_gallery} to~\ref{fig:si_prompts}). The simulation pillar provides 17,093 clean trajectories (9,053,061 frames, 251.11 h) across 12 task categories and 25 physically homogeneous Virtual RobotX scenarios: 6,997 base channel control runs across seven sea states, 6,896 long-horizon navigation missions spanning nine task groups (N1 to N8 plus storm forcing) and 3,200 quantitative unit and composite maneuvers. Among them, 1,560 navigation episodes carry 3,880 sub-phase annotations across 17 maritime phases, while language instructions span nine syntactic action families and 17 maritime semantic concepts (mean 23.3 words). The field pillar comprises 88 real-world trajectories (47,517 frames, 4.66 km total voyage) recorded by the identical 1.27 m flow-sensorless catamaran across five operational groups: 78 enclosed inland-lake trajectories (59 shoreline and glare navigation runs, 10 multi-leg patrols up to 242 m, seven short maneuvers and two precision turn-and-stop maneuvers, 99.65\% core 10 Hz synchronization, Fig.~\ref{fig:si_field}d) plus 10 strictly held-out multi-vessel COLREGs encounter trajectories (Group E, 5,674 frames, 577.4 m total path length, 99.16\% core 10 Hz synchronization) recorded on a second natural inland waterway covering two head-on encounters (Rule 14), four crossing encounters including one dynamic target course change (Rules 15 and 17) and four overtaking encounters including one dynamic target acceleration abort-to-follow (Rules 13 and 17). Strict admission auditing removes three unreadable payloads and 65 redundant duplicate trajectories, leaving zero blocking defects.

Simulated trajectories are acquired in ROS 2 Jazzy and Gazebo Harmonic using the Virtual RobotX~\cite{bingham2019toward} 4.85 m twin-thruster WAM-V catamaran equipped with four surround RGB ($224 \times 224$ pixels for modular models and $384 \times 384$ or $448 \times 448$ pixels for MLLM backbones) and metric depth ($112 \times 112$) cameras, a 32-ring three-dimensional lidar, GPS, IMU and a simulated four-beam ADCP across Sydney Regatta, Nathan Benderson Park and VRX Sand Island (Fig.~\ref{fig:si_maps}a to c and Table~\ref{tab:si_worlds}). Base control runs use multi-operator teleoperation across parameterized straight, S-curved and U-curved channels and multi-vessel encounters. Quantitative maneuvers employ current-compensated surge and yaw-rate PID control followed by trajectory-grounded relabeling that overwrites planned distances, unwrapped heading changes and speeds with physically executed values. Long-horizon navigation tasks (Table~\ref{tab:si_nav_taxonomy}) pair an obstacle-inflated A-star planner, adaptive-lookahead line-of-sight guidance with five-factor speed regulation, unmentioned staggered floating obstacle bands (24 to 72 clutter objects) and terminal-pose relabeling within 3 m. Real-waterway data are collected via shore-based remote pilotage on an enclosed 106 m by 96 m (1.02 ha) inland lake using a 1.27 m catamaran carrying a 16-beam mechanical lidar (Leishen C16), a forward solid-state lidar (Livox HAP), an Intel RealSense D435i forward RGB camera and IMU (depth withheld from policy input) and a CUAV NEO 3 Pro GNSS and autopilot logging fused groundspeed, compass heading and twin-ESC PWM signals across $[1100, 1900]\,\mu\text{s}$ around $1500\,\mu\text{s}$ neutral (Fig.~\ref{fig:si_maps}d,e and Table~\ref{tab:si_real_hw}). Short single-goal routes pair two equivalent instructions (A and B) from 12 syntactic styles, while continuous six-leg patrols (100 to 242 m) pair four paraphrases (A to D, Table~\ref{tab:si_vln_styles}), all locked by trajectory identifier to prevent cross-split leakage (Appendices~\ref{sec:si_sim_acq} and~\ref{sec:si_real_acq} and Table~\ref{tab:si_multi_splits}).

All quantile action normalization statistics ($[-1.5, 1.5]$) are fitted strictly on the active training split. Disjoint canonical task splits partition simulation into train (11,699 episodes, 21 scenarios), validation (1,650 episodes, 31,938 open-loop and 23,059 closed-loop windows), Test-ID (1,412 episodes, 31,868 open-loop and 22,969 closed-loop windows), held-out compound Sea-OOD (2,300 episodes, four multi-stressor scenarios, 52,157 open-loop and 37,585 closed-loop windows) and held-out Scene-OOD (32 episodes, 227 open-loop and 165 closed-loop windows). Real-waterway zero-shot testing covers 52 held-out inland-lake episodes (1,185 open-loop windows at 2.0 s stride and 854 closed-loop 3.2 s windows) plus all 10 held-out second-waterway multi-vessel encounter episodes (Group E, 286 open-loop and closed-loop windows at 2.0 s stride and 358 sequential 1.6 s chunks for HydroMemory streaming), with zero Group E trajectories exposed to any training or Session 1 adaptation run. For fine-grained per-task generalization statistics across all 12 simulated task categories, all 27 converged 16-step policies are evaluated on an identical MD5-stratified subset of 25 episodes per split-task cell across Test-ID (275 episodes, 3,388 windows) and Sea-OOD (275 episodes, 4,680 windows) alongside all 52 real-lake test episodes (1,472 windows) for both open-loop and 3.2 s closed-loop HydroArena metrics (Tables~\ref{tab:si_pertask_all} and~\ref{tab:si_real_encounter}). Sequential HydroMemory Regime II-a covers 1,233 non-overlapping 1.6 s chunks across all 78 lake trajectories, and cross-session $k$-shot evaluation spans the 71.8 min timestamp gap between Session 1 (36 episodes) and Session 2 (32 glare-heavy S2A runs and 10 S2B long patrols). Stale simulator clock artifacts in 254 dusk runs are excluded during waypoint training and evaluation. A five-part alignment bridge aligns simulated four-camera and real single-camera depth-free domains (Appendix~\ref{sec:si_arch}): 50\% non-front view dropout, 50\% lower-half water-surface depth hole injection, 45\% lidar water-absorption dropout, NED-to-ENU inertial alignment with learned missing-modality tokens and unified eight-dimensional hybrid actions combining commanded surge/yaw-rate, normalized twin-thruster effort (1,000 N WAM-V full-scale equivalent, with real PWM mapped via $(u_{\text{PWM}} - 1500)/400 \in [-1, 1]$) and planar ego SE(2) waypoints $(\Delta x, \Delta y, \sin\Delta\psi, \cos\Delta\psi)$.

\FloatBarrier

%% file: sections/03_method.tex
\section{The WaterCraft Framework}
\label{sec:method}

\begin{figure}[t]
\centering
\includegraphics[width=\textwidth]{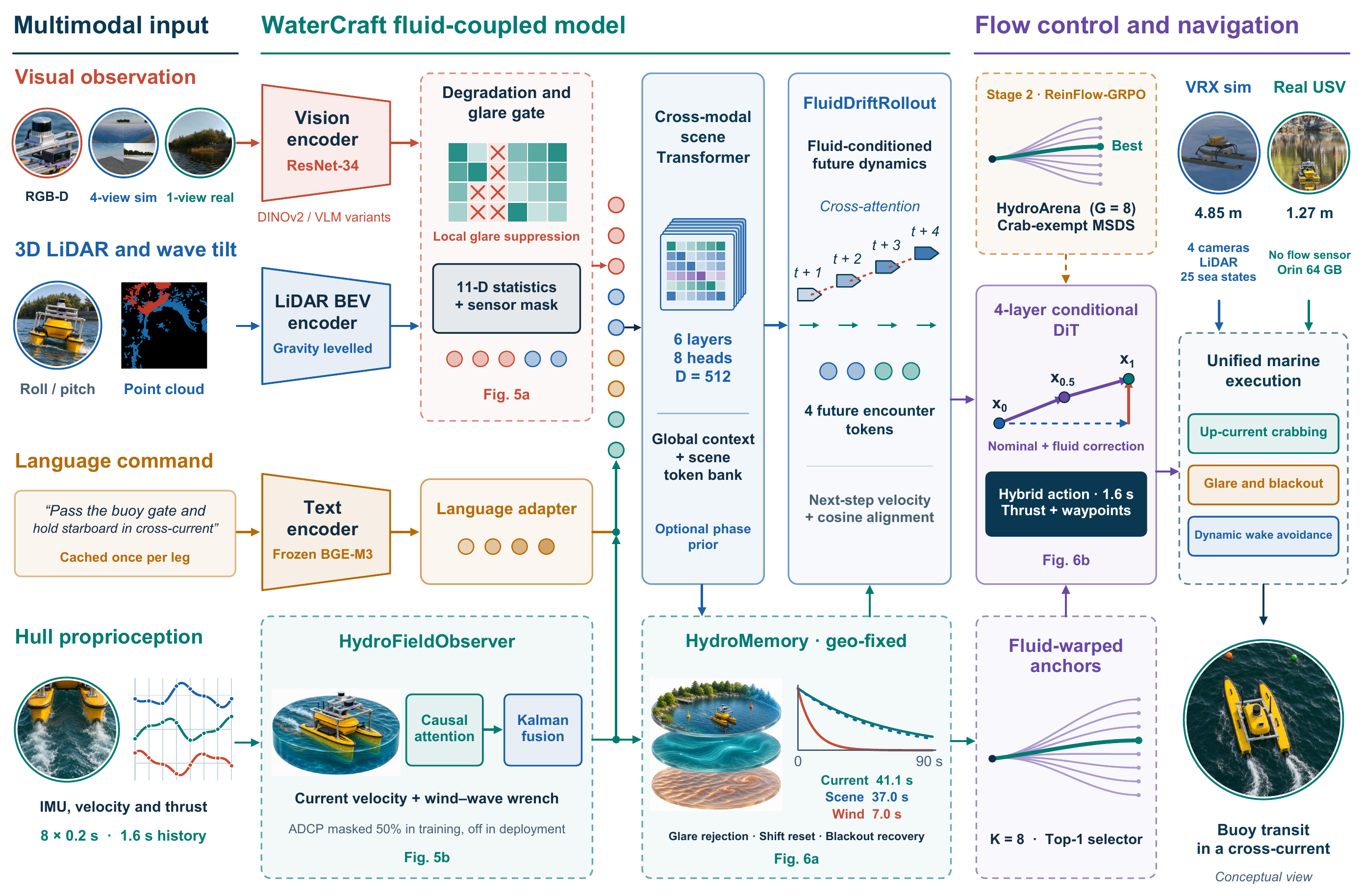}
\caption{\textbf{End-to-end architecture of the fluid-coupled WaterCraft framework.} Multimodal streams combine multi-view or single-view RGB frames, wave-leveled three-dimensional lidar scans, once-per-leg cached language commands and a 1.6 s causal hull proprioception window with optional simulation ADCP supervision. Degradation and spatial patch glare gating fuse with gravity-leveled lidar features inside a cross-modal scene Transformer, while HydroFieldObserver infers subsurface currents and wind-wave wrenches and geo-fixed HydroMemory maintains timescale-separated physical priors across glare and blackouts. Conditioned on four future fluid-drift encounter tokens, fluid-warped trajectory primitives enter a four-layer conditional DiT for two-step zero-noise bridged flow control refined by Stage-2 ReinFlow-GRPO.}
\label{edfig:watercraft_arch}
\end{figure}

\subsection{Wave-Stabilized Perception and Degradation Gating}
\label{subsec:methods_perception}

\begin{figure}[tp]
\centering
\includegraphics[width=0.96\textwidth]{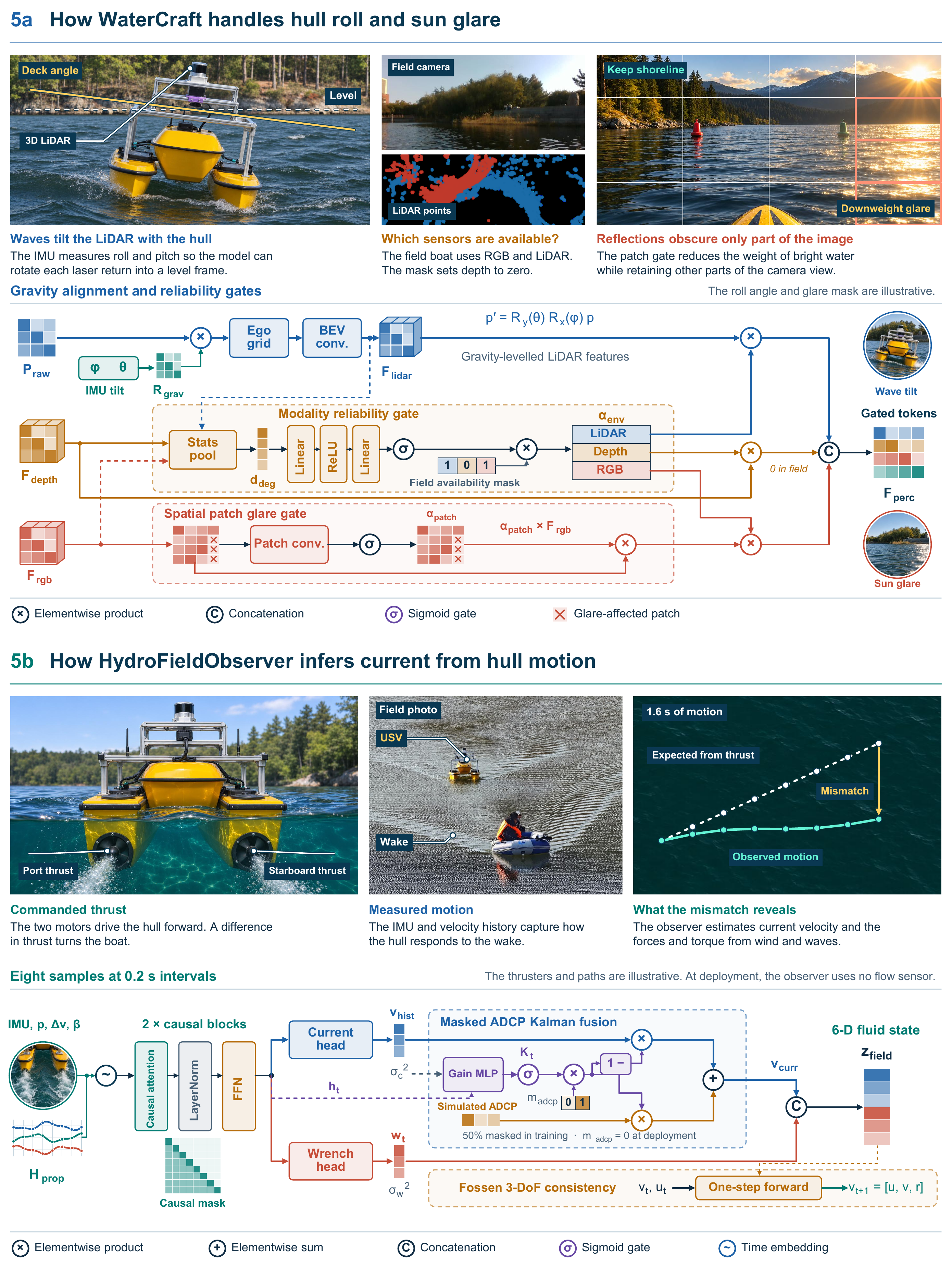}
\caption{\textbf{Circuit architecture of wave-stabilized degradation-gated perception and proprioceptive fluid inference.} \textbf{a}, Inertial roll and pitch align raw three-dimensional lidar points to gravity before bird-eye-view encoding, while an 11-dimensional optical reliability gate and spatial patch glare gate suppress saturated reflections and absent depth channels. \textbf{b}, HydroFieldObserver processes a 1.6 s causal hull proprioception window through two causal attention blocks to infer subsurface current velocity, disturbance wrench and aleatoric uncertainty via 50\% masked ADCP Kalman fusion and differentiable Fossen consistency.}
\label{edfig:mod_perception_observer}
\end{figure}

Fig.~\ref{edfig:watercraft_arch} summarizes the end-to-end WaterCraft architecture, and Fig.~\ref{edfig:mod_perception_observer}a details the perception front-end. In WaterCraft-Base (647.6 M total parameters, 81.0 M active sensorimotor parameters plus 566.6 M frozen BGE-M3 text encoder~\cite{chen2024bgem3} cached once per leg), RGB views ($224 \times 224$) are encoded by an ImageNet-pretrained ResNet-34 backbone into $4 \times 4 = 16$ spatial tokens per view ($D = 512$) and fused with 16 BEV pillar lidar tokens, nine depth tokens per view, four hydrodynamic tokens and text tokens through a six-layer, eight-head cross-modal Transformer (alternative backbones in Appendix~\ref{sec:si_arch} and Table~\ref{tab:si_baseline_parity}). Before rasterizing raw three-dimensional lidar points $\boldsymbol{p}_i$ into a six-channel $128 \times 128$ ego occupancy grid, wave-induced roll $\phi_t$ and pitch $\theta_t$ are leveled to gravity while preserving bow heading:
\begin{equation}
\tilde{\boldsymbol{p}}_i = \boldsymbol{R}_y(\theta_t)\,\boldsymbol{R}_x(\phi_t)\,\boldsymbol{p}_i.
\label{eq:gravity_align}
\end{equation}

To handle optical degradation across night, fog, specular glare and missing depth cameras, a degradation reliability gate extracts an 11-dimensional descriptor $\boldsymbol{d}_{\text{deg}, t}$ summarizing camera luminance mean, contrast, saturated glare fraction (luminance above 0.88), camera coverage, global and lower-half depth validity, near-obstacle depth fraction, lidar occupancy and log point density. Paired with binary hardware availability flags $\boldsymbol{m}_{\text{avail}, t} \in \{0, 1\}^3$, it outputs modality weights $\boldsymbol{\alpha}_{\text{env}, t} = (\alpha_{\text{rgb}}, \alpha_{\text{depth}}, \alpha_{\text{lidar}})$ alongside a parallel spatial patch gate $\alpha_{\text{patch}}^{(v, k)}$ downweighting localized glare patches within each camera view $v$ and token $k$:
\begin{equation}
\boldsymbol{\alpha}_{\text{env}, t} = \sigma\!\big(\mathrm{MLP}_{\text{gate}}(\boldsymbol{d}_{\text{deg}, t})\big) \odot \boldsymbol{m}_{\text{avail}, t}, \qquad \tilde{\boldsymbol{F}}_{\text{rgb}}^{(v, k)} = \alpha_{\text{rgb}, t} \cdot \alpha_{\text{patch}}^{(v, k)} \cdot \boldsymbol{F}_{\text{rgb}}^{(v, k)}.
\label{eq:deg_gate}
\end{equation}

\subsection{Hydrodynamic Proprioceptive Observer and Drift Rollout}
\label{subsec:methods_observer}

Planar surface vessel dynamics follow the three-degree-of-freedom Fossen equations~\cite{fossen2021handbook,zhao2026domain} in body-frame surge, sway and yaw-rate velocities $\boldsymbol{\nu} = [u, v, r]^\top$ under locally irrotational, quasi-steady planar current $\boldsymbol{\nu}_{\text{curr}} = [u_c, v_c, 0]^\top$:
\begin{equation}
\boldsymbol{M}\dot{\boldsymbol{\nu}}_r + \boldsymbol{C}(\boldsymbol{\nu}_r)\boldsymbol{\nu}_r + \boldsymbol{D}(\boldsymbol{\nu}_r)\boldsymbol{\nu}_r = \boldsymbol{\tau}_{\text{thrust}}(\boldsymbol{u}_t) + \boldsymbol{w}_{\text{wind+wave}, t}, \qquad \boldsymbol{\nu}_r = \boldsymbol{\nu} - \boldsymbol{\nu}_{\text{curr}}.
\label{eq:fossen}
\end{equation}
Here $\boldsymbol{M}$ is positive-definite diagonal rigid-body plus added-mass inertia, $\boldsymbol{C}$ models Coriolis coupling and $\boldsymbol{D}$ captures linear and quadratic drag. Normalized twin-thruster commands $(T_L, T_R) \in [-1, 1]^2$ produce $\boldsymbol{\tau}_{\text{thrust}}(\boldsymbol{u}_t) = [k_T(T_L + T_R),\, 0,\, k_\psi(T_L - T_R)]^\top$ in the differentiable one-step observer (extended to asymmetric forward/reverse gains in offline HydroArena twins, Table~\ref{tab:si_twins}), while $\boldsymbol{w}_{\text{wind+wave}, t}$ absorbs oscillatory wave/gust loads and unmodeled embodiment residuals.

HydroFieldObserver converts thrust-to-motion residuals into an implicit fluid sensor (Fig.~\ref{edfig:mod_perception_observer}b). A two-layer causal Transformer $\mathcal{O}_\theta$ reads the past 1.6 s window ($H_h = 8$ steps spaced by 0.2 s), packing 10-dimensional IMU readings, six-dimensional hull velocity and thruster state $\boldsymbol{p}_\tau$, planar velocity increments $\Delta\boldsymbol{\nu}_\tau$ and instantaneous sideslip angle $\beta_\tau = \mathrm{atan2}(v_\tau, |u_\tau| + 0.1)$:
\begin{equation}
(\hat{\boldsymbol{v}}_{\text{curr}}^{\text{hist}}, \log \hat{\boldsymbol{\sigma}}_c^2),\, (\hat{\boldsymbol{w}}_{\text{wind+wave}}, \log \hat{\boldsymbol{\sigma}}_w^2) = \mathcal{O}_\theta\!\Big(\big\{\mathrm{IMU}_\tau, \boldsymbol{p}_\tau, \Delta\boldsymbol{\nu}_\tau, \beta_\tau\big\}_{\tau=t-H_h+1}^{t}\Big),
\label{eq:hydro_obs}
\end{equation}
\begin{equation}
\hat{\boldsymbol{v}}_{\text{curr}, t} = (\mathbf{1} - m_{\text{adcp}} \boldsymbol{K}_t) \odot \hat{\boldsymbol{v}}_{\text{curr}}^{\text{hist}} + (m_{\text{adcp}} \boldsymbol{K}_t) \odot \boldsymbol{v}_{\text{curr}}^{\text{adcp}}.
\label{eq:kalman_fuse}
\end{equation}
Smoothly bounded predictions $\hat{\boldsymbol{v}}_{\text{curr}}^{\text{hist}} = 2.5\tanh(\boldsymbol{z}_c / 2.5)$ and $\hat{\boldsymbol{w}}_{\text{wind+wave}} = 3.0\tanh(\boldsymbol{z}_w / 3.0)$ pair with clamped heteroscedastic aleatoric log-variance heads~\cite{kendall2017uncertainties} $(\log \hat{\boldsymbol{\sigma}}_c^2, \log \hat{\boldsymbol{\sigma}}_w^2) \in [-6.0, 2.0]^3$ driving neural Kalman gain~\cite{kalman1960new} $\boldsymbol{K}_t = \sigma(\mathrm{MLP}([\boldsymbol{h}_t, \log\hat{\boldsymbol{\sigma}}_c^2])) \in (0, 1)^3$. During training, $m_{\text{adcp}}$ is masked to zero with 50\% probability~\cite{lee2020learning,kumar2021rma}, switching equation~\eqref{eq:kalman_fuse} to 100\% proprioceptive inference on flow-sensorless vessels ($m_{\text{adcp}} = 0$). Supervision combines privileged body-frame ADCP distillation ($\lambda_{\text{adcp}} = 0.20$) with differentiable one-step Fossen consistency ($\lambda_{\text{fossen}} = 0.15$):
\begin{equation}
\begin{split}
\mathcal{L}_{\text{hydro}} &= \lambda_{\text{adcp}} \Big(0.7\|\hat{\boldsymbol{v}}_{\text{curr}}^{\text{hist}} - \boldsymbol{v}_{\text{curr}}^{\text{gt}}\|_{\text{SL1}} + 0.3\|\hat{\boldsymbol{v}}_{\text{curr}, t} - \boldsymbol{v}_{\text{curr}}^{\text{gt}}\|_{\text{SL1}}\Big) \\
&\quad + \lambda_{\text{fossen}} \|\mathcal{F}_{\text{Fossen}}(\boldsymbol{\nu}_t, \boldsymbol{u}_t, \hat{\boldsymbol{v}}_{\text{curr}, t}, \hat{\boldsymbol{w}}_t) - \boldsymbol{\nu}_{t+1}^{\text{gt}}\|_{\text{SL1}}.
\end{split}
\label{eq:hydro_loss}
\end{equation}

After cross-modal fusion into global context $\boldsymbol{g}_t$ and scene memory $\boldsymbol{H}_{\text{scene}}$, an optional auxiliary phase-prototype head ($\lambda_{\text{phase}} = 0.10$, cross-entropy masked whenever phase annotations are absent, including all unannotated simulation runs and all real-waterway trajectories) predicts a self-inferred soft mixture over 17 learnable maritime prototypes $\boldsymbol{E}_{\text{proto}}$ purely from $\boldsymbol{g}_t$ with zero external phase labels required at deployment. FluidDriftRollout ($\lambda_{\text{drift}} = 0.15$) then decodes four future encounter tokens $\boldsymbol{Z}_{\text{drift}} \in \mathbb{R}^{4 \times D}$ conditioned on $\hat{\boldsymbol{z}}_{\text{field}, t} = [\hat{\boldsymbol{v}}_{\text{curr}, t}, \hat{\boldsymbol{w}}_t]$ and $\boldsymbol{z}_{\text{phase}, t}$, predicting next-step velocity $\hat{\boldsymbol{\nu}}_{t+1}$ and aligning pooled latent $\hat{\boldsymbol{h}}_{t+1}$ against a stop-gradient target projector $\psi([\mathrm{sg}(\boldsymbol{g}_t), \boldsymbol{\nu}_{t+1}^{\text{gt}}])$:
\begin{equation}
\boldsymbol{p}_{\text{phase}, t} = \mathrm{Softmax}\!\big(\mathrm{MLP}_{\text{phase}}(\boldsymbol{g}_t)\big), \qquad \boldsymbol{z}_{\text{phase}, t} = \boldsymbol{p}_{\text{phase}, t}^\top \boldsymbol{E}_{\text{proto}},
\label{eq:phase_anchor}
\end{equation}
\begin{equation}
\boldsymbol{Z}_{\text{drift}} = \mathrm{Decoder}\!\big(\boldsymbol{Q}_{\text{roll}} + \phi(\hat{\boldsymbol{z}}_{\text{field}, t}) + \boldsymbol{z}_{\text{phase}, t},\, \boldsymbol{H}_{\text{scene}}\big),
\label{eq:drift_dec}
\end{equation}
\begin{equation}
\mathcal{L}_{\text{drift}} = \|\hat{\boldsymbol{\nu}}_{t+1} - \boldsymbol{\nu}_{t+1}^{\text{gt}}\|_{\text{SL1}} + \tfrac{1}{2}\Big(1 - \cos\!\big(\hat{\boldsymbol{h}}_{t+1},\, \mathrm{sg}[\psi(\boldsymbol{g}_t, \boldsymbol{\nu}_{t+1}^{\text{gt}})]\big)\Big).
\label{eq:drift_loss}
\end{equation}

\subsection{Fluid-Warped Decoupled Bridged Flow Controller}
\label{subsec:methods_flow}

\begin{figure}[tp]
\centering
\includegraphics[width=0.96\textwidth]{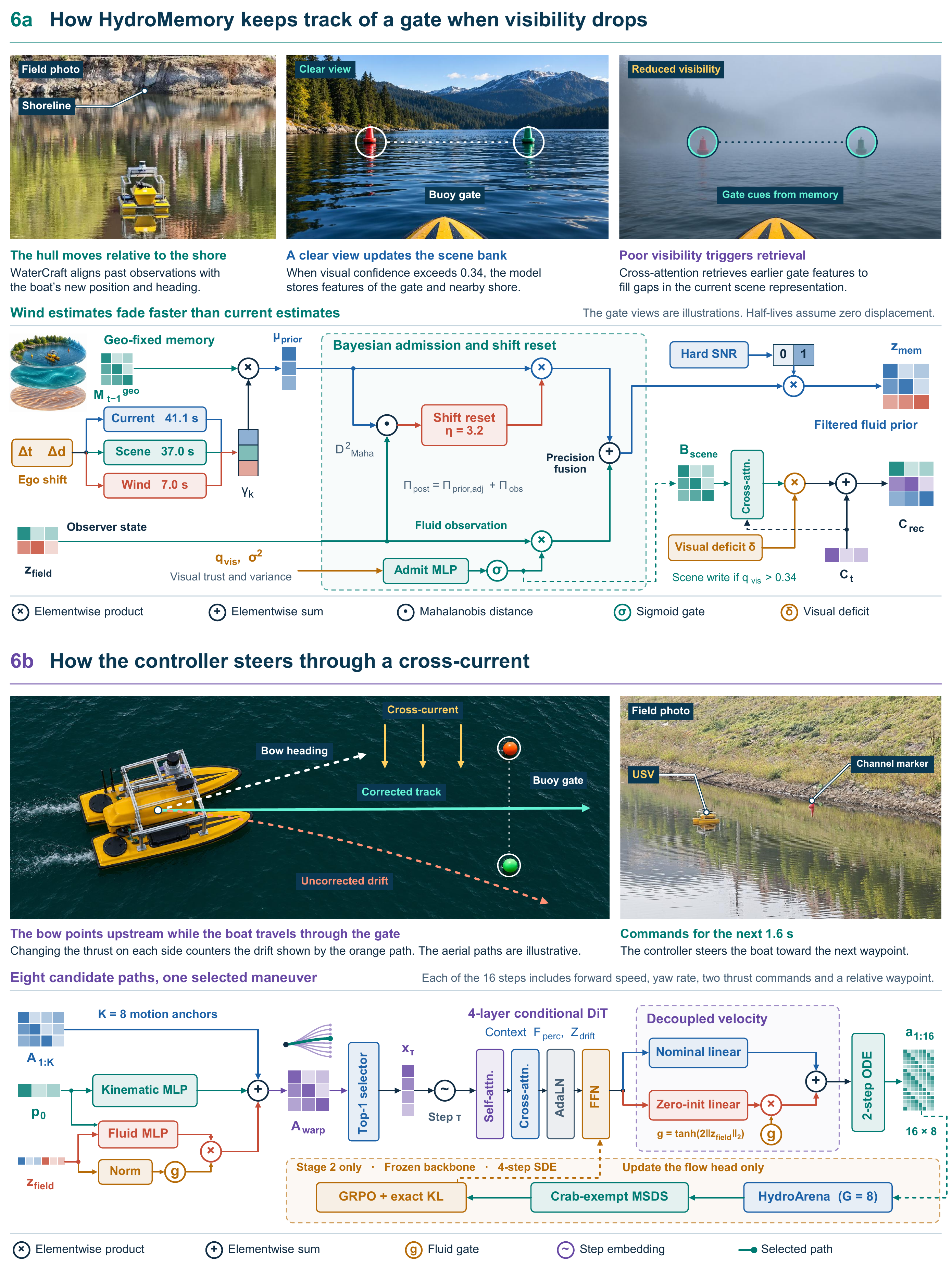}
\caption{\textbf{Circuit architecture of timescale-separated physical memory and fluid-warped bridged flow control.} \textbf{a}, HydroMemory decays geo-fixed fluid and scene priors under learned heterogeneous Ornstein-Uhlenbeck half-lives, filters corrupted frames via visual-quality Bayesian admission and Mahalanobis regime resetting, truncates stale priors via a hard signal-to-noise gate and restores visual tokens only during deficits. \textbf{b}, The controller warps calm-water primitives by hull kinematics and inferred fluid fields, selects the top-scoring anchor for two-step zero-noise conditional DiT bridging with decoupled nominal and fluid-compensation heads and refines storm recovery via Stage-2 ReinFlow-GRPO.}
\label{edfig:mod_memory_flow}
\end{figure}

To eliminate Gaussian white-noise chatter, WaterCraft maintains $K = 8$ learnable calm-water maneuver primitives $\boldsymbol{A}_k \in \mathbb{R}^{H \times D_{\text{act}}}$ ($H = 16$, $D_{\text{act}} = 8$, Fig.~\ref{edfig:mod_memory_flow}b) dynamically warped by live hull proprioception $\boldsymbol{p}_0$ and bounded fluid state $\hat{\boldsymbol{z}}_{\text{field}}$:
\begin{equation}
\tilde{\boldsymbol{A}}_k(\boldsymbol{p}_0, \hat{\boldsymbol{z}}_{\text{field}}) = \boldsymbol{A}_k + \Phi_{\text{kin}}(\boldsymbol{p}_0) + \tanh\!\big(2\|\hat{\boldsymbol{z}}_{\text{field}}\|_2\big)\,\Psi_{\text{fluid}}(\hat{\boldsymbol{z}}_{\text{field}}, \boldsymbol{p}_0).
\label{eq:fluid_anchors}
\end{equation}
A lightweight cross-attention selector scores all $K$ warped anchors against oracle anchor $k^* = \arg\min_k \|\tilde{\boldsymbol{A}}_k - \boldsymbol{x}_1\|_1$ via $\mathcal{L}_{\text{mode}} = \mathrm{CE}(\text{logits}, k^*) + 0.5\|\tilde{\boldsymbol{A}}_{k^*} - \boldsymbol{x}_1\|_{\text{SL1}}$. The top-scoring anchor $\tilde{\boldsymbol{A}}_{\hat{k}}$ enters a four-layer conditional Diffusion Transformer (DiT)~\cite{peebles2023dit} for two-step zero-noise rectified-flow Euler bridging~\cite{lipman2023flow,liu2023rectified} ($\tau \in \{0, 0.5\}, \Delta\tau = 0.5$ at inference, $\tau \sim 1 - \mathrm{Beta}(1.5, 1.0)$ and $\sigma_0 = 0.16$ during training):
\begin{equation}
\boldsymbol{x}_\tau = (1 - \tau)\,\boldsymbol{x}_0 + \tau\,\boldsymbol{x}_1, \qquad \boldsymbol{x}_0 = \begin{cases} \tilde{\boldsymbol{A}}_{k_{\text{mix}}} + \sigma_0 \boldsymbol{\epsilon}, & \text{training (75\% } k^* \text{ + 25\% } \hat{k}\text{)} \\ \tilde{\boldsymbol{A}}_{\hat{k}}, & \text{inference (zero white noise)}, \end{cases}
\label{eq:bridge_flow}
\end{equation}
with velocity split into calm-water nominal and zero-initialized fluid-compensation branches:
\begin{equation}
\boldsymbol{v}_\theta(\boldsymbol{x}_\tau, \tau) = \boldsymbol{v}_{\text{nominal}}(\boldsymbol{h}_\tau) + \tanh\!\big(2\|\hat{\boldsymbol{z}}_{\text{field}, t}\|_2\big)\,\Delta\boldsymbol{v}_{\text{comp}}(\boldsymbol{h}_\tau, \hat{\boldsymbol{z}}_{\text{field}, t}).
\label{eq:velocity_decomp}
\end{equation}
Stage-1 training (AdamW, learning rate $2 \times 10^{-4}$, cosine schedule, EMA 0.999, Table~\ref{tab:si_baseline_parity}) combines velocity matching, horizon-weighted endpoint L1 ($\boldsymbol{w}_H$ from 0.75 to 1.35, $\lambda_{\text{end}} = 1.0$) on $\hat{\boldsymbol{x}}_1 = \boldsymbol{x}_\tau + (1 - \tau)\boldsymbol{v}_\theta$, differential/common-mode thrust and slew continuity ($\lambda_{\text{diff}} = 0.25$), wave-spectral jerk suppression ($\lambda_{\text{jerk}} = 0.12$) and mode selection ($\lambda_{\text{mode}} = 0.20$):
\begin{equation}
\begin{split}
\mathcal{L}_{\text{ctrl}} &= \|\boldsymbol{v}_\theta - (\boldsymbol{x}_1 - \boldsymbol{x}_0)\|_2^2 + \lambda_{\text{end}}\|\boldsymbol{w}_H \odot (\hat{\boldsymbol{x}}_1 - \boldsymbol{x}_1)\|_1 \\
&\quad + \lambda_{\text{diff}}\Big(|(\hat{T}_L - \hat{T}_R) - (T_L - T_R)| + \tfrac{1}{4}|(\hat{T}_L + \hat{T}_R) - (T_L + T_R)| + \tfrac{1}{2}\|\Delta_t \hat{\boldsymbol{T}} - \Delta_t \boldsymbol{T}\|_1\Big) \\
&\quad + \lambda_{\text{jerk}}\|\Delta_t^2 \hat{\boldsymbol{x}}_1 - \Delta_t^2 \boldsymbol{x}_1\|_{\text{SL1}} + \lambda_{\text{mode}}\mathcal{L}_{\text{mode}}.
\end{split}
\label{eq:ctrl_loss}
\end{equation}

\subsection{Selective Noise-Proof Physical Memory (HydroMemory)}
\label{subsec:methods_memory}

HydroMemory attaches to 100\% frozen perception, observer and flow weights as an $O(1)$ recurrent plugin (+0.59 ms per chunk, Fig.~\ref{edfig:mod_memory_flow}a). Planar currents and wind wrenches rotate by hull yaw into earth-fixed East-North coordinates before aging, while scene slots store relative ego embeddings $(\Delta x, \Delta y, \sin\Delta\psi, \cos\Delta\psi)$. Each physical store $k \in \{\text{curr}, \text{wind}, \text{scene}\}$ decays over elapsed time $\Delta t$ and distance $\Delta d$ via learned Ornstein-Uhlenbeck half-lives~\cite{uhlenbeck1930brownian} $(\tau_k, \ell_k)$:
\begin{equation}
\begin{split}
\gamma_k(\Delta t, \Delta d) &= \exp\!\left(-\frac{\ln 2 \cdot \Delta t}{\tau_k} - \frac{\ln 2 \cdot \Delta d^2}{\ell_k^2}\right), \\
\mu_{\text{prior}, k} &= \gamma_k \mu_{t-1, k}^{\text{geo}}, \qquad \sigma_{\text{prior}, k}^2 = \gamma_k^2 \sigma_{t-1, k}^2 + (1 - \gamma_k^2)\sigma_{\infty, k}^2.
\end{split}
\label{eq:ou_decay}
\end{equation}

Given composite visual trust $q_{\text{vis}} = 0.6\alpha_{\text{rgb}} + 0.2\alpha_{\text{depth}} + 0.2\alpha_{\text{lidar}}$, variance floor $\epsilon_0 = 0.03$, learned admission gate $g_{\text{admit}} \in (0, 1)^5$ and surprise gain $\kappa$, incoming observations undergo Bayesian variance inflation and Mahalanobis regime-shift resetting ($D_{\text{Maha}}^2 = (\mu_{\text{obs}} - \mu_{\text{prior}})^2 / (\sigma_{\text{prior}}^2 + \tilde{\sigma}_{\text{obs}}^2 + 10^{-3})$, threshold $\eta_{\text{shift}} = 3.2$):
\begin{equation}
\tilde{\sigma}_{\text{obs}}^2 = \frac{\sigma_{\text{obs}}^2 + \epsilon_0}{g_{\text{admit}}(0.15 + 0.85\,q_{\text{vis}}) + 10^{-3}}, \qquad \sigma_{\text{prior, adj}}^2 = \sigma_{\text{prior}}^2 \exp\!\Big(\kappa\,\mathrm{ReLU}\big(D_{\text{Maha}}^2 - \eta_{\text{shift}}\big)\Big),
\label{eq:maha_reset}
\end{equation}
followed by precision-weighted fusion $\Pi_{\text{post}} = \Pi_{\text{prior, adj}} + \tilde{\Pi}_{\text{obs}}$ and $\mu_{\text{post}} = \Pi_{\text{post}}^{-1}(\Pi_{\text{prior, adj}}\mu_{\text{prior}} + \tilde{\Pi}_{\text{obs}}\mu_{\text{obs}})$. The scene ring admits slots only when $q_{\text{vis}} > 0.34$ (100.0\% blackout rejection), while a hard signal-to-noise gate cuts stale fluid priors when $\bar{\Pi}_{\text{prior}, c} < \Pi_{\min} = 1.25$ ($g_{\text{snr}}^{\text{any}} = \max(g_{\text{snr}}^{\text{fluid}}, g_{\text{snr}}^{\text{scene}}, g_{\text{snr}}^{\text{mile}})$):
\begin{equation}
g_{\text{snr}}^{\text{fluid}} = \mathrm{ReLU}\!\Big(\tanh\!\big(0.85(\bar{\Pi}_{\text{prior}, c} - \Pi_{\min})\big)\Big).
\label{eq:hard_snr}
\end{equation}
In-place restoration of conditioning tokens $\boldsymbol{C}_t$ from slot-aligned scene memory $\boldsymbol{B}_{\text{scene}}$ activates strictly during perceptual deficits ($\delta_{\text{def}} \to 1$), and a heteroscedastic precision gate $\gamma_{\text{cert}} = \sigma(10(0.82 - \bar{\sigma}_{\text{obs}, c}^2))$ ($\gamma_{\text{head}} = \max(\gamma_{\text{cert}}, \delta_{\text{def}})$) blends raw and memory fluid estimates alongside a zero-initialized residual refiner $\Delta\boldsymbol{a}_{\text{res}}$:
\begin{equation}
\delta_{\text{def}} = \sigma\!\big(14(0.28 - q_{\text{vis}})\big), \qquad \tilde{\boldsymbol{C}}_t = \boldsymbol{C}_t + \sigma(\beta_{\text{blk}})\,\delta_{\text{def}}\,g_{\text{snr}}^{\text{scene}}\,\big(\mathrm{Attn}(\boldsymbol{C}_t, \boldsymbol{B}_{\text{scene}}) - \boldsymbol{C}_t\big),
\label{eq:token_recon}
\end{equation}
\begin{equation}
\tilde{\boldsymbol{z}}_{\text{field}, t} = (1 - \gamma_{\text{head}})\,\hat{\boldsymbol{z}}_{\text{field}, t} + \gamma_{\text{head}}\,\hat{\boldsymbol{z}}_{\text{mem}, t}, \qquad \hat{\boldsymbol{a}}_{\text{final}} = \hat{\boldsymbol{a}}_{\text{base}} + g_{\text{snr}}^{\text{any}}\,\Delta\boldsymbol{a}_{\text{res}}.
\label{eq:hetero_gate}
\end{equation}

\subsection{Closed-Loop HydroArena, MSDS and ReinFlow-GRPO}
\label{subsec:methods_rl}

HydroArena identifies constrained grey-box 3-DoF Fossen digital twins separately on the VRX training split and real-waterway Session 1 split under RK2 integration ($\Delta t = 0.1\text{ s}$, Appendix~\ref{sec:si_hydroarena} and Table~\ref{tab:si_twins}). Every policy runs 32-step (3.2 s) closed-loop rollouts, and at $t = 1.6\text{ s}$ raw $t = 0$ gravity-leveled 3D lidar points rigidly transform into the drifted pose $(x_{16}, y_{16}, \psi_{16})$ to regenerate the $128 \times 128$ BEV grid while simulated velocity, yaw and thruster histories roll forward (RGB frames remain from $t = 0$). Each 3.2 s rollout is scored by MSDS (full terms in Appendix~\ref{sec:si_hydroarena}):
\begin{equation}
\mathrm{MSDS} = \Big(S_{\text{NC}} \cdot (0.4 + 0.6\,S_{\text{TTC}})\Big) \times \Big(0.35\,S_{\text{EP}} + 0.30\,S_{\text{Corr}} + 0.20\,S_{\text{Sync}} + 0.15\,S_{\text{Wave}}\Big),
\label{eq:msds}
\end{equation}
combining oriented-hull lidar collision avoidance ($S_{\text{NC}}, S_{\text{TTC}}$), crab-angle-exempt corridor containment ($S_{\text{Corr}}$), transit/station progress ($S_{\text{EP}}$), plan-to-propulsion synchronization ($S_{\text{Sync}}$) and low-chatter economy ($S_{\text{Wave}}$).

Stage-2 ReinFlow-GRPO~\cite{shao2024deepseekmath,zhang2025reinflow} freezes 100\% of visual, language, phase and fluid-observer weights (Fig.~\ref{fig:si_rl_conv}a). During exploration ($M = 4$ Euler-Maruyama steps, $\Delta\tau = 0.25$, temperature-0.7 anchor sampling, reverting to $\sigma = 0, M = 2$ at inference), a bounded noise schedule $\sigma_\theta(\tau_m) \in [0.03, 0.22]$ turns the flow ODE into a Gaussian Markov chain with closed-form step-wise KL anchoring against frozen Stage-1 drift $\boldsymbol{v}_{\text{ref}}$:
\begin{equation}
\begin{split}
\boldsymbol{x}_{m+1} &= \boldsymbol{x}_m + \Delta\tau\,\boldsymbol{v}_\theta(\boldsymbol{x}_m, \tau_m) + \sigma_\theta(\tau_m)\sqrt{\Delta\tau}\,\boldsymbol{\epsilon}_m, \\
D_{\text{KL}}(\pi_\theta \,\|\, \pi_{\text{ref}}) &= \sum_{m=0}^{M-1} \frac{\Delta\tau}{2\,\sigma_\theta^2(\tau_m)}\|\boldsymbol{v}_\theta(\boldsymbol{x}_m, \tau_m) - \boldsymbol{v}_{\text{ref}}(\boldsymbol{x}_m, \tau_m)\|_2^2.
\end{split}
\label{eq:reinflow_kl}
\end{equation}
Under shared per-group counterfactual cross-currents (up to 0.85 m/s) and lateral offsets (up to 1.0 m), we sample $G = 8$ dual-chunk rollouts per state and update only the flow head (AdamW, learning rate $5 \times 10^{-5}, \beta_{\text{KL}} = 0.04, \epsilon = 0.20, \varepsilon = 10^{-4}$) via joint two-chunk ratio $\rho_{b, g} = \exp(\sum_{c=1}^{2}(\log\pi_\theta^{(c)} - \log\pi_{\text{old}}^{(c)}))$:
\begin{equation}
\begin{split}
\hat{A}_{b, g} &= \frac{\mathrm{MSDS}_{b, g} - \mu_b}{\sigma_b + \varepsilon}, \\
\mathcal{J}_{\text{GRPO}}(\theta) &= \mathbb{E}_{b, g}\!\left[\min\!\Big(\rho_{b, g}\hat{A}_{b, g},\, \mathrm{clip}(\rho_{b, g}, 1 - \epsilon, 1 + \epsilon)\hat{A}_{b, g}\Big) - \beta_{\text{KL}} D_{\text{KL}}(\pi_\theta \,\|\, \pi_{\text{ref}})\right].
\end{split}
\label{eq:grpo}
\end{equation}

\subsection{Onboard Acceleration and Embedded Jetson AGX Orin Deployment}
\label{subsec:methods_deployment}

To achieve sub-20 ms closed-loop latency within embedded power budgets, we deploy a three-part inference stack profiled directly on a standalone NVIDIA Jetson AGX Orin 64GB module alongside single-stream server A800 benchmarks (Table~\ref{edtab:jetson_main}, Fig.~\ref{fig:si_jetson_edge} and Appendix~\ref{sec:si_cloud_jetson}). First, frozen 566.6 M BGE-M3 language embeddings are computed once at mission-leg start and cached in device SRAM, eliminating 87.5\% of total parameters from 10 Hz feedback cycles without approximation error. Second, fluid-warped anchor initialization cuts flow ODE integration from 10 to 16 denoising passes down to two deterministic zero-noise Euler steps ($\tau \in \{0, 0.5\}$). Third, the active 81.0 M parameter (12.9 GFLOPs) sensorimotor loop (vision, 11-D optical/glare gate, gravity-leveled lidar BEV, HydroFieldObserver, optional +0.59 ms HydroMemory and four-layer conditional DiT) is compiled into fused mixed-precision TensorRT FP16 engines, cutting warm Jetson Orin 64GB latency from 140 to 160 ms (uncached PyTorch) to 50 to 60 ms (cached PyTorch) and 12 to 16 ms (62 to 83 Hz, cached TensorRT FP16) for single-camera real inputs (15 to 20 ms for four-camera simulation inputs, and 40 to 55 ms for TensorRT FP16 WaterCraft-InternVL3-1B, Table~\ref{tab:si_jetson}).

\FloatBarrier

%% file: sections/04_experiments.tex
\section{Experiments and Analyses}
\label{sec:experiments}

\subsection{Experimental Setup, Trained Baselines and Frontier Cloud Protocol}
\label{subsec:methods_eval}

Across eight NVIDIA A800-80GB GPUs, we train 36 converged checkpoints (Appendices~\ref{sec:si_arch} and~\ref{sec:si_leaderboard} and Tables~\ref{tab:si_baseline_parity} and~\ref{tab:si_convergence}): WaterCraft-Base, three ReinFlow-GRPO checkpoints, seven multi-backbone WaterCraft variants spanning 0.5 B to 8.0 B parameters (DINOv2-S/14~\cite{oquab2024dinov2}, SigLIP2-B/16~\cite{tschannen2025siglip2}, SmolVLM2-500M~\cite{shukor2025smolvla}, InternVL3-1B, InternVL3-2B, Qwen2.5-VL-3B~\cite{bai2025qwen25vl} and InternVL3-8B~\cite{zhu2025internvl3}), three nested simulation scaling runs, four real-waterway $k$-shot runs, six ablations and memory baselines and 12 competing baselines across five families (BC-Transformer~\cite{shafiullah2022bet}, ACT CVAE~\cite{zhao2023act}, Diffusion Policy~\cite{chi2024diffusion}, OpenVLA-7B~\cite{kim2024openvla}, OpenVLA-OFT-7B~\cite{kim2025openvlaoft}, OpenVLA-Discrete, Pi0-InternVL3~\cite{rss2025_avisionlanguagea}, SmolVLA-500M~\cite{shukor2025smolvla}, BEVFusion-TransFuser~\cite{liu2023bevfusion,chitta2023transfuser}, DiffusionDrive~\cite{liao2025diffusiondrive}, LAW~\cite{xia2026drivelaw} and VLM + LOS-PID~\cite{fossen2015tcst,lin2026language,wu2026rivervln}). All baselines share the identical dataloader, manifests, multimodal sensors and action normalizer. Frontier cloud models (Gemini-4-Carbon, Gemini-4-Hydrogen and Claude-Opus-5.5) are queried over identical stratified subsets (140 open-loop windows and 40 closed-loop HydroArena scenarios, Appendix~\ref{sec:si_cloud_jetson} and Table~\ref{tab:si_matched_cloud_full}) with synchronized camera frames, 1.6 s proprioceptive history, five-sector lidar clearances and language instructions under both 0 ms ideal clocks and API wall-clock execution.

\subsection{Primary Paradigm Benchmark, Per-Task Generalization and Real Multi-Vessel Encounters}
\label{subsec:benchmark}

To test embodied policies at the air-water interface, we establish USVDrive (Fig.~\ref{fig:system_overview}, Figs.~\ref{edfig:usvdrive_plate} and~\ref{edfig:usvdrive_physics} and Figs.~\ref{fig:si_scene_gallery} to~\ref{fig:si_prompts}). Across 17 dual-domain task categories and 16,121 unique instructions, USVDrive combines 17,093 hydrodynamic simulation trajectories across 25 Virtual RobotX~\cite{bingham2019toward} scenarios with 88 real-waterway field trajectories: 78 voyages recorded on an enclosed 1.02 ha inland lake plus a strictly held-out zero-shot evaluation suite of 10 real multi-vessel COLREGs encounters (Group E, 5,674 frames) recorded on a second natural inland waterway. Simulated trajectories span three geographic waterways combining multi-operator encounter teleoperation, current-compensated quantitative maneuvers with post-execution relabeling and obstacle-injected semantic navigation. Field trajectories are recorded aboard a shore-piloted 1.27 m twin-thruster catamaran operating around nine natural shoreline and in-lake landmarks without artificial buoys, pairing single-goal routes, continuous six-leg voyages and dynamic multi-vessel encounters with trajectory-locked multi-style instructions. Unlike the simulated 4.85 m vessel, the real boat carries no current profiler, anemometer or policy depth camera, relying on dual three-dimensional lidars, inertial sensing and a forward camera amid strong afternoon sun glare. Four zero-leakage protocols separate in-distribution tasks, unseen compound out-of-distribution sea states (Sea-OOD), unseen waterways (Scene-OOD) and real-waterway field runs separated by an uninterrupted 71.8 min physical gap between Session 1 adaptation and Session 2 testing, supplemented by zero-exposure cross-waterway multi-vessel encounter evaluation. Physical audits quantify why terrestrial assumptions break down on water (Fig.~\ref{edfig:usvdrive_physics}): subsurface currents amplify median hull leeway crabbing up to 5.5 times, compound wave-current forcing raises differential steering effort by 2.63 times, near-bow real stereo depth validity collapses to 12.3\% and water absorption inverts downward lidar returns relative to simulation.

\begin{figure}[t]
\centering
\includegraphics[width=\textwidth]{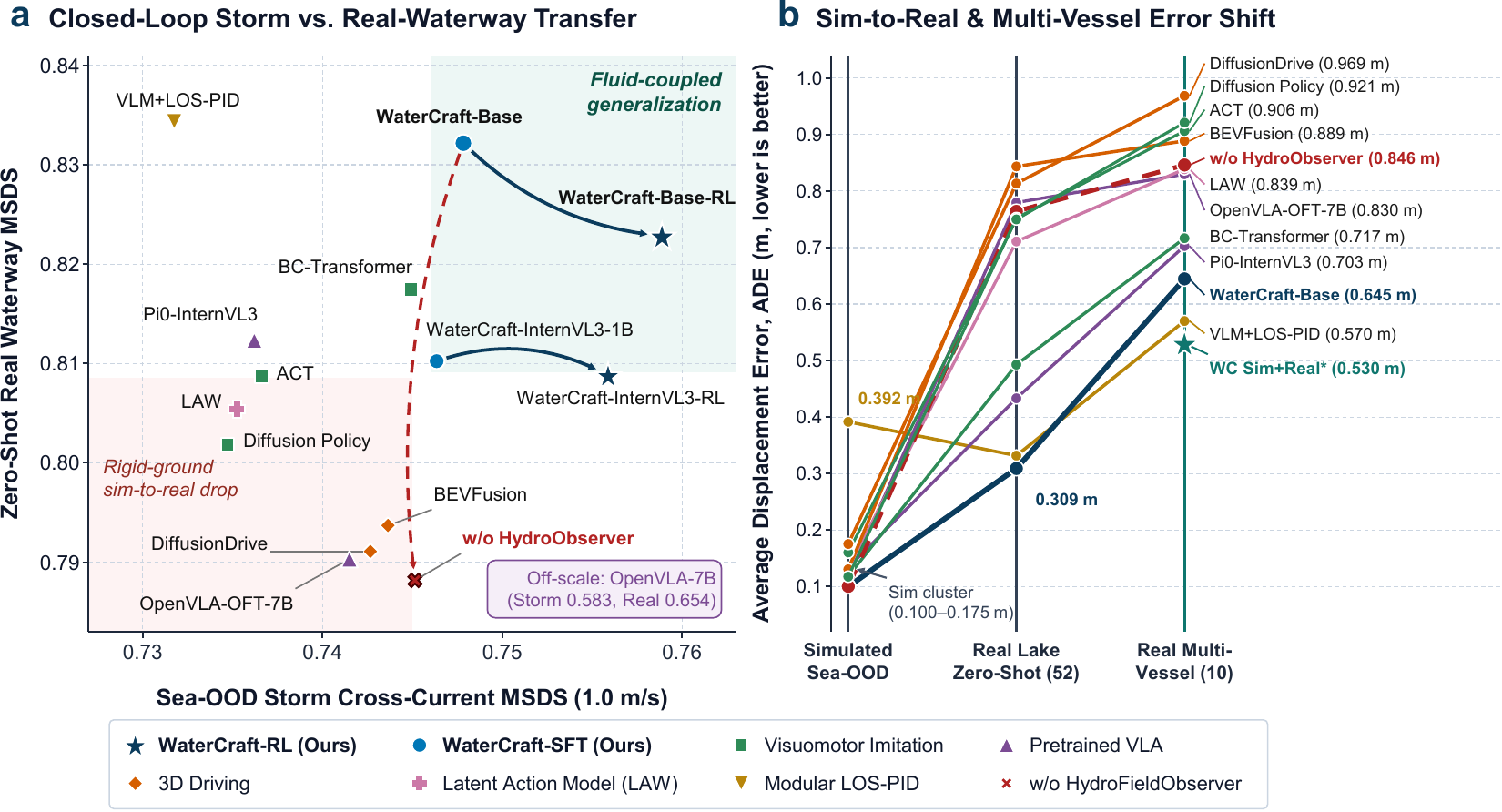}
\caption{\textbf{Six-paradigm closed-loop, real-lake and real multi-vessel encounter benchmark.} \textbf{a}, Closed-loop 1.0 m/s storm MSDS ($n = 37{,}585$ Sea-OOD windows) versus zero-shot real-waterway HydroArena MSDS ($n = 854$ windows) across model families. Solid dark-blue arrows indicate Stage-2 ReinFlow-GRPO gains from supervised circles to RL stars, and the dashed red arrow marks HydroFieldObserver ablation (red cross). \textbf{b}, Three-stage open-loop average displacement error (ADE) shift from simulated Sea-OOD ($n = 52{,}157$ windows) to held-out zero-shot real inland lake ($n = 1{,}185$ windows, 52 runs) and strictly held-out second-waterway real multi-vessel COLREGs encounters ($n = 286$ windows, 10 runs), including cross-waterway WaterCraft Sim+Real transfer (teal star).}
\label{fig:benchmark}
\end{figure}

Using USVDrive, we evaluate five fluid-coupled WaterCraft variants against 10 primary competing policies (12 competing learning baselines in total across Tables~\ref{tab:si_full_openloop} and~\ref{tab:si_full_closedloop}) spanning five autonomy families (Fig.~\ref{fig:benchmark} and Table~\ref{tab:main_benchmark}). Every policy uses identical preprocessing, normalization and closed-loop physics, and automated audits verify convergence across all 36 checkpoints (Fig.~\ref{fig:si_rl_conv}d and Table~\ref{tab:si_convergence}). Beyond open-loop evaluation across 52,157 Sea-OOD and 1,185 held-out real-waterway windows, every policy runs across 84,632 trace-driven closed-loop windows (37,585 Sea-OOD and 854 real-waterway) in our identified planar digital-twin arena (HydroArena). Over each 3.2 s rollout, HydroArena integrates twin-thruster forces, rigidly reprojects three-dimensional lidar obstacles into the drifted hull frame at the 1.6 s midpoint and rolls forward drift history to score recovery using the Maritime Surface Driving Score (MSDS), which enforces hard collision avoidance while exempting up-current bow crabbing from heading penalties.

\begin{table}[t]
\caption{\textbf{Primary paradigm comparison and component ablations across USVDrive v1.0.} All rows share 16-step (1.6 s) action horizons, normalization and 32-step (3.2 s) HydroArena closed-loop physics across 52,157 open-loop and 37,585 closed-loop Sea-OOD windows, 1,185 open-loop and 854 closed-loop real inland-lake windows and 286 held-out real multi-vessel encounter windows (Real-E). Best values across primary 16-step policies are shown in bold.}
\label{tab:main_benchmark}
\fontsize{6.8}{8.6}\selectfont
\setlength{\tabcolsep}{1.5pt}
\begin{tabular*}{\textwidth}{@{\extracolsep{\fill}}lcccccccccc@{}}
\toprule
Model (Family) & Norm & Sea ADE/FDE & DiffThr & Nom & Storm & Slip & Flip & Real & Real-E & Real \\
 & L1$\downarrow$ & (m)$\downarrow$ & (N)$\downarrow$ & MSDS$\uparrow$ & MSDS$\uparrow$ & (m)$\downarrow$ & (Hz)$\downarrow$ & ADE$\downarrow$ & ADE$\downarrow$ & MSDS$\uparrow$ \\
\midrule
\multicolumn{11}{@{}l}{\textit{WaterCraft (Ours, fluid-coupled proprioceptive autonomy)}} \\
\textbf{WaterCraft-Base (SFT)} & \textbf{0.0496} & \textbf{0.100}/\textbf{0.246} & \textbf{71.2} & 0.9171 & 0.7478 & 0.724 & 0.034 & \textbf{0.309} & 0.645 & 0.8322 \\
\textbf{WaterCraft-Base-RL} & 0.0645 & 0.171/0.325 & 83.4 & \textbf{0.9277} & \textbf{0.7589} & 0.713 & 0.038 & 0.368 & 0.628 & 0.8228 \\
WaterCraft-InternVL3-1B & 0.0512 & 0.102/0.254 & 72.3 & 0.9151 & 0.7464 & 0.733 & 0.027 & 0.529 & 0.822 & 0.8102 \\
WaterCraft-InternVL3-RL & 0.0659 & 0.169/0.342 & 82.9 & 0.9232 & 0.7559 & 0.711 & \textbf{0.023} & 0.512 & 0.760 & 0.8088 \\
WaterCraft-Sim2Real-RL$^*$ & 0.0628 & 0.161/0.332 & 86.6 & 0.9262 & 0.7585 & \textbf{0.699} & 0.046 & $-$ & \textbf{0.538}$^\dagger$ & 0.8038 \\
\midrule
\multicolumn{11}{@{}l}{\textit{Competing paradigms trained on identical USVDrive splits}} \\
BC-Transformer (Imit.)~\cite{shafiullah2022bet} & 0.0540 & 0.118/0.273 & 74.6 & 0.9124 & 0.7449 & 0.750 & 0.034 & 0.493 & 0.717 & 0.8174 \\
ACT CVAE (Imit.)~\cite{zhao2023act} & 0.0572 & 0.117/0.298 & 76.1 & 0.9020 & 0.7366 & 0.733 & \textbf{0.023} & 0.752 & 0.906 & 0.8087 \\
Diffusion Policy (Imit.)~\cite{chi2024diffusion} & 0.0861 & 0.160/0.420 & 103.1 & 0.8929 & 0.7347 & 0.764 & 0.106 & 0.750 & 0.921 & 0.8018 \\
Pi0-InternVL3 (VLA)~\cite{rss2025_avisionlanguagea,zhu2025internvl3} & 0.0676 & 0.133/0.335 & 92.3 & 0.9014 & 0.7362 & 0.742 & 0.103 & 0.433 & 0.703 & 0.8123 \\
OpenVLA-OFT-7B (VLA)~\cite{kim2025openvlaoft} & 0.0534 & 0.117/0.281 & 73.3 & 0.9098 & 0.7415 & 0.760 & 0.033 & 0.780 & 0.830 & 0.7903 \\
OpenVLA-7B (VLA)~\cite{kim2024openvla} & 0.2286 & 1.357/2.535 & 119.0 & 0.7275 & 0.5831 & 1.033 & 0.002 & 0.781 & 1.625 & 0.6537 \\
BEVFusion-TransF. (3D)~\cite{liu2023bevfusion,chitta2023transfuser} & 0.0542 & 0.131/0.280 & 74.1 & 0.9118 & 0.7436 & 0.769 & 0.039 & 0.844 & 0.889 & 0.7937 \\
DiffusionDrive (3D)~\cite{liao2025diffusiondrive} & 0.0652 & 0.175/0.368 & 86.4 & 0.9033 & 0.7427 & 0.776 & 0.029 & 0.813 & 0.969 & 0.7911 \\
LAW (Latent Action)~\cite{xia2026drivelaw} & 0.0668 & 0.132/0.332 & 90.6 & 0.9002 & 0.7352 & 0.748 & 0.108 & 0.711 & 0.839 & 0.8054 \\
VLM + LOS-PID (Mod.)~\cite{fossen2015tcst,lin2026language} & 0.1100 & 0.392/0.779 & 112.6 & 0.8888 & 0.7318 & 0.938 & 0.203 & 0.332 & 0.570 & \textbf{0.8343} \\
\midrule
\multicolumn{11}{@{}l}{\textit{WaterCraft-Base component ablations}} \\
w/o FluidDriftRollout & 0.0506 & 0.103/0.252 & 72.1 & 0.9153 & 0.7482 & 0.714 & 0.031 & 0.384 & 0.754 & 0.8226 \\
w/o DegGate \& Gravity & 0.0508 & 0.102/0.251 & 72.4 & 0.9170 & 0.7498 & 0.702 & 0.031 & 0.392 & 0.777 & 0.8343 \\
w/o Fluid-Warped Anchors & 0.0804 & 0.169/0.397 & 104.2 & 0.9064 & 0.7385 & 0.748 & 0.031 & 0.542 & 0.596 & 0.7960 \\
w/o HydroFieldObserver & 0.0502 & 0.100/0.249 & 72.0 & 0.9132 & 0.7452 & 0.743 & 0.034 & 0.764 & 0.846 & 0.7882 \\
\bottomrule
\end{tabular*}
\vspace{3pt}\par\noindent\scriptsize $^*$WaterCraft-Sim2Real-RL co-trains on inland-lake Session 1 (excluded from zero-shot lake ADE) yet has zero exposure to the second-waterway multi-vessel encounter suite (Real-E). $^{\dagger}$Supervised WaterCraft Sim+Real ($k = 36$) achieves 0.530 m cross-waterway Real-E ADE (51.7\% SR@1m), and WaterCraft-SmolVLM2-500M leads strict sim-to-real zero-shot Real-E ADE at 0.604 m (Table~\ref{tab:si_real_encounter}). Single-step autoregressive OpenVLA-Discrete ($H = 1$, 540.0 ms per step) is reported in Tables~\ref{tab:si_full_openloop} and~\ref{tab:si_full_closedloop}.
\end{table}

Across all real-time-capable 16-step policies on unseen sea states, WaterCraft variants rank consistently highest (Fig.~\ref{fig:benchmark}a and Table~\ref{tab:main_benchmark}). Over 37,585 Sea-OOD windows (95\% confidence interval half-width below 0.0015 MSDS), supervised WaterCraft-Base reaches 0.9171 nominal MSDS (86.3\% task success) and 0.7478 storm MSDS under an added 1.0 m/s cross-current, while achieving the lowest open-loop normalized action error (0.0496), average displacement error (ADE, 0.100 m), 1.6 s final displacement error (FDE, 0.246 m) and differential thrust error (71.2 N) alongside 97.7\% instruction compliance. Closed-loop group-relative policy optimization (ReinFlow-GRPO) elevates WaterCraft-Base-RL to 0.9277 nominal MSDS (87.8\% success) and 0.7589 storm MSDS with 99.2\% collision-free survival. Consistent gains appear across variants, with WaterCraft-Sim2Real-RL reaching 0.9262 nominal and 0.7585 storm MSDS and WaterCraft-InternVL3-RL reaching 0.9232 nominal and 0.7559 storm MSDS. Disaggregating closed-loop storm resilience across individual environmental stressor axes confirms that this advantage holds uniformly across visibility and hydrodynamic disturbances (Fig.~\ref{fig:si_stressor_decomp}a and Table~\ref{tab:si_stressor_groups}). WaterCraft-Base holds open-loop in-distribution trajectory error within a tight band across calm daytime (0.078 m), dense marine fog (0.087 m), current-and-wave forcing (0.107 m) and low-light night conditions (0.119 m), while WaterCraft-Base-RL leads storm MSDS across compound Sea-OOD fog-and-current (0.7513), night-and-current (0.7578) and storm wave-and-current forcing (0.7650). By contrast, single-step autoregressive OpenVLA-Discrete ($H = 1$) reaches 0.7634 storm MSDS only under idealized zero-latency 10 Hz replanning, requiring 17.3 s of server compute per 3.2 s window and holding stale commands across five control steps under real-time execution (Tables~\ref{tab:si_full_openloop} and~\ref{tab:si_full_closedloop}).

Baseline error diagnostics explain why competing paradigms break down when transferred from rigid roads to moving water (Table~\ref{tab:main_benchmark} and Appendix~\ref{sec:si_arch}). Among visuomotor imitation policies, deterministic BC-Transformer~\cite{shafiullah2022bet} (0.118 m Sea-OOD ADE, 0.9124 nominal MSDS) and latent-variable ACT CVAE~\cite{zhao2023act} (0.117 m ADE, 0.9020 MSDS) track smooth average paths in simulation yet lack explicit drift state estimation, causing regression outputs to average across opposing cross-flow modes. Noise-initialized Diffusion Policy~\cite{chi2024diffusion} (0.160 m ADE, 103.1 N differential thrust error, 0.8929 MSDS) and VLA flow baseline Pi0-InternVL3~\cite{rss2025_avisionlanguagea,zhu2025internvl3} (0.133 m ADE, 92.3 N thrust error, 0.9014 MSDS) start every control cycle from isotropic Gaussian white noise, leaving residual high-frequency thruster chatter even after 10 to 16 denoising iterations. Within the seven-billion-parameter VLA family, replacing autoregressive 256-bin tokenization in OpenVLA-7B~\cite{kim2024openvla} (1.357 m ADE, 0.7275 MSDS, 33.9\% success at 789.6 ms latency) with parallel continuous L1 regression in OpenVLA-OFT-7B~\cite{kim2025openvlaoft} restores competitive simulation tracking (0.117 m ADE, 0.9098 MSDS at 137.8 ms), yet neither model encodes hull sideslip dynamics. Three-dimensional driving planners BEVFusion-TransFuser~\cite{liu2023bevfusion,chitta2023transfuser} (0.131 m ADE) and DiffusionDrive~\cite{liao2025diffusiondrive} (0.175 m ADE) project observations onto a static horizontal plane without inertial wave leveling and rely on zero-sideslip anchors. Generic latent action model LAW~\cite{xia2026drivelaw} (0.132 m ADE, 90.6 N thrust error) spends capacity modeling chaotic surface reflections rather than subsurface forces, whereas modular VLM + LOS-PID~\cite{fossen2015tcst,lin2026language,wu2026rivervln} (0.392 m ADE, 112.6 N thrust error) suffers a 0.938 m planning-to-actuation slip gap because proportional line-of-sight steering assumes zero lateral drift.

This performance gap widens sharply during strict zero-shot transfer to real-waterway recordings from the flow-sensorless catamaran (Fig.~\ref{fig:benchmark}b, Fig.~\ref{fig:si_stressor_decomp}b and Table~\ref{tab:si_stressor_groups}). Trained purely on simulation, WaterCraft-Base achieves the lowest zero-shot real ADE (0.309 m, 77.0\% SR@1m) among 16-step models and leads all end-to-end learning baselines in the identified real-vessel HydroArena twin (0.8322 MSDS). Disaggregating transfer across the four real-waterway operational maneuver groups reveals an even starker separation on long voyages. WaterCraft-Base sustains balanced accuracy across shoreline and intense sun-glare routes (Group N: 0.274 m ADE, 83.6\% SR@1m), uninterrupted 100 to 242 m six-leg patrols around natural shoreline and in-lake landmarks (Group L: 0.360 m ADE, 70.1\% SR@1m), short shoreline-recovery maneuvers (Group S: 0.276 m, 70.0\% SR@1m) and precision turn-and-stop maneuvers (Group T: 0.281 m, 69.0\% SR@1m). Conversely, rigid-ground driving planners and uncoupled VLA policies collapse on 242 m six-leg patrols despite receiving identical multimodal training splits (Table~\ref{tab:si_baseline_parity}): Group L zero-shot SR@1m drops to 6.2\% for BEVFusion-TransFuser (0.981 m ADE), 7.9\% for ACT CVAE (0.936 m), 9.4\% for OpenVLA-OFT-7B (0.921 m), 10.4\% for LAW (0.871 m), 12.3\% for Diffusion Policy (0.879 m), 13.5\% for DiffusionDrive (0.932 m), 18.1\% for BC-Transformer (0.516 m) and 28.3\% for Pi0-InternVL3 (0.505 m). Although modular VLM + LOS-PID reaches 0.8343 nominal MSDS inside the obstacle-free, weak-current lake twin, it incurs higher open-loop trajectory error (0.332 m versus 0.309 m) and sixfold higher electronic speed controller (ESC) polarity reversals (0.203 Hz versus 0.034 Hz). Rigid-ground simulation scores therefore fail to predict real-waterway transfer without explicit fluid-field coupling.

Disaggregating all 27 converged policies across every USVDrive task partition and evaluating zero-shot transfer onto the held-out real multi-vessel COLREGs encounter suite (Group E, 10 voyages across a second natural waterway) confirms that this advantage spans both simulated missions and interactive maritime traffic (Fig.~\ref{fig:benchmark}b, Table~\ref{tab:main_benchmark}, Figs.~\ref{fig:si_stressor_decomp}b and~\ref{fig:si_pertask_encounters} and Tables~\ref{tab:si_pertask_all} and~\ref{tab:si_real_encounter}). Across all 12 simulated task categories (base multi-vessel teleoperation, unit and composite quantitative maneuvers, semantic navigation classes N1 through N8 and high-wind storm forcing), supervised WaterCraft variants lead open-loop tracking uniformly (with WaterCraft-Qwen2.5-VL-3B reaching 0.162 m and WaterCraft-Base 0.168 m Sea-OOD ADE on teleoperated base channel encounters versus 0.202 m for OpenVLA-OFT-7B, 0.217 m for BC-Transformer, 0.286 m for DiffusionDrive and 0.370 m for BEVFusion-TransFuser), while WaterCraft variants sweep 1.0 m/s closed-loop storm MSDS across all 11 Sea-OOD tasks (11-task macro mean 0.753 for WaterCraft-InternVL3-RL and 0.752 for WaterCraft-Base-RL versus 0.582 to 0.734 across all competing paradigms, reaching 0.729 on base encounters, 0.728 on station-keeping N6, 0.772 on storm transit and 0.789 on composite maneuvers). On the unseen real multi-vessel encounter suite spanning head-on meetings (Rule 14), crossing give-way and stand-on passages (Rules 15 and 17), overtaking (Rule 13) and mid-encounter dynamic replanning, pure simulation-trained WaterCraft-Base achieves 0.645 m ADE (46.9\% SR@1m, 0.7666 nominal MSDS and 0.02 Hz storm reversals), and WaterCraft-SmolVLM2-500M reaches 0.604 m ADE (cutting error by 19\% and heading error fourfold from $9.4^\circ$ to $2.3^\circ$ relative to same-backbone SmolVLA-500M). Adapting solely on 36 single-boat lake runs (WaterCraft Sim+Real) transfers positively to unseen second-waterway multi-vessel traffic without forgetting, cutting encounter ADE another 18\% to 0.530 m (0.538 m and 54.9\% SR@1m with 0.7776 nominal MSDS in WaterCraft-Sim2Real-RL). By contrast, all end-to-end baselines fall to 16.4\% to 25.2\% SR@1m (0.703 to 0.969 m ADE, with OpenVLA-7B at 1.625 m and 1.7\% SR@1m), while ablating FluidDriftRollout (+17\% to 0.754 m), degradation gating (+20\% to 0.777 m) or HydroFieldObserver (+31\% to 0.846 m, halving SR@1m to 22.0\%) degrades encounter tracking monotonically. Across all policies, error tracks interactive kinematic difficulty from head-on passing (0.378 to 0.400 m) through crossing (0.500 to 0.689 m) and dynamic replanning (0.573 to 0.713 m) to close-range overtaking (0.621 to 0.705 m). Moreover, when 6.4 s optical glare blackouts strike mid-encounter, HydroMemory rejects 100.0\% of corrupted frames and rescues tracking, lifting SR@1m from 25.0\% to 47.5\% zero-shot and from 20.0\% to 67.5\% cross-waterway while cutting ADE by 28\% to 34\% (Table~\ref{tab:si_real_encounter}).

\subsection{Decomposed Maritime Skills and Temporal Drift Growth}
\label{subsec:decomposed_skills}

To test whether fluid-coupled control strengthens dynamic transit and delicate hover symmetrically rather than trading one against the other, we decompose closed-loop Sea-OOD rollouts into corridor transit tasks and precision station-keeping tasks alongside all six MSDS sub-scores (Fig.~\ref{fig:si_stressor_decomp}c,d and Table~\ref{tab:si_skill_horizon}). Transit corridors require sustained surge momentum and continuous lateral crab compensation around obstacles, whereas station-keeping within a 2.75 m radius and $10^\circ$ bow-heading tolerance demands delicate thrust equilibrium where residual velocity noise immediately pushes an underactuated hull off station. Across 37,585 closed-loop windows, WaterCraft-Base excels at both primitives simultaneously, achieving 85.7\% transit corridor success (0.212 m cross-track error) and 93.6\% station-keeping success (0.589 m terminal hold error). Stage-2 ReinFlow-GRPO raises transit success to 87.6\% (0.211 m cross-track error in WaterCraft-Base-RL and 0.205 m in WaterCraft-InternVL3-RL) while retaining 90.6\% station-keeping success and tripling storm station-keeping retention under 1.0 m/s cross-currents (2.3\% versus 0.5\%, whereas VLM + LOS-PID drops to 0.0\%). By contrast, noise-initialized generative policies suffer a sharp behavioral asymmetry: Diffusion Policy reaches 80.2\% transit success yet collapses to 68.1\% station-keeping with a 1.709 m hold error, nearly three times worse than WaterCraft-Base, while Pi0-InternVL3 (0.916 m), SmolVLA-500M (0.961 m) and LAW (0.885 m) exhibit similar jitter-driven settling loss. Inspecting the six MSDS sub-scores confirms that WaterCraft-Base-RL leads simultaneously in effective progress ($S_{\text{EP}} = 0.863$ versus $0.800$ to $0.829$ in baselines) and kinodynamic plan-to-propulsion synchronization ($S_{\text{Sync}} = 0.954$ versus $0.835$ in VLM + LOS-PID and $0.910$ in DiffusionDrive), while WaterCraft-Base attains 0.993 wave-thruster economy ($S_{\text{Wave}}$ versus $0.952$ in SmolVLA-500M).

Decomposing real-waterway open-loop error across prediction horizons ($0.5\text{ s}$, $1.0\text{ s}$ and $1.6\text{ s}$) and body-frame along-track, cross-track and heading errors clarifies how unmodeled drift compounds over time (Fig.~\ref{fig:si_stressor_decomp}c and Table~\ref{tab:si_skill_horizon}). WaterCraft-Base maintains gentle near-linear displacement growth across the 16-step chunk (0.185 m at $0.5\text{ s}$, 0.351 m at $1.0\text{ s}$ and 0.575 m at $1.6\text{ s}$, reaching 40.9\% SR@0.5m, 77.0\% SR@1m and 99.2\% SR@2m with 0.224 m along-track MAE, 0.167 m cross-track MAE and $4.80^\circ$ heading error), closely matched at eight-billion-parameter scale by WaterCraft-InternVL3-8B (0.229, 0.394 and 0.608 m with $4.70^\circ$ heading error). Removing HydroFieldObserver immediately doubles $0.5\text{ s}$ error to 0.350 m and unleashes super-linear drift runaway to 0.876 m at $1.0\text{ s}$ and 1.611 m at $1.6\text{ s}$ (0.686 m along-track MAE and only 54.8\% SR@2m). Uncoupled baselines suffer the same super-linear divergence over 1.6 s on real water, reaching 1.736 m in OpenVLA-OFT-7B, 1.623 m in BEVFusion-TransFuser, 1.602 m in Diffusion Policy and 1.578 m in DiffusionDrive. Holding the 500 M SmolVLM2 backbone fixed isolates the controller architecture directly: replacing 10-step Gaussian flow in SmolVLA-500M ($0.311 \to 0.766 \to 1.347\text{ m}$ and $8.69^\circ$ heading error) with WaterCraft fluid modules cuts $1.6\text{ s}$ endpoint error by 39\% to 0.819 m and lowers heading error by 40\% to $5.18^\circ$.

\subsection{Hull-Dynamics Fluid Sensing, Causal Ablations and Selective Physical Memory}
\label{subsec:mechanism_memory}

To isolate why WaterCraft transfers without flow sensors, we probe internal physical representations across 20 WaterCraft checkpoints and 25 scenarios with 100\% ADCP masking at test time (Fig.~\ref{fig:si_physics_probes}a to c and Table~\ref{tab:si_physics_probes}). Using only 1.6 s of hull thrust-to-motion residuals, HydroFieldObserver reconstructs unseen currents in WaterCraft-Base with 0.091 m/s MAE (0.530 non-zero cosine alignment) on Test-ID, 0.078 m/s MAE (0.405 cosine) on Sea-OOD and 0.132 m/s MAE (0.438 cosine) on Scene-OOD. Paired with SmolVLM2-500M, InternVL3-2B or Qwen2.5-VL-3B backbones, blind current estimation sharpens to 0.059 to 0.060 m/s Sea-OOD MAE and 0.637 to 0.651 cosine alignment (0.728 to 0.734 on Test-ID). Concurrently, the self-supervised disturbance wrench norm tracks physical forcing monotonically without force labels (Fig.~\ref{fig:si_physics_probes}b), rising from 1.96 in calm water to 2.40 in storm surf and 2.58 in triple-stressor night-fog-wave channels, and scaling on the real lake boat from 2.02 in turns to 2.48 across 242 m patrols. Meanwhile, the modality reliability gate zeroes the missing depth branch identically on the real boat ($\alpha_{\text{depth}} = 0.000$) while trusting gravity-leveled dual lidar ($\alpha_{\text{lidar}} = 0.815$) over glare-exposed RGB ($\alpha_{\text{rgb}} = 0.782$, Fig.~\ref{fig:si_physics_probes}c).

\begin{figure}[t]
\centering
\includegraphics[width=\textwidth]{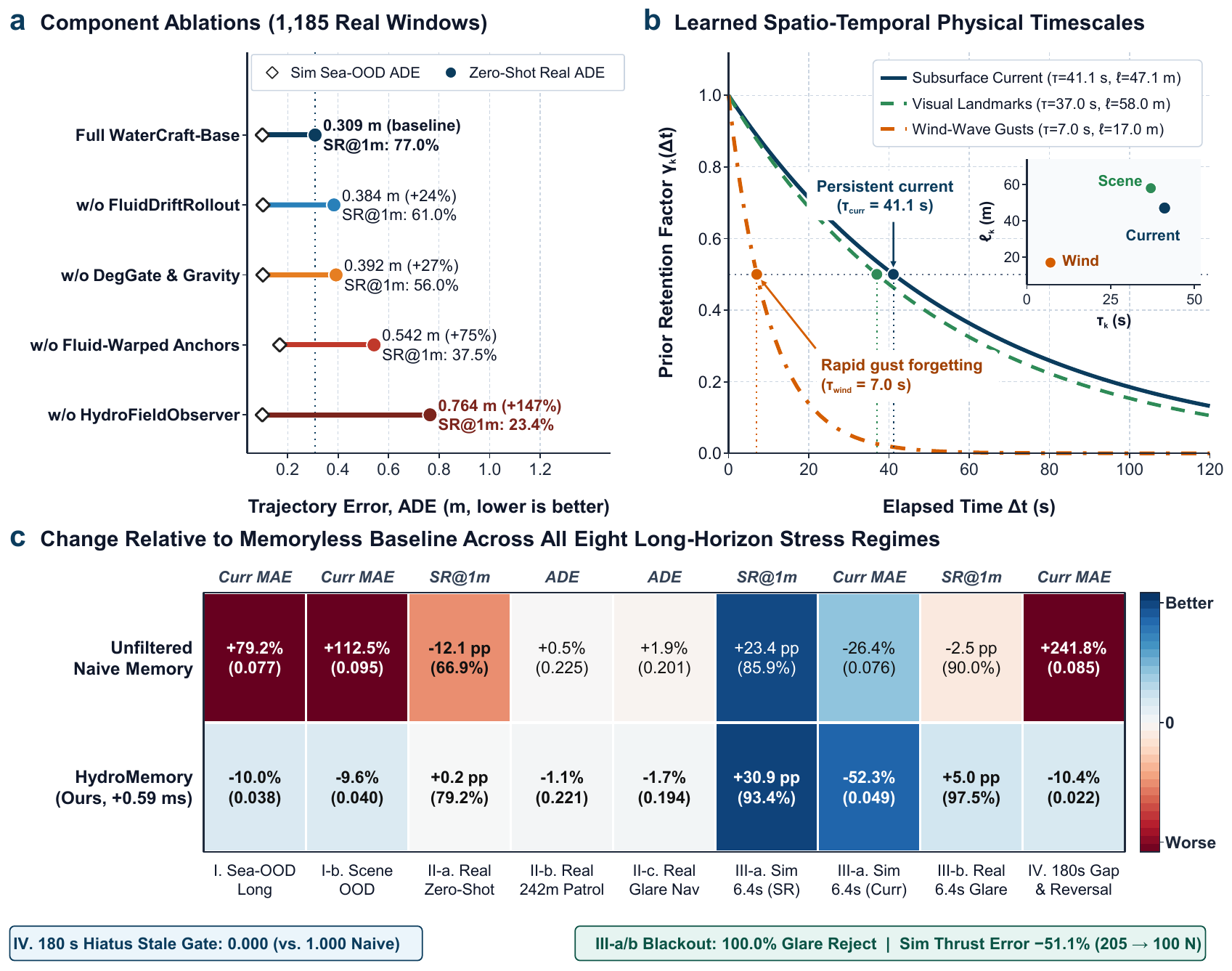}
\caption{\textbf{Component ablations and HydroMemory selective physical memory.} \textbf{a}, Ablations across $n = 1{,}185$ held-out real-waterway windows (filled circles) versus $n = 52{,}157$ simulated Sea-OOD windows (open diamonds) reveal a 147\% real error surge without HydroFieldObserver despite flat simulation error. \textbf{b}, Learned Ornstein-Uhlenbeck retention curves and spatial correlation lengths (inset) separate persistent currents (solid navy curve) from transient wind-wave gusts (dot-dashed orange curve) and visual landmarks (dashed green curve). \textbf{c}, Relative metric shifts versus memoryless WaterCraft across all eight sequential stress regimes (blue denotes improvement, red denotes degradation).}
\label{fig:ablation_memory}
\end{figure}

Component ablations across 1,185 held-out real-waterway windows confirm that every physical mechanism contributes causally (Fig.~\ref{fig:ablation_memory}a and Table~\ref{tab:main_benchmark}). Removing FluidDriftRollout raises real ADE by 24\% (0.309 to 0.384 m, 61.0\% SR@1m), and removing degradation gating and lidar gravity leveling raises real ADE by 27\% (0.392 m, 56.0\% SR@1m). Replacing two-step fluid-warped bridging with 10-step Gaussian rectified flow degrades Sea-OOD ADE by 69\% (0.169 m), doubles open-loop chunk reversals (0.09 to 0.18 Hz) and increases real ADE by 75\% (0.542 m, 37.5\% SR@1m). Most decisively, removing HydroFieldObserver leaves simulated Sea-OOD ADE unchanged at 0.100 m yet inflates zero-shot real ADE by 147\% to 0.764 m, collapsing SR@1m from 77.0\% to 23.4\% and real MSDS from 0.8322 to 0.7882.

Because short-horizon proprioception cannot bridge multi-second optical blackouts, we evaluate our selective physical memory module, HydroMemory (+0.59 ms per chunk), across eight sequential 1.6 s streaming regimes against memoryless WaterCraft and unfiltered naive memory (Fig.~\ref{fig:ablation_memory}b,c and Table~\ref{edtab:hydromemory}). Without fixed time constants, end-to-end training spontaneously separates geo-fixed physical timescales: persistent currents learn a 41.1 s half-life (47.1 m correlation length), shoreline landmarks learn 37.0 s (58.0 m) and transient wind-wave gusts decay within 7.0 s (17.0 m). Across all eight stress regimes, HydroMemory resolves the persistence-versus-staleness trade-off. On multi-phase Sea-OOD voyages, HydroMemory cuts current MAE by 10.0\% (0.0428 to 0.0385 m/s), whereas ego-frame naive memory inflates current error by 79\% in Sea-OOD and 113\% in Scene-OOD. Across normal real-waterway streams (1,233 sequential chunks in Regime II-a plus II-b and II-c), precision gating preserves accuracy within 2 to 3 mm while preventing the 12.1 percentage-point SR@1m drop of naive memory (79.2\% versus 66.9\%). During 6.4 s simulated blackouts (Regime III-a), Bayesian admission rejects 100.0\% of corrupted frames, boosting SR@1m by 30.9 percentage points (62.5\% to 93.4\%) while halving thrust error (205.1 to 100.2 N) and current MAE (0.1031 to 0.0492 m/s). On 40 real glare-blackout windows (Regime III-b), HydroMemory lifts SR@1m from 92.5\% to 97.5\% (trading a higher mean ADE of 0.388 m versus 0.327 m during extended blindness), and after a 180 s hiatus with current reversal (Regime IV), hard signal-to-noise gating zeroes stale priors (0.000 weight, lowering current MAE by 10.4\% versus +242\% error inflation in naive memory).

\begin{table}[t]
\caption{\textbf{HydroMemory evaluation across eight long-horizon and non-stationary maritime stress regimes.} Each numeric cell lists values in order of Memoryless / Unfiltered Naive Memory / HydroMemory (+0.59 ms per chunk) over sequential 1.6 s episode chunks. Best per-regime values are highlighted in bold.}
\label{edtab:hydromemory}
\fontsize{6.8}{8.6}\selectfont
\setlength{\tabcolsep}{1.6pt}
\begin{tabular*}{\textwidth}{@{\extracolsep{\fill}}lccccc@{}}
\toprule
Stress Regime (Win.) & ADE (m)$\downarrow$ & SR@1m (\%)$\uparrow$ & DiffThr (N-eq.)$^{*}\downarrow$ & Curr MAE (m/s)$\downarrow$ & Diagnostic \\
\midrule
I. Sea-OOD Long (5,836) & 0.104/0.109/\textbf{0.102} & 94.1/94.7/\textbf{94.9} & 57.1/57.4/\textbf{57.0} & 0.0428/0.0767/\textbf{0.0385} & $-$10.0\% curr \\
I-b. Scene-OOD (346) & 0.352/\textbf{0.349}/\textbf{0.349} & 74.0/\textbf{74.3}/73.7 & \textbf{383.4}/385.0/383.5 & 0.0447/0.0950/\textbf{0.0404} & Naive +113\% \\
II-a. Real ZS (1,233) & \textbf{0.299}/0.387/0.301 & 79.0/66.9/\textbf{79.2} & 248.2/249.1/\textbf{248.1} & $-$ & Naive $-$12.1 pp \\
II-b. Real 242 m (400) & 0.224/0.225/\textbf{0.221} & 99.8/\textbf{100.0}/99.8 & \textbf{311.5}/314.5/312.4 & $-$ & FDE 0.364 m \\
II-c. Real Glare (750) & 0.197/0.201/\textbf{0.194} & \textbf{98.9}/98.8/98.8 & \textbf{226.1}/228.7/226.4 & $-$ & Lowest ADE \\
III-a. Sim Blackout (1,200) & 0.336/0.264/\textbf{0.204} & 62.5/85.9/\textbf{93.4} & 205.1/138.5/\textbf{100.2} & 0.1031/0.0759/\textbf{0.0492} & 100\% reject \\
III-b. Real Blackout (40) & 0.327/\textbf{0.311}/0.388 & 92.5/90.0/\textbf{97.5} & 393.6/\textbf{392.3}/398.8 & $-$ & 100\% reject \\
IV. 180 s Gap/Shift (1,800) & 0.126/0.124/\textbf{0.117} & 91.5/92.8/\textbf{93.6} & 64.4/65.0/\textbf{64.3} & 0.0249/0.0851/\textbf{0.0223} & Gate 0.000 \\
\bottomrule
\end{tabular*}
\vspace{3pt}\par\noindent\scriptsize $^*$On real-waterway splits (II-a to II-c and III-b), normalized ESC PWM commands ($(u_{\text{PWM}} - 1500)/400 \in [-1, 1]$) are expressed in unified 1,000 N WAM-V full-scale equivalents (1 N-eq. corresponds to $0.4\,\mu\text{s}$ differential PWM offset).
\end{table}

\subsection{Emergent Bow Crabbing and Storm Actuation Longevity}
\label{subsec:storm_crabbing}

\begin{figure}[t]
\centering
\includegraphics[width=\textwidth]{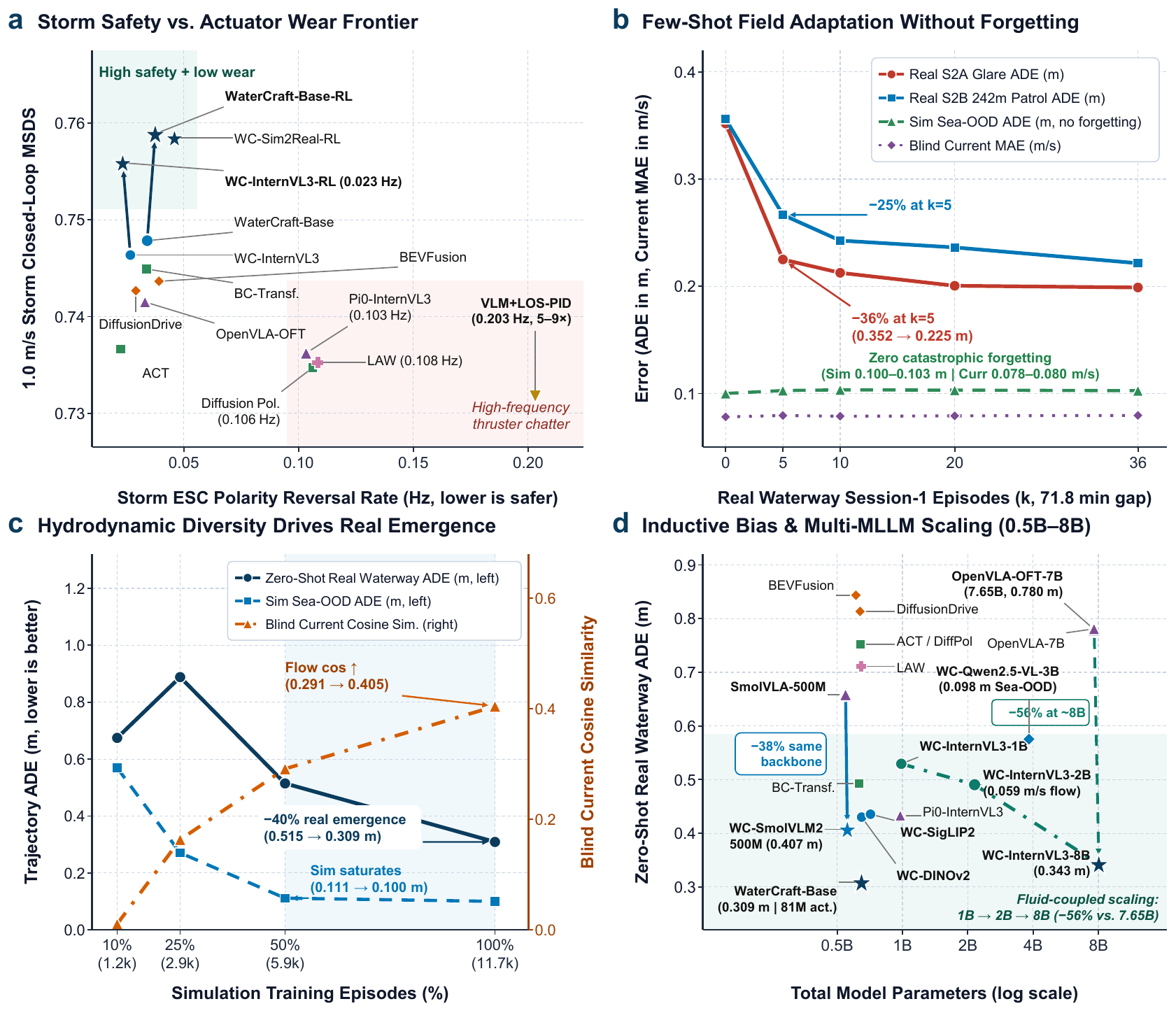}
\caption{\textbf{Storm actuation longevity, few-shot field transfer and scaling laws.} \textbf{a}, Closed-loop 1.0 m/s storm MSDS versus ESC polarity reversal frequency across $n = 37{,}585$ Sea-OOD windows, with solid dark-blue arrows showing ReinFlow-GRPO shifts toward high safety and low chatter. \textbf{b}, Cross-session real-waterway $k$-shot co-training (71.8 min gap between Session 1 and Session 2) reduces glare navigation (red circles) and 242 m patrol (blue squares) ADE rapidly at $k = 5$ with flat simulation Sea-OOD ADE (green triangles) and blind current MAE (purple diamonds). \textbf{c}, Nested simulation scaling shows zero-shot real ADE (solid navy circles) dropping 40\% after simulation error (dashed blue squares) saturates, driven by rising blind current cosine alignment (dot-dashed orange triangles). \textbf{d}, Zero-shot real-waterway ADE across 0.5 B to 8.0 B parameters highlights a 38\% same-backbone gain over SmolVLA-500M, monotonic InternVL3 scaling from 1 B to 8 B (dot-dashed teal trajectory) and a 56\% error cut at 8 B relative to OpenVLA-OFT-7B.}
\label{fig:storm_scaling}
\end{figure}

\begin{figure}[t]
\centering
\includegraphics[width=\textwidth]{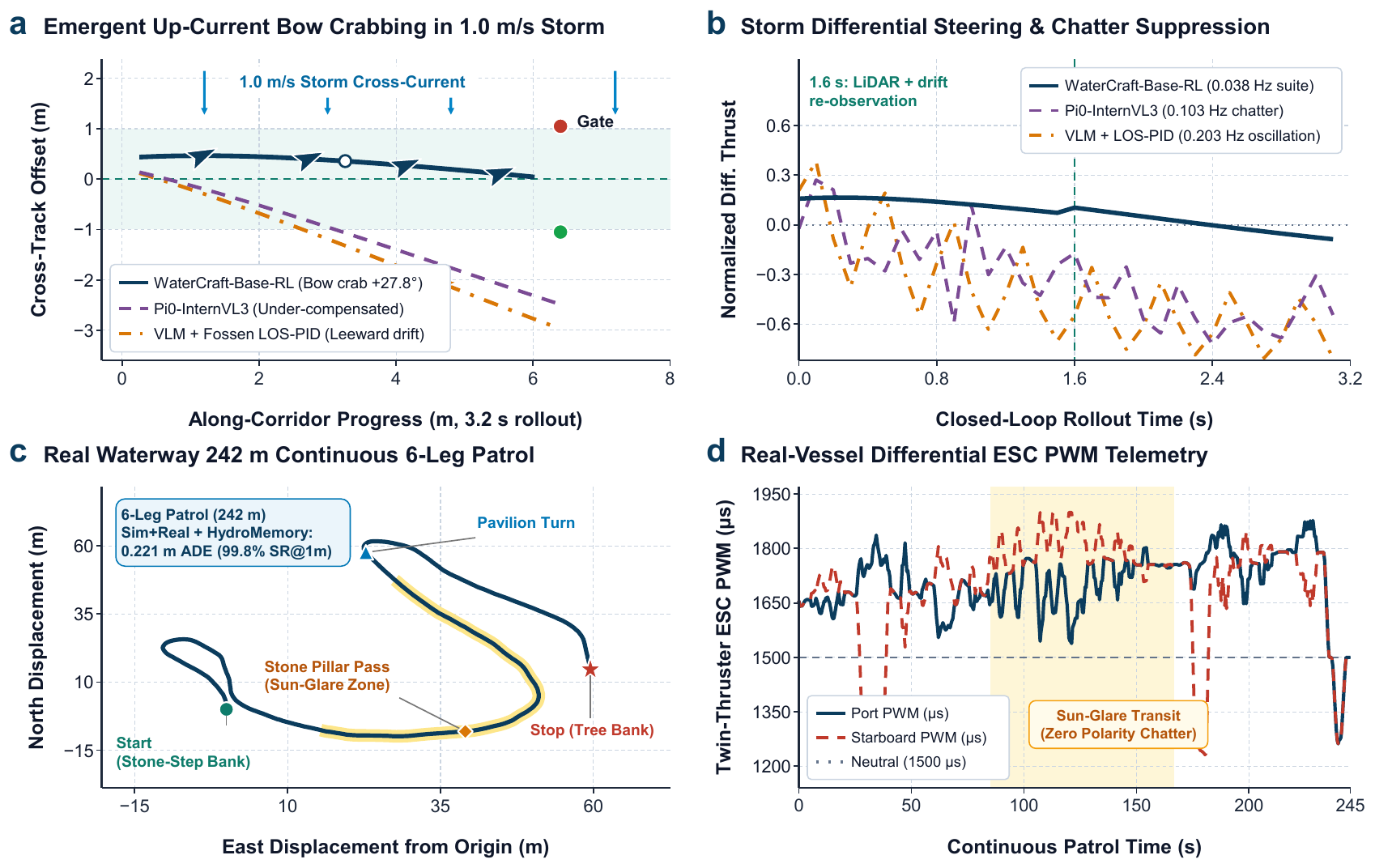}
\caption{\textbf{Closed-loop storm bow crabbing in HydroArena and real-waterway continuous patrol telemetry.} \textbf{a}, Overhead 3.2 s HydroArena gate transit under a 1.0 m/s lateral current showing emergent up-current bow crabbing by WaterCraft-Base-RL (solid navy track) versus leeward drift in noise-initialized and zero-sideslip baselines. \textbf{b}, Corresponding closed-loop normalized differential thrust waveforms across the 1.6 s lidar re-observation boundary. \textbf{c}, Recorded GNSS track of a 242 m six-leg real-waterway patrol across natural landmarks and an afternoon sun-glare zone (0.221 m open-loop ADE, 99.8\% SR@1m under Sim+Real WaterCraft with HydroMemory). \textbf{d}, Twin-thruster ESC PWM telemetry around the 1500 microsecond neutral baseline across the same voyage.}
\label{edfig:qual_crabbing}
\end{figure}

Sustained cross-currents expose a core limitation of pure behavioral cloning: small sideslip excursions push a vessel into off-corridor states absent from expert demonstrations. Fine-tuning the frozen-backbone two-step flow head with Stage-2 ReinFlow-GRPO against the crab-angle-exempt MSDS objective yields consistent closed-loop gains across all three WaterCraft backbones (Table~\ref{tab:main_benchmark}, Fig.~\ref{fig:storm_scaling}a, Fig.~\ref{edfig:qual_crabbing} and Fig.~\ref{fig:si_rl_conv}a to c). Across 600 online interaction steps ($G = 8$ counterfactual storm rollouts per state), group-best closed-loop MSDS climbs to 0.905 for both WaterCraft-Base-RL (step 120, 100.0\% collision-free survival, 0.398 KL divergence) and WaterCraft-InternVL3-RL (step 370, 100.0\% collision-free, 0.242 KL), and to 0.888 for WaterCraft-Sim2Real-RL (step 270). Pretrained MLLM conditioning keeps KL drift bounded throughout training (terminal KL 0.181), whereas validation-gated selection prevents late KL divergence after step 480 in WaterCraft-Base-RL (Fig.~\ref{fig:si_rl_conv}c). Deliberately loosening open-loop imitation (Sea-OOD ADE 0.100 to 0.171 m) lifts closed-loop storm MSDS from 0.7478 to 0.7589 with 99.2\% collision-free survival and narrows planning-to-actuation slip gaps down to 0.699 m (versus 0.938 m in VLM + LOS-PID and 1.033 m in OpenVLA-7B).

Closed-loop trajectories reveal emergent marine seamanship (Fig.~\ref{edfig:qual_crabbing}a,b and Fig.~\ref{fig:storm_scaling}a). Crossing narrow gates under 1.0 m/s lateral currents, WaterCraft-Base-RL autonomously angles its bow into the oncoming flow rather than pointing straight at geometric waypoints, raising up-current crabbing alignment from 25.6\% to 27.0\% to keep the hull inside the corridor while line-of-sight steering drifts leeward. Simultaneously, zero-noise fluid-warped bridging and wave-spectral smoothing hold closed-loop storm ESC polarity reversals to 0.023 Hz (WaterCraft-InternVL3-RL) and 0.038 Hz (WaterCraft-Base-RL), five to nine times lower than VLM + LOS-PID (0.203 Hz) and three to five times lower than noise-initialized policies including Pi0-InternVL3 (0.103 Hz), Diffusion Policy (0.106 Hz) and LAW (0.108 Hz). Across recorded 242 m real-waterway six-leg patrols around natural landmarks and intense afternoon glare, Sim+Real WaterCraft with HydroMemory sustains 99.8\% SR@1m and 0.221 m ADE (Fig.~\ref{edfig:qual_crabbing}c,d).

\subsection{Few-Shot Field Transfer, Data Scaling and Multi-Backbone Scaling}
\label{subsec:scaling}

We next examine scaling across real-world adaptation budget, simulation diversity and backbone architecture (Fig.~\ref{fig:storm_scaling}b to d and Table~\ref{edtab:scaling}). First, across the 71.8 min cross-session real-waterway gap (36 Session 1 runs to 42 held-out Session 2 runs), adding just five field episodes ($k = 5$) cuts Session 2A glare navigation ADE by 36\% (0.352 to 0.225 m) and Session 2B 242 m patrol ADE by 25\% (0.356 to 0.267 m), improving smoothly to 0.199 m and 0.222 m at $k = 36$ with zero catastrophic forgetting of simulated Sea-OOD tracking (0.100 to 0.103 m) or blind current accuracy (0.078 to 0.080 m/s). Second, nested simulation scaling from 10\% (1,170 episodes) to 100\% (11,699 episodes) reveals a physical emergence threshold (Fig.~\ref{fig:storm_scaling}c): simulated Sea-OOD ADE saturates near 50\% data (0.111 to 0.100 m), yet blind current cosine alignment climbs monotonically (0.011, 0.163, 0.291 and 0.405), cutting strict zero-shot real ADE another 40\% from 0.515 m to 0.309 m.

Third, swapping visual encoders and scaling pretrained multimodal large language model (MLLM) backbones from 0.5 B to 8.0 B parameters confirm that fluid-coupled inductive bias complements parameter scale (Fig.~\ref{fig:storm_scaling}d and Table~\ref{edtab:scaling}c). Holding SmolVLM2-500M fixed, adding WaterCraft fluid modules increases parameters by only 1.9\% (546.7 M to 556.9 M) yet cuts Sea-OOD ADE by 31\% (0.146 to 0.101 m) relative to SmolVLA-500M~\cite{shukor2025smolvla}, cuts zero-shot real ADE by 38\% (0.658 to 0.407 m), lowers differential thrust error by 28\% (100.3 to 72.1 N), halves open-loop reversals (0.218 to 0.099 Hz) and cuts latency by 44\% (213.8 to 119.4 ms). Self-supervised DINOv2-S/14~\cite{oquab2024dinov2} (0.100 m Sea-OOD, 0.335 m Scene-OOD, 0.430 m real) and SigLIP2-B/16~\cite{tschannen2025siglip2} (0.103 m Sea-OOD, 0.436 m real) transfer cleanly without re-tuning hydrodynamic losses. At larger scales, WaterCraft-Qwen2.5-VL-3B~\cite{bai2025qwen25vl} (3.83 B) achieves the best supervised simulation tracking (0.098 m Sea-OOD ADE, 70.9 N thrust error, 0.7522 supervised storm MSDS), while scaling within the InternVL3 family~\cite{zhu2025internvl3} from 1 B through 2 B (lowest blind current MAE, 0.059 m/s) to 8 B (8.04 B) monotonically lowers zero-shot real ADE from 0.529 m to 0.491 m and 0.343 m (0.8258 real MSDS), cutting error by 56\% relative to matched-scale OpenVLA-OFT-7B~\cite{kim2025openvlaoft} (7.65 B, 0.780 m).

\begin{table}[t]
\caption{\textbf{Hydrodynamic data scaling, cross-session few-shot transfer and multi-backbone scaling across 0.5 B to 8.0 B parameters.} Best values within each panel are highlighted in bold.}
\label{edtab:scaling}
\fontsize{7.0}{8.8}\selectfont
\setlength{\tabcolsep}{1.8pt}
\begin{tabular*}{\textwidth}{@{\extracolsep{\fill}}lcccccc@{}}
\toprule
\multicolumn{7}{@{}l}{\textbf{a. Nested simulation data scaling (WaterCraft-Base)}} \\
Scale (Episodes) & Norm L1$\downarrow$ & ID ADE$\downarrow$ & Sea ADE/FDE$\downarrow$ & Scene ADE$\downarrow$ & Real ADE$\downarrow$ & Flow MAE/Cos \\
\midrule
10\% (1,170) & 0.1975 & 0.617 & 0.569/1.309 & 0.576 & 0.675 & 0.373/0.011 \\
25\% (2,925) & 0.0784 & 0.284 & 0.271/0.458 & 0.462 & 0.888 & 0.116/0.163 \\
50\% (5,850) & 0.0542 & 0.112 & 0.111/0.271 & 0.357 & 0.515 & 0.095/0.291 \\
\textbf{100\% (11,699)} & \textbf{0.0496} & \textbf{0.097} & \textbf{0.100/0.246} & \textbf{0.346} & \textbf{0.309} & \textbf{0.078/0.405} \\
\midrule
\multicolumn{7}{@{}l}{\textbf{b. Cross-session real-waterway $k$-shot adaptation (71.8 min physical gap)}} \\
Session-1 Budget & Sim ID$\downarrow$ & Sea ADE$\downarrow$ & S2A Glare$\downarrow$ & S2B 242 m$\downarrow$ & Flow MAE$\downarrow$ & P50 (ms) \\
\midrule
$k = 0$ (Zero-shot) & \textbf{0.097} & \textbf{0.100} & 0.352 & 0.356 & \textbf{0.078} & 75.1 \\
$k = 5$ real eps. & 0.101 & 0.103 & 0.225 & 0.267 & 0.079 & 106.3 \\
$k = 10$ real eps. & 0.100 & 0.103 & 0.213 & 0.243 & 0.079 & 79.7 \\
$k = 20$ real eps. & 0.100 & 0.103 & 0.201 & 0.236 & 0.079 & 76.9 \\
\textbf{$k = 36$ (Full S1)} & 0.101 & 0.103 & \textbf{0.199} & \textbf{0.222} & 0.080 & 84.2 \\
\midrule
\multicolumn{7}{@{}l}{\textbf{c. Backbone agnosticism, same-backbone control and MLLM parameter scaling (0.5 B to 8.0 B)}} \\
Model (Backbone) & Params (M) & ID ADE$\downarrow$ & Sea ADE/FDE$\downarrow$ & Scene/Real$\downarrow$ & Flow MAE/Cos & P50 (ms) \\
\midrule
\textbf{WaterCraft-Base} & 647.6 & 0.097 & 0.100/0.246 & 0.346/\textbf{0.309} & 0.078/0.405 & \textbf{75.1} \\
WaterCraft-DINOv2-S/14 & 648.3 & 0.098 & 0.100/0.247 & \textbf{0.335}/0.430 & 0.073/0.482 & 90.9 \\
WaterCraft-SigLIP2-B/16 & 712.3 & 0.100 & 0.103/0.252 & 0.360/0.436 & 0.077/0.442 & 76.3 \\
WaterCraft-SmolVLM2-500M & 556.9 & 0.099 & 0.101/0.249 & 0.367/0.407 & 0.060/\textbf{0.651} & 119.4 \\
WaterCraft-InternVL3-1B & 987.6 & 0.102 & 0.102/0.254 & 0.367/0.529 & 0.070/0.413 & 249.1 \\
WaterCraft-InternVL3-2B & 2,150.2 & 0.098 & 0.101/0.250 & 0.389/0.491 & \textbf{0.059}/0.649 & 265.7 \\
WaterCraft-Qwen2.5-VL-3B & 3,829.7 & \textbf{0.095} & \textbf{0.098/0.243} & 0.348/0.575 & 0.060/0.637 & 318.3 \\
WaterCraft-InternVL3-8B & 8,040.2 & 0.102 & 0.105/0.257 & 0.349/0.343 & 0.068/0.394 & 187.5 \\
SmolVLA-500M (Same-VLM) & \textbf{546.7} & 0.138 & 0.146/0.361 & 0.403/0.658 & $-$ & 213.8 \\
OpenVLA-OFT-7B (Baseline) & 7,651.2 & 0.111 & 0.117/0.281 & 0.343/0.780 & $-$ & 137.8 \\
\bottomrule
\end{tabular*}
\end{table}

\subsection{Physical Limits of Cloud Models and Onboard Edge Autonomy}
\label{subsec:cloud_limits}

\begin{figure}[t]
\centering
\includegraphics[width=\textwidth]{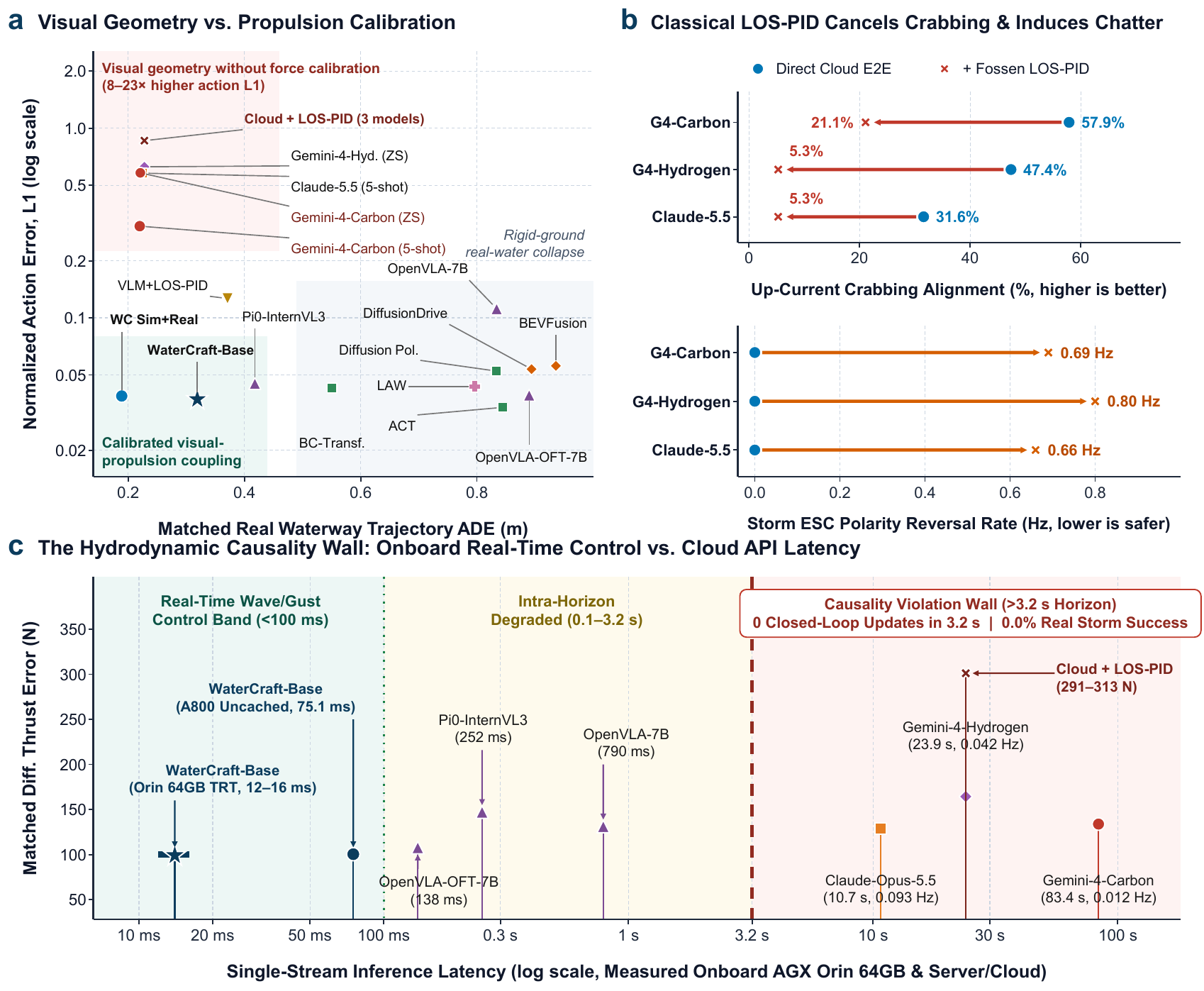}
\caption{\textbf{Physical limits of frontier cloud models versus onboard real-time control.} \textbf{a}, Matched-subset ($n = 140$ stratified windows) real-waterway ADE versus log-scale normalized action L1 error separates calibrated local actuation (lower-left mint band) from uncalibrated cloud propulsion (upper-left rose band). \textbf{b}, Adding memoryless Fossen LOS-PID (red crosses) cancels up-current crabbing alignment relative to direct cloud control (blue circles, top) and triggers 0.66 to 0.80 Hz ESC reversals (orange crosses, bottom). \textbf{c}, Log-scale single-stream inference latency versus differential thrust error delineates the 100 ms real-time band (mint) and the 3.2 s hydrodynamic causality wall (dashed crimson line), beyond which cloud endpoints complete zero closed-loop updates whereas Jetson AGX Orin 64GB TensorRT FP16 runs in 12 to 16 ms (dark-blue star).}
\label{fig:cloud}
\end{figure}

Finally, we test whether frontier cloud foundation models can replace specialized onboard marine policies by evaluating 22 configurations (13 local models plus Gemini-4-Carbon, Gemini-4-Hydrogen and Claude-Opus-5.5 across direct zero-shot, five-shot and modular LOS-PID modes) on an identical stratified subset of 140 open-loop windows and 40 closed-loop HydroArena scenarios (Fig.~\ref{fig:cloud}, Table~\ref{edtab:cloud_matched}, Fig.~\ref{fig:si_cloud_dualclock} and Table~\ref{tab:si_matched_cloud_full}). Open-loop results expose a stark visual-to-propulsion split (Fig.~\ref{fig:cloud}a). On real-waterway frames with static shorelines, cloud models achieve strong geometric waypoint accuracy (0.220 to 0.233 m ADE), yet trail WaterCraft-Base (0.220 m) on dynamic Sea-OOD waves (0.268 to 0.400 m) and suffer 8 to 23 times worse normalized action error (0.3045 to 0.8825 versus 0.0377) alongside 28\% to 212\% higher differential thrust error (128.7 to 313.2 N-eq. versus 100.4 N-eq.).

Routing cloud plans through memoryless proportional LOS-PID worsens hydrodynamic stability (Fig.~\ref{fig:cloud}b). Under idealized zero-latency simulation with explicit drift telemetry, direct cloud prompts achieve 31.6\% to 57.9\% up-current heading alignment with zero ESC reversals (0.000 Hz) yet still trail WaterCraft-Base in idealized real-waterway storm MSDS (0.2774 to 0.3233 versus 0.3685). Adding memoryless LOS-PID slashes up-current crabbing to 21.1\% (Gemini-4-Carbon) and 5.3\% (Gemini-4-Hydrogen and Claude-Opus-5.5), drops idealized storm MSDS to between 0.6450 and 0.6823 and triggers 0.66 to 0.80 Hz thruster chatter because proportional geometric steering cancels high-level crab angles over short gust horizons.

Dual-clock evaluation comparing idealized 0 ms simulation clocks against measured API wall-clock latencies reveals an unyielding physical causality wall (Fig.~\ref{fig:cloud}c and Fig.~\ref{fig:si_cloud_dualclock}c,d). Median single-stream cloud delays reach 10.7 s (Claude-Opus-5.5), 23.9 s (Gemini-4-Hydrogen) and 83.4 s (Gemini-4-Carbon), corresponding to 0.012 to 0.093 Hz refresh rates that exceed the 3.2 s hydrodynamic window by 3.3 to 26 times. Under a 1.0 m/s cross-current, waiting for one remote query incurs 10.8 to 83.4 m of unsteered lateral drift, so every cloud configuration receives zero closed-loop updates within 3.2 s and collapses into identical unsteered drift (2.044 m cross-track error, 0.0\% real-waterway storm success).

Direct hardware profiling across seven runtime configurations on a standalone NVIDIA Jetson AGX Orin 64GB module demonstrates how fluid-coupled local autonomy resolves this boundary (Table~\ref{edtab:jetson_main}, Fig.~\ref{fig:si_jetson_edge} and Table~\ref{tab:si_jetson}). Re-running the 566.6 M parameter BGE-M3 text encoder~\cite{chen2024bgem3} every step in PyTorch FP16 requires 140 to 160 ms (6 to 7 Hz), missing the 100 ms deadline for 10 Hz feedback. Caching frozen instruction embeddings once per voyage leg leaves an active 81.0 M parameter (12.9 GFLOPs) sensorimotor loop, immediately cutting PyTorch FP16 latency by 2.7 times to 50 to 60 ms (17 to 20 Hz, single-camera real inputs) and 65 to 75 ms (four-camera simulation inputs). Compiling this active vision, gravity-lidar, fluid-observer and two-step zero-noise DiT pipeline into TensorRT FP16 achieves a tenfold speedup to 12 to 16 ms (62 to 83 Hz, accumulating only 1.4 cm of storm drift per pass) for real-vessel inputs and 15 to 20 ms (50 to 67 Hz) for four-camera inputs. Even the 987.6 M parameter WaterCraft-InternVL3-1B model accelerates 4.8 times from 220 to 260 ms down to 40 to 55 ms (18 to 25 Hz) in TensorRT FP16, operating comfortably within 10 Hz helm timescales.

\begin{table}[t]
\caption{\textbf{Matched-subset comparison of local WaterCraft against frontier cloud models.} All rows are evaluated strictly on the identical 140 stratified open-loop windows (35 per split) and 40 closed-loop HydroArena scenarios (20 Sea-OOD and 20 real waterway) under 1.0 m/s storm cross-currents.}
\label{edtab:cloud_matched}
\fontsize{7.0}{8.9}\selectfont
\setlength{\tabcolsep}{1.7pt}
\begin{tabular*}{\textwidth}{@{\extracolsep{\fill}}lcccccccc@{}}
\toprule
Model and Deployment Mode & Norm & Sea ADE & Real ADE & DiffThr & Ideal Storm & Up-Crab & Flip Hz & A800 P50 \\
 & L1$\downarrow$ & (m)$\downarrow$ & (m)$\downarrow$ & (N-eq.)$\downarrow$ & MSDS$\uparrow$ & (Ideal, \%)$\uparrow$ & (Ideal)$\downarrow$ & (ms)$^{\dagger}\downarrow$ \\
\midrule
\textbf{WaterCraft-Base (Local)} & \textbf{0.0377} & \textbf{0.220} & 0.319 & \textbf{100.4} & 0.7478 / \textbf{0.3685} & 31.6 & \textbf{0.000} & 75.1 \\
WaterCraft Sim+Real ($k = 36$)$^*$ & 0.0387 & \textbf{0.220} & \textbf{0.189} & 101.0 & 0.7478 / 0.3457 & 31.6 & \textbf{0.000} & 84.2 \\
OpenVLA-OFT-7B (Local 7.65 B) & 0.0391 & 0.239 & 0.890 & 107.8 & 0.7415 / 0.3741 & 36.8 & \textbf{0.000} & 137.8 \\
DiffusionDrive (Local 3D) & 0.0536 & 0.313 & 0.894 & 121.3 & 0.7427 / 0.3701 & 26.3 & \textbf{0.000} & \textbf{56.8} \\
\midrule
Gemini-4-Carbon Direct (0-Shot) & 0.5819 & 0.268 & 0.221 & 130.2 & 0.7336 / 0.2932 & \textbf{57.9} & \textbf{0.000} & 83,403 \\
Gemini-4-Carbon Direct (5-Shot) & 0.3045 & 0.287 & 0.220 & 133.8 & 0.7504 / 0.2774 & 42.1 & \textbf{0.000} & 83,403 \\
Gemini-4-Carbon + LOS-PID & 0.8485 & 0.290 & 0.222 & 291.2 & 0.6823 / 0.2838 & 21.1 & 0.694 & 83,403 \\
Gemini-4-Hydrogen Direct (0-Shot) & 0.6262 & 0.352 & 0.228 & 206.2 & \textbf{0.7763} / 0.3233 & 47.4 & \textbf{0.000} & 23,922 \\
Gemini-4-Hydrogen Direct (5-Shot) & 0.5804 & 0.332 & 0.229 & 164.3 & 0.7650 / 0.3159 & 42.1 & \textbf{0.000} & 23,922 \\
Gemini-4-Hydrogen + LOS-PID & 0.8825 & 0.350 & 0.233 & 313.2 & 0.6756 / 0.3085 & 5.3 & 0.798 & 23,922 \\
Claude-Opus-5.5 Direct (0-Shot) & 0.5848 & 0.374 & 0.226 & 131.4 & 0.7453 / 0.2789 & 31.6 & \textbf{0.000} & 10,746 \\
Claude-Opus-5.5 Direct (5-Shot) & 0.5796 & 0.361 & 0.225 & 128.7 & 0.7575 / 0.2787 & 31.6 & \textbf{0.000} & 10,746 \\
Claude-Opus-5.5 + LOS-PID & 0.8484 & 0.400 & 0.228 & 301.1 & 0.6450 / 0.2966 & 5.3 & 0.661 & 10,746 \\
\bottomrule
\end{tabular*}
\vspace{3pt}\par\noindent\scriptsize $^*$Co-trained on Session 1 and evaluated on held-out Session 2. Ideal Storm MSDS lists idealized zero-latency Sea-OOD / real-waterway storm scores. $^{\dagger}$Single-stream server NVIDIA A800-80GB latency for local models and API round-trip latency for cloud endpoints, whereas Jetson AGX Orin 64GB TensorRT FP16 latency for WaterCraft-Base is 12 to 16 ms (Table~\ref{edtab:jetson_main}). Under realistic wall-clock execution, all cloud rows complete 0 updates within 3.2 s and record 0.0\% real-waterway storm success (full 22-model table in Table~\ref{tab:si_matched_cloud_full}).
\end{table}

\begin{table}[t]
\caption{\textbf{Measured onboard edge acceleration and real-time control throughput on a standalone NVIDIA Jetson AGX Orin 64GB module.} Once-per-leg text caching freezes BGE-M3 instruction embeddings at leg start so only the active sensorimotor and two-step flow control loop runs during 10 Hz feedback.}
\label{edtab:jetson_main}
\fontsize{6.3}{8.1}\selectfont
\setlength{\tabcolsep}{1.0pt}
\begin{tabular*}{\textwidth}{@{\extracolsep{\fill}}llccccc@{}}
\toprule
Model & Sensor and Caching Mode & Active & Engine & Latency (ms)$\downarrow$ & Rate (Hz)$\uparrow$ & 10 Hz \\
\midrule
\textbf{WaterCraft-Base} & Real 1-Cam + Dual-Lidar (Cached) & \textbf{81.0 M} & \textbf{TRT FP16} & \textbf{12 to 16} & \textbf{62 to 83} & \textbf{Yes ($10\times$)} \\
\textbf{WaterCraft-Base} & Sim 4-Cam + 32-Ch Lidar (Cached) & \textbf{81.0 M} & \textbf{TRT FP16} & \textbf{15 to 20} & \textbf{50 to 67} & \textbf{Yes ($8.6\times$)} \\
WaterCraft-Base & Real 1-Cam + Dual-Lidar (Cached) & 81.0 M & PyTorch FP16 & 50 to 60 & 17 to 20 & Yes ($2.7\times$) \\
WaterCraft-Base & Sim 4-Cam + 32-Ch Lidar (Cached) & 81.0 M & PyTorch FP16 & 65 to 75 & 13 to 15 & Yes ($2.1\times$) \\
WaterCraft-Base & Real 1-Cam (Uncached BGE-M3) & 647.6 M & PyTorch FP16 & 140 to 160 & 6 to 7 & No ($1.0\times$) \\
\midrule
\textbf{WC-InternVL3-1B} & Real 1-Cam ($448^2$) + Lidar (Cached) & 987.6 M & \textbf{TRT FP16} & \textbf{40 to 55} & \textbf{18 to 25} & \textbf{Yes ($5.1\times$)} \\
WC-InternVL3-1B & Real 1-Cam ($448^2$) + Lidar (Cached) & 987.6 M & PyTorch FP16 & 220 to 260 & 4 to 5 & No \\
\bottomrule
\end{tabular*}
\end{table}

\FloatBarrier

%% file: sections/05_discussion.tex
\section{Discussion, Limitations and Future Work}
\label{sec:discussion}

Our findings demonstrate that autonomous navigation at the air-water interface is governed by continuous fluid-structure coupling rather than visual parameter scale alone. Contemporary embodied policies largely split into discrete autoregressive action tokenizers~\cite{brohan2023rt2,kim2024openvla,tian2024drivevlm,zhou2026opendrivevla} and continuous noise-initialized diffusion or rectified-flow decoders~\cite{chi2024diffusion,ghosh2024octo,rss2025_avisionlanguagea,shukor2025smolvla,liao2025diffusiondrive,xia2026drivelaw,bu2025univla,wang2026vlaworld}. On moving water, both families encounter distinct physical bottlenecks. Sequential token decoding over multi-step horizons suffers severe latency (789.6 ms in native OpenVLA-7B) and quantization error across underactuated surge-yaw dynamics, while single-step autoregressive replanning attains competitive idealized tracking only by consuming 17.3 s of server compute per 3.2 s window. Continuous diffusion and flow policies remove quantization yet initialize every control cycle from isotropic Gaussian white noise, injecting residual stochastic jitter that drives storm ESC polarity reversals up to 0.103 to 0.151 Hz and disrupts delicate zero-velocity station-keeping. Replacing Gaussian noise with kinematically and hydrodynamically warped trajectory anchors bridged in two deterministic zero-noise ODE steps~\cite{lipman2023flow,liu2023rectified,peebles2023dit} resolves this accuracy-smoothness-latency trade-off, cutting inference latency by 44\% relative to matched 10-step Gaussian flow while holding storm thruster reversals down to 0.023 to 0.038 Hz.

Equally decisive is implicit hydrodynamic proprioception. Because a twin-thruster catamaran produces zero direct lateral propulsion, any transverse current or wind-wave load leaves a causal signature in body-frame sideslip, yaw-rate and surge-acceleration residuals relative to commanded port and starboard thrust~\cite{fossen2021handbook}. Training HydroFieldObserver via 50\% privileged current-profiler dropout and one-step differentiable Fossen dynamics consistency turns a 1.6 s proprioceptive window into an implicit fluid sensor, extending teacher-student proprioceptive adaptation from rough-terrain legged locomotion~\cite{lee2020learning,kumar2021rma,miki2022learning} and stratospheric wind riding~\cite{bellemare2020autonomous} to flow-sensorless surface vessels~\cite{jiao2025sensing,xiong2025chemotactic,park2026bioinspired,deldottore2026peripheral}. Across long voyages and multi-second optical blackouts, however, unfiltered recurrent memory creates a severe trade-off between persistence and stale-state poisoning because body-frame flow estimates alias during vessel turns, inflating current error by 79\% to 242\%. Rotating inferred currents and wrenches into geo-fixed coordinates inside HydroMemory resolves this conflict: end-to-end learning separates persistent currents (41.1 s half-life) and visual landmarks (37.0 s) from rapid wind gusts (7.0 s)~\cite{uhlenbeck1930brownian}, while Bayesian glare admission~\cite{kendall2017uncertainties}, Mahalanobis regime-shift resetting and hard signal-to-noise truncation secure zero-dilution robustness at a constant 0.59 ms overhead.

Closed-loop hydrodynamic reinforcement learning further explains why open-loop behavioral cloning, passive maritime perception datasets and modular line-of-sight stacks fail in sustained cross-flows~\cite{bovcon2019mastr1325,cheng2021usvinland,chung2023pohangcanal,zust2023lars,yao2024waterscenes,jin2025unmanned,lin2026language,wu2026rivervln,buchholz2026world}. Whereas recent underwater VLA benchmarks focus on simulated manipulation under quasi-static visual cues~\cite{gu2025usim} and real maritime vision-language benchmarks target passive perception, prompt-guided radar-camera visual grounding and waterway captioning~\cite{guan2025watervg,guan2025nanomvg,guan2026dayu,wang2026multimodal,dalhaug2026maritime}, sustained air-water transit couples visual degradation with lateral advection. Minor sideslip excursions push a purely imitated hull into off-corridor states absent from expert demonstrations, whereas memoryless proportional LOS-PID~\cite{fossen2015tcst} actively cancels high-level crab angles over short gust horizons and provokes severe thruster oscillation. Converting the two-step deterministic flow bridge into a bounded four-step stochastic Markov chain during group exploration lets ReinFlow-GRPO~\cite{shao2024deepseekmath,zhang2025reinflow} optimize our crab-angle-exempt MSDS objective with exact step-wise KL anchoring while keeping visual and fluid-observer weights frozen. Across all three backbones, online closed-loop interaction discovers emergent up-current bow crabbing that narrows planning-to-actuation slip gaps and raises storm corridor safety without actuator chatter, while pretrained MLLM conditioning provides stronger intrinsic KL stability during online updates than modular vision encoders. Paired with our five-part sensor alignment bridge, these mechanisms enable both zero-shot transfer across a fourfold hull-length reduction (4.85 m to 1.27 m) and rapid five-shot field adaptation without catastrophic forgetting of simulated sea states (detailed literature positioning in Appendix~\ref{sec:si_related} and Table~\ref{tab:si_related_comp}).

Comparing onboard WaterCraft against frontier cloud foundation models and 0.5 B to 8.0 B MLLM backbones delineates the complementary roles of foundation-model semantics and embedded fluid physics. Larger visual-language priors improve shoreline grounding and scale monotonically within a model family when coupled to fluid modules, cutting real-waterway ADE by 56\% at 8 B scale relative to OpenVLA-OFT-7B. Yet frontier cloud endpoints remain physically disqualified from primary marine stabilization by uncalibrated twin-thruster force gains (8 to 23 times worse action error) and 10.7 to 83.4 s single-stream API latencies during which a 1.0 m/s cross-current pushes an unsteered boat 10.8 to 83.4 m off course. By contrast, caching frozen text embeddings once per voyage leg and compiling the active 81.0 M parameter sensorimotor stack into TensorRT FP16 achieves 12 to 16 ms inference (62 to 83 Hz, only 1.4 cm drift per pass) on an embedded NVIDIA Jetson AGX Orin 64GB module, and 40 to 55 ms even for the 1 B parameter MLLM variant. Cloud reasoning models are therefore best deployed as asynchronous voyage planners supervising deterministic, fluid-coupled onboard helm controllers.

Several physical boundaries bound the present conclusions and point directly to the next discriminating investigations. First, over a 1.6 s quasi-steady horizon without multi-heading excitation, steady aerodynamic wind drag and steady subsurface current produce collinear planar drift residuals, and our real-world field recordings come from a single shore-piloted 1.27 m catamaran operating on enclosed natural waterways without external acoustic current meters. During zero-shot transfer across the fourfold hull-scale gap, HydroFieldObserver therefore infers a lumped effective drift-and-embodiment residual rather than a metrically calibrated current in meters per second. Second, while USVDrive covers simulated multi-vessel encounters in base channels and our held-out Group E field benchmark confirms zero-shot and cross-waterway transfer across real head-on, crossing, overtaking and dynamic replanning encounters, multi-vessel trajectory errors (0.530 to 0.645 m) exceed single-vessel inland-lake errors (0.199 to 0.309 m). Close-range multi-vessel encounters couple reciprocal human intent, bow-wake hydrodynamic interference and formal COLREGs give-way and stand-on obligations across longer horizons than 1.6 s. Extending FluidDriftRollout with explicit multi-agent trajectory forecasting and formal COLREGs game-theoretic constraints inside interactive multi-vessel closed-loop twins represents a critical step toward congested harbour deployment. Third, Stage-2 reinforcement learning and all 3.2 s closed-loop evaluations operate inside data-identified planar 3-DoF Fossen digital twins (16-step rollout $R^2$ of 0.9716 in simulation and 0.6978 on the real lake boat owing to GNSS Doppler and compass quantization) with rigid three-dimensional lidar reprojection and un-rerendered camera frames, paired with standalone embedded Jetson profiling rather than live closed-loop autonomous helm trials on open water. Optimizing within a planar twin also omits six-degree-of-freedom breaking surf, propeller ventilation and dynamic optical perspective shifts during large crab angles. Executing live closed-loop onboard Jetson trials across coastal vessels instrumented with external reference current profilers, alongside six-degree-of-freedom wave-ventilation reinforcement learning, will directly test online hydrodynamic self-calibration on open seas. More broadly, uniting degradation-gated perception, timescale-separated geo-fixed physical memory and zero-noise fluid-warped flow control provides a transferable foundation for embodied autonomy across surface vessels, autonomous underwater vehicles and low-altitude aerial robots navigating turbulent fluid media.

\section*{Data and Code Availability}
The USVDrive v1.0 dual-domain dataset, zero-leakage split manifests, identified Fossen digital-twin parameters, multimodal calibration metadata and the WaterCraft, HydroFieldObserver, HydroMemory, ReinFlow-GRPO, HydroArena and Jetson TensorRT codebase will be made publicly available upon publication.

\section*{Contributors, Full Affiliations and Acknowledgments}
\paragraph{Author Contributions.}
R.G., D.T., X.S., S.L., X.L.S., F.L., Y.P. and H.L. contributed equally to conceiving the fluid-coupled autonomy framework, developing the USVDrive simulation and real-waterway data pipelines, implementing WaterCraft, HydroMemory, HydroArena and ReinFlow-GRPO and conducting the benchmark evaluations. Z.H., H.Y.L., F.Y.L., X.B.L., Z.G., D.W., D.L., S.Y. and X.Z. contributed to field hardware integration, trajectory-locked language annotation, quality auditing and baseline verification. R.W.L., L.Z., C.P.L., H.D., X.Y. and H.X. supervised the project, guided experimental design and revised the manuscript.

\paragraph{Full Institutional Affiliations.}
\begin{footnotesize}
\begin{enumerate}
  \setlength{\itemsep}{1pt}\setlength{\parskip}{0pt}
  \item Thrust of Artificial Intelligence, The Hong Kong University of Science and Technology (Guangzhou), Guangzhou 511453, Guangdong Province, China.
  \item School of Marine Science and Technology, Wuhan University of Technology, Sanya 572025, Hainan Province, China.
  \item College of Transportation, Shandong University of Science and Technology, Qingdao 266590, Shandong Province, China.
  \item Multimedia Lab, The Chinese University of Hong Kong, Shatin 999077, Hong Kong SAR, China.
  \item School of Transportation Science and Engineering, Harbin Institute of Technology, Harbin 150001, Heilongjiang Province, China.
  \item School of Navigation, Wuhan University of Technology, Wuhan 430063, Hubei Province, China.
  \item Department of Data Science, City University of Hong Kong, Kowloon 999077, Hong Kong SAR, China.
  \item Institute of Big Data, College of Computer Science and Artificial Intelligence, Fudan University, Yangpu District 200433, Shanghai, China.
  \item School of Civil Engineering, Harbin Institute of Technology, Harbin 150001, Heilongjiang Province, China.
  \item School of Natural and Computing Science, University of Aberdeen, Aberdeen AB24 3FX, Scotland, United Kingdom.
  \item School of Information Engineering, Yancheng Institute of Technology, Yancheng 224051, Jiangsu Province, China.
  \item Academy of Artificial Intelligence and Advanced Technology, Xi'an Jiaotong-Liverpool University, Suzhou 215123, Jiangsu Province, China.
  \item Department of Computer Science and Engineering, The Hong Kong University of Science and Technology, Clear Water Bay 999077, Hong Kong SAR, China.
  \item Cainiao Logistics Robotics, Alibaba Group, Hangzhou 311121, Zhejiang Province, China.
  \item Faculty of Computing, Harbin Institute of Technology, Harbin 150001, Heilongjiang Province, China.
  \item Institute for Math \& AI, Wuhan University, Wuhan 430072, Hubei Province, China.
\end{enumerate}
\end{footnotesize}

\paragraph{Acknowledgments.}
We thank the maritime robotics and field operations teams across participating institutions for technical assistance with Virtual RobotX multi-operator simulation collection, inland-lake vessel instrumentation and multimodal data synchronization auditing. The authors declare no competing interests.

%% file: sections/06_appendix.tex
\beginappendix
\setcounter{figure}{0}
\setcounter{table}{0}
\setcounter{equation}{0}
\renewcommand{\thefigure}{S\arabic{figure}}
\renewcommand{\thetable}{S\arabic{table}}
\renewcommand{\theequation}{S\arabic{equation}}

\section{Hydrodynamic simulation acquisition, trajectory relabeling and multi-axis benchmark splits}
\label{sec:si_sim_acq}

\subsection{Simulation platform, sensor suite and geographic worlds}
\begin{figure}[t]
\centering
\includegraphics[width=\textwidth]{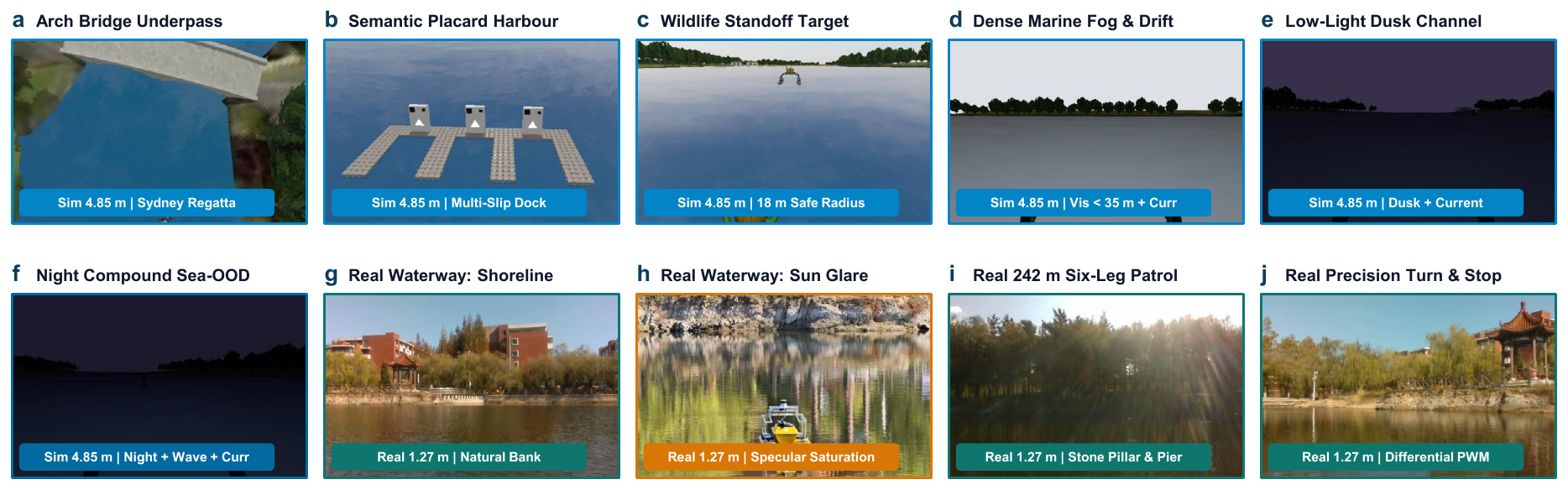}
\caption{\textbf{Diverse dual-domain maritime scenes, sea states and field conditions in USVDrive v1.0.} \textbf{a} to \textbf{f}, Representative Virtual RobotX hydrodynamic simulation environments spanning Sydney Regatta arch bridge underpasses (\textbf{a}), multi-slip semantic placard docks (\textbf{b}), 18 m safe-standoff wildlife encounters (\textbf{c}), dense marine fog with subsurface drift (\textbf{d}), low-illumination dusk channels (\textbf{e}) and unseen triple-stressor night-wave-current Sea-OOD runs (\textbf{f}). \textbf{g} to \textbf{j}, Real-waterway field conditions recorded on an enclosed 1.02 ha inland lake with the flow-sensorless 1.27 m twin-thruster catamaran spanning natural shoreline banks (\textbf{g}), intense afternoon specular sun glare (\textbf{h}), uninterrupted 242 m six-leg landmark patrols (\textbf{i}) and precision differential-PWM turn-and-stop maneuvers (\textbf{j}).}
\label{fig:si_scene_gallery}
\end{figure}

All simulated trajectories in USVDrive v1.0 are generated on the Virtual RobotX~\cite{bingham2019toward} maritime simulation platform built atop ROS 2 Jazzy and Gazebo Harmonic. The vessel embodiment is a 4.85 m long, 2.44 m beam twin-pontoon differential-thruster WAM-V surface catamaran interacting with time-varying wind gusts, directional wave spectra and planar subsurface water currents (representative multi-sea-state and real-waterway scenes shown in Fig.~\ref{fig:si_scene_gallery}). Onboard sensors record four synchronized surround RGB and metric depth camera streams (front, right, rear and left views), a top-mounted 32-ring three-dimensional lidar scan, global navigation satellite system (GNSS) coordinates, six-axis inertial measurement unit (IMU) readings and a simulated four-beam acoustic Doppler current profiler (ADCP). Privileged simulator channels simultaneously log instantaneous planar water-current vectors (spatially homogeneous episode-wise drift fields up to $0.85\text{ m/s}$ injected via a custom Gazebo Harmonic hydrodynamic current and four-beam body-frame ADCP measurement plugin), wind forcing, surrounding static and dynamic entity poses and sub-phase transition timestamps.

\begin{figure}[t]
\centering
\includegraphics[width=\textwidth]{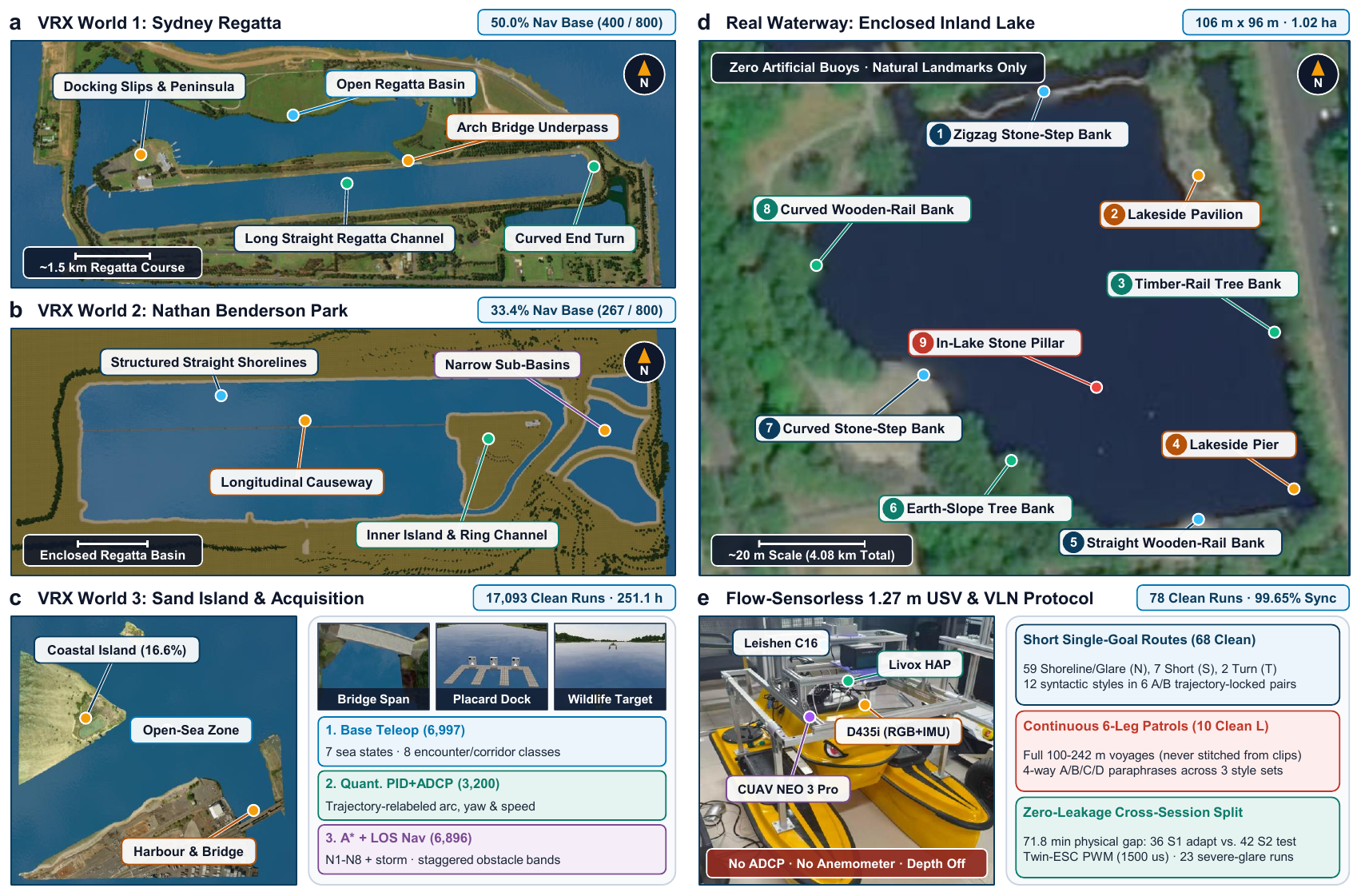}
\caption{\textbf{Dual-domain geographic waterways, real inland-lake landmarks and data acquisition architecture.} \textbf{a} to \textbf{c}, Overhead maps of the three Virtual RobotX hydrodynamic simulation worlds covering Sydney Regatta (\textbf{a}, 400 base navigation tasks), Nathan Benderson Park (\textbf{b}, 267 tasks) and VRX Sand Island (\textbf{c}, 133 tasks) alongside representative bridge, dock and wildlife semantic targets and the three simulation collection pipelines. \textbf{d}, Anonymized overhead satellite map of the enclosed 106 m by 96 m (1.02 ha) real inland lake operating exclusively around nine natural shoreline and in-lake landmarks without artificial buoys. \textbf{e}, Flow-sensorless 1.27 m twin-thruster catamaran hardware suite and trajectory-locked multi-style instruction protocol.}
\label{fig:si_maps}
\end{figure}

To evaluate spatial generalization across contrasting coastline topologies, primary simulation acquisition spans three Virtual RobotX geographic worlds supplemented by a held-out inland waterway environment reserved strictly for unseen-waterway (Scene-OOD) testing (Table~\ref{tab:si_worlds} and Fig.~\ref{fig:si_maps}a to c). Sydney Regatta provides an extensive regatta complex combining an open upper basin, a 1.5 km straight racing channel, curved turnaround bays, low-clearance arch bridge spans and multi-slip docking piers (11,508 clean trajectories comprising 5,695 base runs, 3,944 navigation missions and 1,869 quantitative maneuvers). Nathan Benderson Park provides an enclosed inland regatta basin divided by a longitudinal causeway with straight shorelines, an inner island and interconnected narrow ring channels (2,910 clean trajectories comprising 1,032 base runs and 1,878 navigation missions). VRX Sand Island provides an open coastal island surrounded by wide sea maneuver zones, nearshore reefs and a harbour terminal bridge underpass (2,643 clean trajectories comprising 238 base runs, 1,074 navigation missions and 1,331 quantitative maneuvers). Across each standard 800-task automated navigation round, task origins and goals are allocated across Sydney Regatta (400 tasks, 50.0\%), Nathan Benderson Park (267 tasks, 33.4\%) and VRX Sand Island (133 tasks, 16.6\%), while 32 held-out inland waterway multi-vessel and channel episodes form the zero-overlap Scene-OOD evaluation split ($11{,}508 + 2{,}910 + 2{,}643 + 32 = 17{,}093$).

\begin{table}[h!]
\caption{\textbf{Geographic worlds and split composition in the USVDrive v1.0 simulation pillar.}}
\label{tab:si_worlds}
\fontsize{7.0}{8.9}\selectfont
\setlength{\tabcolsep}{1.8pt}
\begin{tabular*}{\textwidth}{@{\extracolsep{\fill}}p{2.9cm}p{3.0cm}ccp{4.4cm}@{}}
\toprule
Geographic World & Waterway Topology & Nav Round Share & Clean Runs & Primary Physical and Semantic Structures \\
\midrule
Sydney Regatta & Regatta channels and harbour & 50.0\% (400/800) & 11,508 & Open basin, 1.5 km straight channel, curved bays, arch bridges and multi-slip placard docks \\
Nathan Benderson Park & Enclosed structured lake & 33.4\% (267/800) & 2,910 & Straight shorelines, dividing causeway, inner island and narrow interconnected ring channels \\
VRX Sand Island & Open coastal island and sea & 16.6\% (133/800) & 2,643 & Open-sea high-wave zones, coastal island perimeter and harbour bridge underpass \\
Held-Out Inland Waterway & Unseen Scene-OOD channel & Scene-OOD only & 32 & Disjoint inland channel and multi-vessel traffic geometry for zero-overlap Scene-OOD test \\
\midrule
\textbf{Total Simulation} & \textbf{25 homogeneous scenarios} & \textbf{100.0\%} & \textbf{17,093} & \textbf{9,053,061 synchronized 10 Hz frames (251.11 h)} \\
\bottomrule
\end{tabular*}
\end{table}

\subsection{Multi-operator teleoperation pipeline for base channel and encounter control}
The base control pillar (6,997 admitted clean trajectories from 7,000 raw recordings across seven environmental sea-state batches of 1,000 prompts each) captures human helm intuition in dense channels and multi-vessel encounters. Before recording each run, parameterized scene generators construct reproducible straight, S-curved and U-curved red-green buoy corridors and place static floating obstacles including wooden logs, oil drums and spherical markers alongside interactive Gazebo entities. Trained human operators command continuous surge thrust and yaw-rate setpoints via keyboard teleoperation while secondary target vessels execute independent crossing, head-on or leading courses.

Base episodes cover eight operational scene classes: straight buoy-corridor transit, curved buoy-corridor transit, bridge-span underpass transit, static floating-obstacle avoidance, two-vessel head-on meeting and starboard give-way, dynamic lead-vessel following, multi-vessel crossing avoidance and compound corridor-plus-encounter maneuvers. Every trajectory undergoes full visual replay auditing to reject collisions, out-of-corridor excursions or sensor synchronization drops exceeding 2\%, followed by batch-specific English natural-language instruction pairing so identical channel geometries receive lexically distinct prompts across calm daytime, dusk, night, dense fog, current-disturbed and compound wave-current regimes.

\subsection{Closed-loop quantitative maneuvers and trajectory-grounded relabeling}
Open-water quantitative maneuvers (3,200 clean trajectories comprising 400 parameterized single-stage and multi-stage templates executed across eight sea-state environments in open water zones of Sydney Regatta and VRX Sand Island) require precise numerical correspondence between language commands (such as advancing 65 m at 3.0 m/s before turning $45^\circ$ to port) and physical vessel motion. Because wind, waves and currents induce unavoidable inertia lag, sideslip and turn overshoot, labeling trajectories with nominal pre-planned command numbers introduces systematic supervision bias.

To eliminate this mismatch, quantitative trajectories are generated by a closed-loop surge, heading and yaw-rate PID controller augmented with acoustic Doppler vector current compensation and then relabeled post-execution from actual hull kinematics. Let $\boldsymbol{v}_g = [v_{gx}, v_{gy}]^\top$ denote desired earth-frame ground velocity along target track heading $\chi_{\text{des}}$ at ground speed $s_{\text{des}}$, and let $\boldsymbol{c} = [c_x, c_y]^\top$ denote measured planar water current velocity. The compensator solves for water-relative command velocity $\boldsymbol{v}_w$:
\begin{equation}
\boldsymbol{v}_w = \boldsymbol{v}_g - \boldsymbol{c}, \qquad s_w = \|\boldsymbol{v}_w\|_2, \qquad \psi_w = \mathrm{atan2}(v_{wy}, v_{wx}),
\label{eq:si_current_comp}
\end{equation}
pre-angling desired bow heading $\psi_w$ into the cross-flow so the vector sum of water-relative propulsion and current advection tracks $\boldsymbol{v}_g$.

After execution, an automated kinematic auditor segments the recorded 10 Hz pose and command stream to extract true physical quantities:
\begin{enumerate}
\item \textbf{True pre-turn and segment arc length}: Turn onset is detected at the first control step $i_{\text{turn}}$ where commanded yaw rate satisfies $|\omega_c(i_{\text{turn}})| \ge 0.001\text{ rad/s}$, and true traversed arc length $L_k = \sum_{i=i_0}^{i_{\text{turn}}} \|\boldsymbol{p}_i - \boldsymbol{p}_{i-1}\|_2$ replaces nominal distance.
\item \textbf{Unwrapped heading change and turn overshoot}: Cumulative unwrapped yaw excursion $\Delta\psi(t)$ yields both terminal steady heading change $\Delta\psi_{\text{final}}$ and peak extremum $\Delta\psi_{\text{peak}}$. Whenever $|\Delta\psi_{\text{peak}}| - |\Delta\psi_{\text{final}}| > 5^\circ$, the relabeled prompt explicitly states both peak turn angle and post-overshoot settled heading.
\item \textbf{Steady-window cruising and terminal speeds}: Initial cruising speed and terminal speed are computed as mean ground speeds over the first and final 20\% steady windows of the maneuver segment.
\end{enumerate}
Runs failing physical execution tolerances (arc-length deviation above 5 m from feasibility bounds, steady heading error above $5^\circ$ for single maneuvers or $10^\circ$ for composite chains, or speed deviation exceeding $\max(15\%, 0.2\text{ m/s})$) are discarded and re-collected. Verified physical measurements overwrite all template placeholders prior to multi-style English diversification.

\subsection{Automated language navigation, unmentioned obstacle bands and task audit}
The long-horizon navigation pillar (6,896 clean trajectories across nine task groups: structured classes N1 through N8 across eight environmental regimes plus 500 high-wind storm runs, summarized in Table~\ref{tab:si_nav_taxonomy} and covering 1,770.07 km cumulative path length with median episode length 225.8 m and up to 898.4 m) pairs compositional semantic instructions with reactive collision avoidance against unmentioned hazards. Within each 800-task environmental round, eight task classes (N1 to N8) each instantiate 100 tasks across 10 linguistic template families.

\begin{table}[h!]
\caption{\textbf{Structured task taxonomy (N1 to N8 plus storm forcing) in the automated simulation navigation pillar.}}
\label{tab:si_nav_taxonomy}
\fontsize{7.4}{9.3}\selectfont
\setlength{\tabcolsep}{2.8pt}
\begin{tabular*}{\textwidth}{@{\extracolsep{\fill}}llcp{7.0cm}@{}}
\toprule
Code & Task Category & Clean Runs & Operational Definition and Verification Criteria \\
\midrule
N1 & Geometric waypoint and gate nav & 800 & Multi-waypoint transit, red-green buoy gate line-segment crossing and cardinal heading legs \\
N2 & Semantic target and wildlife nav & 799 & Visual attribute grounding across buoy colors/shapes/light sequences, dock placards and 18 m safe standoff approaches to sea turtle, crocodile and platypus targets \\
N3 & Mid-voyage event replanning & 800 & Dynamic route switching triggered at 60\% mission progress upon gate blockade or oil-drum closure \\
N4 & Historical pose memory nav & 799 & Multi-leg excursion followed by return-to-origin or previously visited landmark coordinates \\
N5 & Harbour approach and docking & 799 & Harbour speed reduction, holding outside occupied bays, slip insertion and reverse undocking \\
N6 & Timed station-keeping & 799 & Holding position within a 2.75 m radius and $10^\circ$ cardinal bow heading tolerance under drift \\
N7 & Lawnmower area search & 800 & Systematic boustrophedon area sweep and multi-target inspection including negative target reports \\
N8 & Multi-stage sequential missions & 800 & Long-horizon chains combining gate transit, semantic inspection, replanning and terminal docking \\
Storm & High-wind storm cross-flow nav & 500 & Compound storm wind, wave and cross-current stress runs across long-horizon corridors \\
\midrule
\textbf{Total} & \textbf{Navigation Pillar} & \textbf{6,896} & \textbf{Includes 1,560 phase-annotated runs (3,880 sub-phases across 17 maritime phases)} \\
\bottomrule
\end{tabular*}
\end{table}

To ensure policies cannot rely solely on language coordinates while ignoring live exteroception, unmentioned static and current-advected floating obstacles are injected directly along nominal start-to-goal corridors. Between consecutive mission anchors $\boldsymbol{s}$ and $\boldsymbol{g}$ with unit tangent $\boldsymbol{t} = (\boldsymbol{g} - \boldsymbol{s})/\|\boldsymbol{g} - \boldsymbol{s}\|_2$ and unit normal $\boldsymbol{n} = [-t_y, t_x]^\top$, one to three staggered dual-layer transverse obstacle bands are placed at longitudinal fractions $u \in (0.25, 0.78)$ and lateral offsets $b$:
\begin{equation}
\boldsymbol{q}(u, b) = \boldsymbol{s} + u(\boldsymbol{g} - \boldsymbol{s}) + b\boldsymbol{n},
\label{eq:si_obs_band}
\end{equation}
forcing S-shaped or lateral slalom avoidance maneuvers, supplemented by 24, 48 or 72 background clutter objects (wooden logs, floating drums and marker buoys for easy, medium and hard tiers, 12 objects for N8 and zero extra clutter inside N7 search grids). Offline water-mask connectivity checks with deterministic seed retries verify navigable clearance before simulation launch.

Expert navigation trajectories are generated by a hierarchical marine teacher combining an eight-connected obstacle-inflated A-star global planner with line-of-sight path shortcutting, adaptive-lookahead line-of-sight heading guidance and five-factor speed regulation. Given cross-track error $e_\perp$ and speed-adaptive lookahead distance $\ell$, reference course $\psi_{\text{ref}}$ and reference speed $v_{\text{ref}}$ follow:
\begin{equation}
\psi_{\text{ref}} = \chi_{\text{path}} - \mathrm{atan2}(k_{\text{LOS}} e_\perp, \ell), \qquad v_{\text{ref}} = \min\!\big(v_{\text{cruise}}, v_{\text{turn}}, v_{\text{obs}}, v_{\text{goal}}, v_{\text{track}}\big) \le 8.0\text{ m/s},
\label{eq:si_nav_teacher}
\end{equation}
coupled with equation~\eqref{eq:si_current_comp} for vector current compensation and cooldown-gated local A-star replanning around drifting obstacles (while the reference speed clamp sits at $8.0\text{ m/s}$ in guidance logic, physical WAM-V propulsion saturates at $4.5\text{ m/s}$ hull speed). Post-run task auditing verifies collision-free legal-water containment, gate-segment intersection, event-triggered detour completion and station-keeping dwell tolerances. Terminal coordinates within 3 m of the settled stop pose (triggered within $\max(8\text{ m}, 15\%\text{ path length})$), semantic target standoff distances and station-keeping centroids $\bar{\boldsymbol{p}}$ are relabeled directly into the final metadata, whereas hindsight turn-overshoot descriptors are restricted to open-water quantitative maneuvers.

\subsection{Synchronization, deduplication, heave reclassification and multi-axis zero-leakage splits}
All simulation streams are resampled onto a uniform 10 Hz timeline ($\Delta t = 100\text{ ms}$) using nearest-neighbor hardware timestamp matching within tolerance $\tau = 100\text{ ms}$, rejecting any run exceeding a 2\% dropped-frame rate. In the official USVDrive v1.0 quality audit across 17,161 raw simulation exports, three corrupted payloads in night-fog base control and 65 redundant paraphrase-7 duplicate exports in night-fog navigation are removed, leaving 17,093 verified clean trajectories with zero blocking defects. Furthermore, vertical heave-amplitude spectral auditing separates nominal night-current navigation ($0.240\text{ m}$ root-mean-square heave) from compound night-current-and-wave navigation ($0.365\text{ m}$ heave), yielding 25 physically homogeneous simulation scenarios.

To support systematic out-of-distribution evaluation without data leakage, USVDrive v1.0 releases five canonical split protocols in its official scientific manifest (Table~\ref{tab:si_multi_splits}). Under the primary official protocol, 21 single-stressor and dual-stressor scenarios are partitioned by disjoint canonical task identifiers into Train (11,699 runs, 80\%), Validation (1,650 runs, 10\%) and In-Distribution Test (1,412 runs, 10\%), with 32 held-out inland-waterway runs reserved for Scene-OOD and four extreme triple-stressor compound scenarios held out at 100\% for Sea-OOD evaluation (2,300 runs total: base night-fog-waves with 1,000 runs, navigation daytime high-wind-and-high-waves storm forcing with 500 runs, navigation night-currents-and-waves with 400 runs and quantitative night-fog-waves with 400 runs). Four complementary protocols further partition Sea-OOD into paired versus strictly novel canonical task templates (Strict Sea-OOD), hold out entire geographic worlds for leave-one-waterway-out spatial testing (LOWO Nathan Benderson Park with 2,910 unseen-waterway episodes and LOWO Sand Island with 2,643 unseen-waterway episodes) and separate real-waterway trajectories across the 71.8 min cross-session timestamp hiatus.

\begin{table}[h!]
\caption{\textbf{Five zero-leakage scientific benchmark split protocols released in USVDrive v1.0 (17,181 total trajectories including 10 standalone Group E multi-vessel encounters).}}
\label{tab:si_multi_splits}
\fontsize{6.9}{8.8}\selectfont
\setlength{\tabcolsep}{1.8pt}
\begin{tabular*}{\textwidth}{@{\extracolsep{\fill}}lccccccp{3.6cm}@{}}
\toprule
Split Protocol Name & Train & Val & Test-ID & Sea-OOD & Waterway/Scene & Real Adapt/Test & Scientific Isolation Axis \\
\midrule
Official Primary & 11,699 & 1,650 & 1,412 & 2,300 & 32 (Scene) & 26 / 52 + 10$^\ddagger$ & Disjoint canonical IDs + 4 triple-stressor OOD \\
Strict Sea-State & 11,699 & 1,650 & 1,412 & 1,417 + 883$^*$ & 32 (Scene) & 26 / 52 + 10$^\ddagger$ & Separates paired vs. strictly novel OOD templates \\
LOWO NB Park & 9,804 & 1,371 & 1,216 & 1,760 & 2,910 + 32 & 26 / 52 + 10$^\ddagger$ & Zero training exposure to Nathan Benderson Park \\
LOWO Sand Island & 9,863 & 1,408 & 1,177 & 1,970 & 2,643 + 32 & 26 / 52 + 10$^\ddagger$ & Zero training exposure to VRX Sand Island \\
Real Cross-Session & 11,699 & 1,650 & 1,412 & 2,300 & 32 (Scene) & 36 / 32 + 10$^\dagger$ & 71.8 min gap: S1 adapt ($k \in \{5,10,20,36\}$) vs. S2 \\
\bottomrule
\end{tabular*}
\vspace{3pt}\par\noindent\scriptsize $^{*}$Partitions 2,300 Sea-OOD runs into 1,417 weather-paired templates and 883 strictly unseen canonical task templates. $^{\dagger}$Session 2 held-out test split comprises 32 afternoon glare-heavy navigation routes (S2A) and 10 continuous 100 to 242 m six-leg patrols (S2B). $^{\ddagger}$Ten standalone real multi-vessel COLREGs encounter voyages (Group E, Section~\ref{subsec:si_real_encounters}) are held out at 100\% from every training and adaptation split across all five protocols.
\end{table}

\section{Real-world flow-sensorless inland-lake acquisition and VLN protocol}
\label{sec:si_real_acq}

\subsection{Compact 1.27 m catamaran hardware suite and differential PWM logging}
Field data in USVDrive v1.0 are acquired exclusively on an enclosed inland lake using a custom-instrumented 1.27 m twin-pontoon differential-thruster surface catamaran (Table~\ref{tab:si_real_hw} and Fig.~\ref{fig:si_maps}e). An aluminum-profile rigid sensor mast is mounted above the deck centerline to co-locate exteroceptive sensors while keeping propulsion submerged below surface spray. Three-dimensional geometry is captured jointly by a top-tier 360-degree 16-beam mechanical lidar (Leishen C16) for all-around shoreline awareness and a mid-tier forward-facing solid-state lidar (Livox HAP) for dense forward point coverage. Forward visual and six-axis inertial streams are recorded by an Intel RealSense D435i camera. Although raw 16-bit stereo depth images are logged for physical sensor-degradation auditing (confirming a collapse to 12.3\% valid pixels near the bow owing to specular water reflection), stereo depth is strictly excluded from all policy inputs during zero-shot and few-shot evaluation.

\begin{table}[h!]
\caption{\textbf{Onboard sensor, localization and propulsion logging suite on the 1.27 m real inland-lake catamaran.}}
\label{tab:si_real_hw}
\fontsize{7.2}{9.1}\selectfont
\setlength{\tabcolsep}{2.2pt}
\begin{tabular*}{\textwidth}{@{\extracolsep{\fill}}llccp{5.1cm}@{}}
\toprule
Subsystem & Hardware Model & Rate & Policy Input & Measured Function and Physical Characteristics \\
\midrule
360-degree 3D Lidar & Leishen C16 (16-beam) & 10 Hz & Yes & All-around shoreline geometry and water-absorption profile \\
Forward 3D Lidar & Livox HAP (solid-state) & 10 Hz & Yes & High-density forward sector shoreline and stone-pillar points \\
Vision and Inertial & Intel RealSense D435i & 10 Hz & RGB + IMU & Forward RGB amid afternoon sun glare plus 6-axis roll/pitch/yaw-rate \\
Stereo Depth Audit & RealSense D435i 16UC1 & 10 Hz & Withheld & Logged only for water-dropout audit (12.3\% near-bow validity) \\
GNSS and Autopilot & CUAV NEO 3 Pro & 10 Hz & Kinematics & Earth-fixed ENU trajectory, groundspeed, compass and MAVROS bridge \\
Twin Propulsion & Port/Starboard ESC PWM & 10 Hz & Action Target & Pulse-width commands across 1100 to 1900 $\mu$s ($1500\,\mu\text{s}$ neutral) \\
Flow / Wind Sensors & None installed & $-$ & Absent & Zero ADCP and zero anemometer (100\% proprioceptive flow inference) \\
\bottomrule
\end{tabular*}
\end{table}

All 78 real-waterway trajectories are piloted manually by a shore-based human operator via handheld radio-control teleoperation while an onboard companion logger records synchronized sensor, GNSS, compass and propulsion streams at 10 Hz through a CUAV NEO 3 Pro autopilot and MAVROS bridge (standalone embedded inference latency is profiled separately on an NVIDIA Jetson AGX Orin 64GB module, Table~\ref{tab:si_jetson}). The vessel lacks rudders, acoustic current profilers and anemometers, steering entirely through differential revolution rates across port and starboard submerged brushless thrusters (mean cruising groundspeed $0.98\text{ m/s}$, maximum observed speed $1.67\text{ m/s}$, bow-up pitch trim $-4.8^\circ \pm 1.0^\circ$ and roll $\pm 3.7^\circ$). At every 10 Hz step, raw pulse-width modulation (PWM) commands ($u_{\text{PWM}, L}, u_{\text{PWM}, R} \in [1100, 1900]\,\mu\text{s}$) sent to both electronic speed controllers (ESCs) are recorded relative to the $1500\,\mu\text{s}$ neutral point ($\pm 400\,\mu\text{s}$ half-range). Commands in the same quadrant above or below $1500\,\mu\text{s}$ generate forward or reverse surge, whereas opposite-quadrant commands generate pure yaw torque. Because the compact 1.27 m boat carries no inline thruster load cells, normalized PWM commands $(u_{\text{PWM}} - 1500)/400 \in [-1, 1]$ are mapped onto the unified 1,000 N WAM-V full-scale hybrid action channel ($1\text{ N-eq.} = 0.4\,\mu\text{s}$ PWM offset). Body-frame surge and sway velocities $(u, v)$ are projected from ArduPilot extended Kalman filter (EKF) fused GNSS velocity and calibrated magnetic compass heading $\psi$. Under standalone meter-level GNSS Doppler quantization and $3^\circ\text{ to }5^\circ$ compass heading uncertainty near twin brushless ESC currents, projecting earth-frame velocity into the hull frame introduces $0.05\text{ to }0.10\text{ m/s}$ apparent lateral sway jitter, establishing the physical noise floor of the real-lake digital twin.

\subsection{Natural inland-lake topology and nine shoreline and in-lake landmarks}
\begin{figure}[t]
\centering
\includegraphics[width=\textwidth]{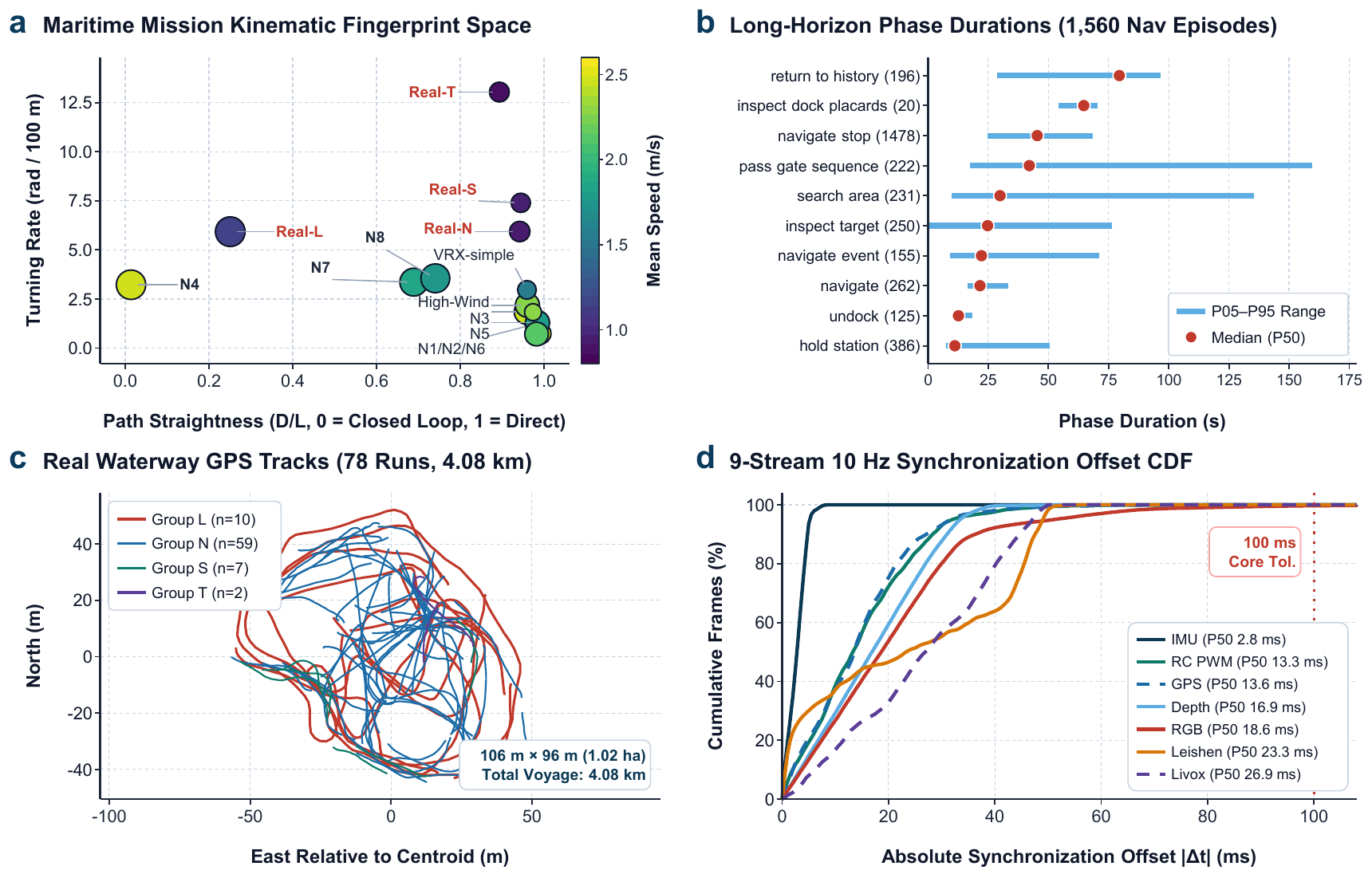}
\caption{\textbf{USVDrive mission diversity, field trajectories and nine-stream 10 Hz sensor synchronization.} \textbf{a}, Kinematic fingerprint space comparing simulated missions and real-waterway maneuver groups. \textbf{b}, Duration distributions across long-horizon navigation phases (1,560 episodes). \textbf{c}, Real-waterway GNSS tracks spanning 78 runs and 4.08 km across four maneuver groups. \textbf{d}, Cumulative 10 Hz timestamp synchronization offsets across all nine onboard sensor streams.}
\label{fig:si_field}
\end{figure}

All 78 verified real-waterway trajectories (41,843 synchronized 10 Hz frames covering 4.08 km total distance) are collected within an enclosed 106 m by 96 m (1.02 ha) natural inland lake without riverine or tidal through-flow, where hull drift arises from wind-sheared surface leeway, self-induced wake and thruster asymmetry alongside intense afternoon low-elevation sun glare across the 71.8 min Session 1 to Session 2 progression (Fig.~\ref{fig:si_maps}d and Fig.~\ref{fig:si_field}). No artificial red-green buoy corridors, no soft floating obstacles and no secondary target boats are deployed in this environment, testing whether policies trained on structured simulated channels can transfer zero-shot to unstructured natural shorelines (with 23 of 78 trajectories exhibiting severe specular glare).

Navigation instructions reference nine permanent physical landmarks distributed around the irregular lake perimeter and open water. Traversing the lake perimeter with the shoreline held on the vessel starboard side defines the canonical clockwise topological sequence: (1) Curved Stone-Step Bank along the southwest plaza, (2) Earth-Slope Tree Bank along the south-southwest wooded peninsula, (3) Straight Wooden-Rail Bank along the south-southeast embankment, (4) Lakeside Pier at the southeast corner, (5) Timber-Rail Tree Bank along the eastern wooded shore, (6) Lakeside Pavilion projecting from the northeast peninsula, (7) Zigzag Stone-Step Bank along the northern terraced shore and (8) Curved Wooden-Rail Bank along the western wooded cove, returning to Curved Stone-Step Bank. Holding the shoreline on the port side reverses this sequence. A ninth isolated landmark, (9) In-Lake Stone Pillar, stands in open south-central water off the transition between Earth-Slope Tree Bank and Straight Wooden-Rail Bank, passing to port during clockwise south-shore transit and serving as an explicit port-or-starboard rounding and standoff target during cross-lake legs. All left-right directional references in the instruction corpus are defined strictly in the instantaneous bow-centric frame of the advancing vessel.

\subsection{Multi-style vision-and-language navigation (VLN) instruction protocol and trajectory-locked session split}
\begin{figure}[t]
\centering
\includegraphics[width=\textwidth]{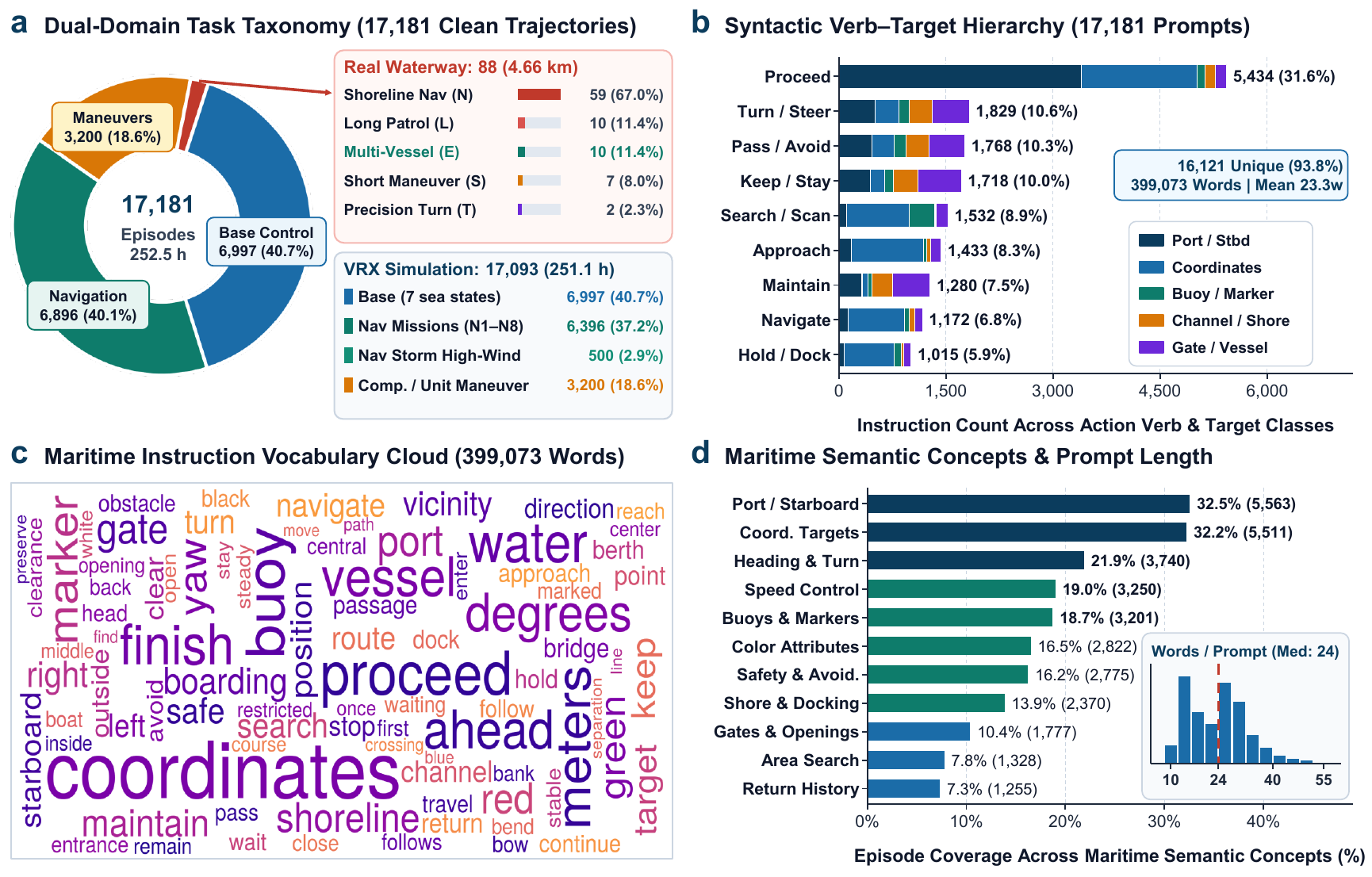}
\caption{\textbf{Dual-domain task taxonomy and natural-language prompt grounding in USVDrive v1.0.} \textbf{a}, Distribution of 17,181 clean trajectories across four corpus pillars spanning 12 simulated task regimes and five real-waterway maneuver groups including 10 held-out multi-vessel COLREGs encounters (Group E). \textbf{b}, Syntactic action verb and target entity distribution across 17,181 natural-language prompts (16,121 unique instructions, 399,073 words). \textbf{c}, Corpus-wide maritime instruction vocabulary cloud across simulated and real-waterway commands. \textbf{d}, Episode coverage across leading maritime semantic concepts alongside the prompt word-length distribution (median 24 words).}
\label{fig:si_prompts}
\end{figure}

To prevent language encoders from overfitting to rigid template syntax while guaranteeing zero cross-split trajectory leakage, real-waterway language annotations follow a trajectory-locked multi-style paraphrase protocol (Table~\ref{tab:si_vln_styles} and Fig.~\ref{fig:si_prompts}). From the 80 planned inland-lake field routes (70 single-goal routes and 10 continuous six-leg routes), 78 trajectories pass strict 10 Hz multimodal synchronization admission ($99.65\%$ core stream compliance within $100\text{ ms}$ tolerance): 59 shoreline and glare navigation runs (Group N), 10 continuous six-leg patrols (Group L, 100 to 242 m), seven short shoreline-clearance recovery maneuvers (Group S) and two precision turn-and-stop maneuvers (Group T).

\begin{table}[h!]
\caption{\textbf{Twelve syntactic instruction styles and trajectory-locked paraphrase combinations for real inland-lake VLN.}}
\label{tab:si_vln_styles}
\fontsize{7.0}{8.9}\selectfont
\setlength{\tabcolsep}{2.0pt}
\begin{tabular*}{\textwidth}{@{\extracolsep{\fill}}lllp{5.2cm}@{}}
\toprule
Style ID & Syntactic Style Name & Pairing Role & Structural Organization and Annotation Constraint \\
\midrule
Style 1 & Natural continuous pilotage & Short Pair 1 (A) / Long Set 1 (A) & Chronological helm narrative without artificial task preambles \\
Style 12 & Concise operational command & Short Pair 1 (B) / Long Set 1 (C) & Compact imperative verb chain preserving exact side and standoff \\
Style 2 & Observation-triggered action & Short Pair 2 (A) / Long Set 3 (D) & Visible landmark bearing or clearance cues trigger heading transitions \\
Style 7 & Destination-fronted framing & Short Pair 2 (B) / Long Set 3 (B) & States terminal stop region first before specifying approach geometry \\
Style 3 & Compact action-verb chain & Short Pair 3 (A) / Long Set 2 (C) & Direct sequence of propulsion and steering verbs without filler clauses \\
Style 11 & Single-sentence complex clause & Short Pair 3 (B) / Long Set 2 (A) & Unified multi-clause sentence encoding full spatial constraints \\
Style 4 & On-site spoken helm dictation & Short Pair 4 (A) / Long Set 1 (B) & Naturalistic spoken deck guidance preserving exact nautical semantics \\
Style 10 & State-verification execution & Short Pair 4 (B) / Long Set 1 (D) & Explicit confirmation of initial landmark bearing prior to departure \\
Style 5 & Formal maritime broadcast & Short Pair 5 (A) / Long Set 3 (A) & Disciplined watchkeeping phrasing free of colloquial abbreviations \\
Style 9 & Colloquial concise phrasing & Short Pair 5 (B) / Long Set 2 (B) & Everyday concise phrasing prohibiting ambiguous deictic pronouns \\
Style 6 & Condition-governed execution & Short Pair 6 (A) / Long Set 2 (D) & Trajectory-grounded spatial conditions govern turn initiation \\
Style 8 & Landmark-sequence anchored & Short Pair 6 (B) / Long Set 3 (C) & Ordered natural landmark chain structures position and terminal stop \\
\bottomrule
\end{tabular*}
\end{table}

Every single-goal trajectory (Groups N, S and T) is paired with two semantically equivalent instructions (Versions A and B) drawn from six orthogonal pairs of 12 syntactic styles, prohibiting trivial synonym swaps or unexecuted conditional branches. Every continuous six-leg patrol (Group L, routes L001 through L010) is recorded as a single uninterrupted full-lake voyage rather than stitched from short clips and is paired with four complete multi-leg instructions (Versions A, B, C and D) drawn from three balanced four-style combinations without mechanical leg numbering. Crucially, all paraphrases belonging to the same physical trajectory ID are grouped atomically during dataset splitting. Cross-session field evaluation exploits an uninterrupted 71.8 min physical Unix timestamp hiatus separating Session 1 (36 adaptation trajectories) from Session 2 (42 held-out test trajectories comprising 32 afternoon glare-heavy navigation runs in S2A and 10 continuous six-leg patrols up to 242 m in S2B).

\subsection{Held-out second-waterway real multi-vessel COLREGs encounter suite (Group E)}
\label{subsec:si_real_encounters}
Because the 78 inland-lake trajectories in Groups N, L, S and T contain no secondary surface vessels, USVDrive v1.0 includes a strictly held-out, zero-exposure multi-vessel encounter benchmark (Group E, expanding the real-waterway pillar to 88 voyages, 47,517 frames and 4.66 km total path length, and the complete corpus to 17,181 clean trajectories across 17 task categories). Group E comprises 10 real multi-vessel voyages (5,674 synchronized 10 Hz frames, 567.4 s total duration, 577.39 m cumulative path length, mean cruising groundspeed $1.022\text{ m/s}$, maximum speed $1.659\text{ m/s}$ and 99.16\% core multimodal synchronization within 100 ms tolerance) recorded on a second natural inland waterway using the identical flow-sensorless 1.27 m twin-thruster catamaran and sensor rig documented in Table~\ref{tab:si_real_hw} (with stereo depth strictly withheld from all policy inputs).

The 10 field encounters span all three core International Regulations for Preventing Collisions at Sea (COLREGs) crossing, head-on and overtaking regimes alongside mid-encounter dynamic intent shifts by the interacting target vessel (representative encounter snapshots appear in Fig.~\ref{fig:si_pertask_encounters}b):
\begin{enumerate}
\item \textbf{Head-on meetings (Rule 14, 2 episodes, 84.5 m)}: One open-water starboard-passing head-on encounter (410 steps, 38.1 m, $0.94\text{ m/s}$) and one proactive deceleration-and-wait yield encounter outside an oncoming vessel track before resuming transit (590 steps, 46.4 m, $0.79\text{ m/s}$).
\item \textbf{Crossing encounters (Rules 15 and 17, 4 episodes, 214.7 m)}: One starboard crossing give-way passage passing astern of the crossing vessel (571 steps, 58.2 m, $1.02\text{ m/s}$), one port-bow stand-on crossing holding a steady predictable heading (531 steps, 32.1 m, $0.60\text{ m/s}$), one shoreline-constrained starboard crossing compressing navigable width alongside a tree-lined bank (601 steps, 56.0 m, $0.94\text{ m/s}$) and one dynamic crossing replan where the starboard target vessel alters course mid-encounter and widens collision risk, forcing a smooth reroute astern (541 steps, 68.4 m, $1.26\text{ m/s}$).
\item \textbf{Overtaking encounters (Rules 13 and 17, 4 episodes, 278.1 m)}: One port-side overtaking maneuver past a slower same-direction vessel (479 steps, 58.6 m, $1.23\text{ m/s}$), one starboard-side overtaking maneuver (430 steps, 56.4 m, $1.31\text{ m/s}$), one overtaken stand-on voyage maintaining a predictable course as a vessel overtakes along the port quarter (621 steps, 60.1 m, $0.97\text{ m/s}$) and one dynamic overtaking abort where the target vessel accelerates suddenly during overtaking, requiring smooth deceleration into steady astern following (900 steps, 103.1 m, $1.15\text{ m/s}$).
\end{enumerate}
Each Group E trajectory carries two semantically equivalent natural-language instructions (Versions A and B) following the identical 12-style trajectory-locked VLN protocol. All 10 trajectories are stored in a standalone evaluation manifest and excluded at 100\% from every simulation training and inland-lake Session 1 adaptation split, providing both a strict zero-shot sim-to-real test for simulation-only checkpoints and a zero-exposure cross-waterway transfer test for lake-adapted checkpoints without retraining any policy.

\section{Extended WaterCraft architecture, domain bridge and baseline construction}
\label{sec:si_arch}

\subsection{Parameter budget, once-per-leg text caching and five-part domain bridge}
In WaterCraft-Base (647.6 M total parameters, 79.8 M trainable parameters), 566.6 M parameters reside in the frozen BGE-M3 multilingual text encoder, while the active closed-loop sensorimotor stack comprises only 81.0 M parameters (an ImageNet-pretrained ResNet-34 RGB encoder at $224 \times 224$ resolution yielding 16 spatial tokens per view, a lightweight convolutional depth encoder yielding nine tokens per view, a six-channel $128 \times 128$ BEV pillar lidar encoder yielding 16 tokens, the two-layer causal HydroFieldObserver yielding four physical tokens, a six-layer $D = 512$ cross-modal Transformer, FluidDriftRollout and the four-layer conditional DiT flow head) requiring 12.9 GFLOPs per single-camera real-vessel cycle (Fig.~\ref{edfig:watercraft_arch}). Because natural-language mission instructions remain constant across an entire navigation leg (typically 15 to 250 s), caching the frozen text token embeddings once at leg initiation eliminates 87.5\% of total model parameters from the 10 Hz control loop without any approximation error.

To bridge the embodiment and sensor gap between the four-camera depth-and-ADCP simulated 4.85 m vessel and the single-camera depth-free flow-sensorless 1.27 m real catamaran without using target-domain labels, training applies five physical alignment mechanisms simultaneously:
\begin{enumerate}
\item \textbf{Stochastic multi-view camera masking}: Non-front surround views (left, right and rear) are dropped independently with 50\% probability during simulation training and replaced by learned missing-view tokens, ensuring single-camera invariance on the real boat.
\item \textbf{Water-surface depth dropout injection}: Lower-half image depth pixels corresponding to specular water reflections are masked with 50\% probability alongside full-stream depth masking, teaching the 11-dimensional degradation gate $\boldsymbol{d}_{\text{deg}, t}$ to zero reliance on absent or corrupted depth channels.
\item \textbf{Downward lidar water-absorption dropout}: Simulated water-surface lidar returns are stochastically thinned by 45\% while raw point clouds undergo exact inertial roll-pitch gravity leveling $\tilde{\boldsymbol{p}}_i = \boldsymbol{R}_y(\theta_t)\boldsymbol{R}_x(\phi_t)\boldsymbol{p}_i$ prior to six-channel $128 \times 128$ bird-eye-view pillar rasterization over $[-50, 50]\text{ m} \times [-50, 50]\text{ m} \times [-4, 12]\text{ m}$.
\item \textbf{Privileged ADCP dropout and Fossen self-supervision}: Simulated current-profiler availability $m_{\text{adcp}}$ is masked to zero with 50\% probability so the two-layer causal Transformer in HydroFieldObserver must reconstruct planar currents $\hat{\boldsymbol{v}}_{\text{curr}}^{\text{hist}}$ and wind-wave wrenches $\hat{\boldsymbol{w}}_{\text{wind+wave}}$ purely from the 1.6 s (eight steps at 0.2 s stride) history of inertial attitude, hull surge/sway/yaw-rate increments, sideslip $\beta_\tau = \mathrm{atan2}(v_\tau, |u_\tau| + 0.1)$ and twin-thruster commands.
\item \textbf{Coordinate and hybrid action unification}: Inertial frames are unified into East-North-Up and body-forward-left-up conventions, and the four-layer conditional DiT flow controller predicts an eight-dimensional hybrid action trajectory over $H = 16$ steps (1.6 s) combining commanded surge and yaw-rate setpoints $(v_{\text{cmd}}, \omega_{\text{cmd}})$, normalized port/starboard thruster effort $(T_L, T_R)$ (scaled by 1,000 N WAM-V full-scale equivalent) and planar ego SE(2) waypoints $(\Delta x, \Delta y, \sin\Delta\psi, \cos\Delta\psi)$.
\end{enumerate}

\subsection{Seventeen maritime sub-phase prototypes and HydroMemory stability guarantees}
The auxiliary phase head in WaterCraft projects global fused scene context $\boldsymbol{g}_t$ onto $P = 17$ learnable maritime sub-phase prototypes trained via masked auxiliary cross-entropy supervision strictly on the 1,560 long-horizon simulation navigation missions carrying 3,880 phase annotations (cross-entropy loss is masked identically on all unannotated simulation trajectories and all 78 real-waterway trajectories, while deployment requires zero external phase labels because soft prototype weights are inferred end to end from $\boldsymbol{g}_t$): departure acceleration, open-water cruise, straight corridor tracking, curved corridor tracking, gate alignment and crossing, bridge underpass transit, static obstacle slalom, dynamic head-on give-way, lead-vessel following, crossing-traffic yield, mid-voyage event replanning, semantic target approach, safe standoff inspection, lawnmower sweep leg, harbour deceleration, slip docking/undocking and precision station-keeping hold. Conditioning FluidDriftRollout and the $K = 8$ fluid-warped trajectory primitives on soft phase mixtures prevents mode averaging between cruising and station-keeping regimes.

Within HydroMemory (Fig.~\ref{edfig:mod_memory_flow}a), rotating body-frame current and wind-wrench estimates into an earth-fixed reference frame prior to Ornstein-Uhlenbeck temporal and spatial decay prevents ego yaw rotations from corrupting stored flow directions. Stability against stale or glare-corrupted memory injection is guaranteed by three coupled gates: (1) visual-quality Bayesian variance inflation drives observation write precision $\tilde{\Pi}_{\text{obs}} \to 0$ during sun-glare whiteouts or sensor blackouts ($100.0\%$ corrupted-frame rejection in Regimes III-a and III-b), (2) Mahalanobis innovation resetting ($D_{\text{Maha}}^2 > \eta_{\text{shift}} = 3.2$) exponentially inflates stale prior variance upon sudden current reversals, and (3) the hard signal-to-noise gate $g_{\text{snr}}^{\text{fluid}} = \mathrm{ReLU}(\tanh(0.85(\bar{\Pi}_{\text{prior}, c} - 1.25)))$ identically zeroes memory injection ($g_{\text{snr}}^{\text{fluid}} = 0.000$) after prolonged temporal gaps such as the 180 s hiatus in Regime IV.

\subsection{Competing baseline construction and multimodal parity}
To guarantee strictly controlled architectural comparisons independent of dataset or sensor access discrepancies, all 12 competing learning baselines are re-implemented within the unified USVDrive training and evaluation codebase using identical train/validation/test manifests, quantile action normalizers ($[-1.5, 1.5]$), eight-dimensional hybrid action targets ($H = 16$ steps at 10 Hz unless inherently single-step) and exponential moving average (EMA, decay 0.999) checkpointing (Table~\ref{tab:si_baseline_parity}). Except where a canonical architecture explicitly restricts inputs to single-view vision and text (Native OpenVLA-7B), every baseline receives the identical four-view RGB, metric depth, 3D lidar bird-eye-view and hull proprioceptive streams:
\begin{itemize}
\item \textbf{BC-Transformer (630.8 M total, 63.1 M trainable)}: Shares the exact ResNet-34 four-view RGB encoder ($224 \times 224$), convolutional depth encoder, $128 \times 128$ lidar BEV encoder, instant proprioception projector and frozen BGE-M3 language encoder of WaterCraft-Base, fused through a six-layer cross-modal Transformer and decoded directly into $16 \times 8$ continuous action chunks via a four-layer deterministic Smooth-L1 Transformer head without fluid inference or trajectory anchors.
\item \textbf{ACT CVAE (640.1 M total, 72.3 M trainable)}: Adapts Action Chunking with Transformers to multimodal marine control by pairing the identical multimodal perception trunk with a 32-dimensional conditional variational autoencoder ($\beta_{\text{KL}} = 0.05$) during training and zero-mean latent prior decoding over $H = 16$ steps at inference.
\item \textbf{Diffusion Policy (637.4 M total, 69.6 M trainable)}: Pairs the identical multimodal perception trunk with a four-layer conditional Diffusion Transformer trained under a 100-step cosine noise schedule from isotropic Gaussian white noise $\mathcal{N}(\mathbf{0}, \boldsymbol{I})$ and evaluated with 16-step DDIM denoising per 1.6 s chunk.
\item \textbf{SmolVLA-500M (546.7 M total, 51.0 M trainable)}: Implements a compact edge VLA flow baseline built on SmolVLM2-500M-Video-Instruct ($384 \times 384$ resolution with rank-16 LoRA adaptation) fused with lidar BEV, depth and single-step hull proprioception, decoded via standard 10-step midpoint rectified flow initialized from Gaussian white noise (serving as the direct same-backbone control for WaterCraft-SmolVLM2-500M at 556.9 M parameters).
\item \textbf{Pi0-InternVL3 (977.4 M total, 43.6 M trainable)}~\cite{rss2025_avisionlanguagea}: Adapts the $\pi_0$ VLM-flow paradigm to InternVL3-1B ($448 \times 448$ InternViT-300M plus Qwen2.5-0.5B with rank-16 LoRA) fused with multimodal lidar, depth and hull state tokens, generating $16 \times 8$ continuous actions through a 10-step Beta-time-warped rectified-flow action expert initialized from Gaussian white noise.
\item \textbf{OpenVLA-Discrete (970.8 M total, 37.0 M trainable)}: Fine-tunes InternVL3-1B with rank-16 LoRA and multimodal sensor tokens to predict 256-bin quantile-discretized action tokens autoregressively. In unified 32-step HydroArena testing, it executes closed-loop single-step ($H = 1$, 0.1 s) replanning across all 32 steps (consuming 540.0 ms per step or 17.3 s per 3.2 s window).
\item \textbf{OpenVLA-7B Native (7,640.5 M total, 170.7 M trainable)}~\cite{kim2024openvla}: Preserves the canonical Prismatic DinoSigLIP ($224 \times 224$ dual DINOv2 plus SigLIP vision backbone) and Llama-2-7B architecture mapping front RGB observations and natural-language prompts directly to 256-bin discrete action tokens decoded autoregressively over $H = 16$ steps.
\item \textbf{OpenVLA-OFT-7B (7,651.2 M total, 181.4 M trainable)}: Upgrades OpenVLA-7B following optimized fine-tuning best practices by ingesting all four surround RGB views and hull proprioceptive states, enabling bidirectional parallel action-query attention inside Llama-2-7B and predicting continuous $16 \times 8$ actions in a single forward pass via an MLP-ResNet L1 regression head (cutting server P50 latency from 789.6 ms to 137.8 ms).
\item \textbf{BEVFusion-TransFuser (610.1 M total, 42.3 M trainable)}: Represents multi-sensor 3D autonomous driving fusion by projecting four-view camera, depth and raw un-leveled 3D lidar features onto a flat static BEV plane fused with language and proprioception, decoding sequential waypoints and twin-thruster commands via an autoregressive GRU head.
\item \textbf{DiffusionDrive (637.5 M total, 69.8 M trainable)}: Adapts truncated anchor-diffusion 3D driving control by clustering $K = 8$ static calm-water trajectory anchors from training demonstrations on a flat BEV plane and applying two-step truncated DDIM denoising without kinematic or hydrodynamic anchor warping.
\item \textbf{LAW (644.5 M total, 76.7 M trainable)}~\cite{xia2026drivelaw}: Adapts latent action-world modeling by jointly optimizing a next-step full-scene multimodal latent world-prediction objective alongside a 10-step continuous flow action decoder without separating chaotic water-surface appearance from subsurface fluid dynamics.
\item \textbf{VLM + Fossen LOS-PID (954.0 M total, 20.3 M trainable)}~\cite{lin2026language,wu2026rivervln}: Fine-tunes InternVL3-1B with rank-16 LoRA and multimodal inputs to predict a lookahead subgoal and four geometric path knots over 1.6 s, tracked at 10 Hz by a classical Fossen proportional line-of-sight surge and heading PID controller ($8.0\text{ m}$ lookahead radius) assuming zero sideslip over each short planning window.
\end{itemize}

\begin{table}[h!]
\caption{\textbf{Architecture, multimodal sensor parity and optimization schedule across WaterCraft and all 12 competing baselines.}}
\label{tab:si_baseline_parity}
\fontsize{6.3}{8.1}\selectfont
\setlength{\tabcolsep}{1.1pt}
\begin{tabular*}{\textwidth}{@{\extracolsep{\fill}}p{2.6cm}p{3.1cm}p{3.3cm}p{2.4cm}c@{}}
\toprule
Policy Family / Model & Visual and Language Encoders & Non-Visual Sensor Inputs & Action Decoder ($D_{\text{act}} = 8$) & Schedule (LR, Ep.) \\
\midrule
WaterCraft-Base & ResNet-34 ($224^2$, 4v) + BGE-M3 & Grav-Lidar BEV + Dep + 1.6 s Prop/ADCP & $K = 8$ Fluid-Warped 2-Step DiT & $2\times 10^{-4}$, 10 ep \\
WaterCraft-MLLMs & SmolVLM2 ($384^2$), InternVL3 ($448^2$), Qwen2.5-VL ($224^2$) + LoRA ($r=16$) & Grav-Lidar BEV + Dep + 1.6 s Prop/ADCP & $K = 8$ Fluid-Warped 2-Step DiT & $2\times 10^{-4}$, 5 to 10 ep \\
BC-Transformer & ResNet-34 ($224^2$, 4v) + BGE-M3 & Lidar BEV + Dep + IMU/Prop/ADCP & 4-Layer Smooth-L1 Transformer & $1.5\times 10^{-4}$, 8 ep \\
ACT CVAE & ResNet-34 ($224^2$, 4v) + BGE-M3 & Lidar BEV + Dep + IMU/Prop/ADCP & Latent-32 CVAE Decoder ($\beta=0.05$) & $1.0\times 10^{-4}$, 8 ep \\
Diffusion Policy & ResNet-34 ($224^2$, 4v) + BGE-M3 & Lidar BEV + Dep + IMU/Prop/ADCP & 100/16-Step Cosine DDIM DiT & $1.5\times 10^{-4}$, 8 ep \\
SmolVLA-500M & SmolVLM2-500M ($384^2$) + LoRA & Lidar BEV + Dep + 1-Step Prop & 10-Step Midpoint Rectified Flow & $2.0\times 10^{-4}$, 6 ep \\
Pi0-InternVL3 & InternVL3-1B ($448^2$, 4v) + LoRA & Lidar BEV + Dep + IMU/Prop/ADCP & 10-Step Beta-Time Rectified Flow & $2.0\times 10^{-4}$, 6 ep \\
OpenVLA-Discrete & InternVL3-1B ($448^2$, 4v) + LoRA & Lidar BEV + Dep + IMU/Prop/ADCP & 256-Bin Autoregressive ($H = 1$ eval) & $2.0\times 10^{-4}$, 6 ep \\
OpenVLA-7B (Native) & DinoSigLIP ($224^2$, 1v) + Llama-2-7B & Front RGB + Text Only (Canonical) & 256-Bin Autoregressive ($H = 16$) & $1.5\times 10^{-4}$, 5 ep \\
OpenVLA-OFT-7B & DinoSigLIP ($224^2$, 4v) + Llama-2-7B & 4-View RGB + Hull Proprioception & Parallel Bidir. MLPResNet L1 & $1.5\times 10^{-4}$, 5 ep \\
BEVFusion-TransF. & ResNet-34 ($224^2$, 4v) + BGE-M3 & Static-Plane Lidar BEV + Dep + Prop & Autoregressive GRU Waypoint/Thr. & $1.5\times 10^{-4}$, 8 ep \\
DiffusionDrive & ResNet-34 ($224^2$, 4v) + BGE-M3 & Static-Plane Lidar BEV + Dep + Prop & $K = 8$ Static Anchors, 2-Step DDIM & $1.5\times 10^{-4}$, 8 ep \\
LAW (Latent Action) & ResNet-34 ($224^2$, 4v) + BGE-M3 & Lidar BEV + Dep + IMU/Prop/ADCP & Latent World Loss + 10-Step Flow & $1.5\times 10^{-4}$, 8 ep \\
VLM + LOS-PID & InternVL3-1B ($448^2$, 4v) + LoRA & Lidar BEV + Dep + IMU/Prop/ADCP & Subgoal Head + 8 m Prop. LOS-PID & $2.0\times 10^{-4}$, 6 ep \\
\bottomrule
\end{tabular*}
\end{table}

\section{Fossen digital-twin identification, MSDS formulation and ReinFlow-GRPO dynamics}
\label{sec:si_hydroarena}

\subsection{Grey-box 3-DoF Fossen digital-twin identification and midpoint lidar reprojection}
Closed-loop evaluation across all 84,632 evaluation windows (23,059 validation, 22,969 in-distribution, 37,585 Sea-OOD, 165 Scene-OOD and 854 held-out real-waterway windows) and Stage-2 ReinFlow-GRPO post-training are conducted in HydroArena using constrained grey-box three-degree-of-freedom Fossen digital twins fitted strictly on training-split transitions (the VRX training split for simulation and Session 1 adaptation runs for the real inland lake, Table~\ref{tab:si_twins}). Each twin parameterizes accelerations directly over dimensionless normalized thruster commands $(T_L, T_R) \in [-1, 1]^2$, where surge propulsion is $f_x = 0.5(g_L T_L + g_R T_R)$ with asymmetric gains $g_i = k_{T,\text{fwd}}$ ($T_i \ge 0$) or $k_{T,\text{rev}}$ ($T_i < 0$), yaw moment is $m_z = k_\psi(T_L - T_R)$ and diagonal dimensionless inertia $(M_u, M_v, M_r)$ normalizes force-to-acceleration ratios ($\text{m/s}^2$ per unit normalized thrust). Forward integration uses second-order Runge-Kutta stepping at $\Delta t = 0.1\text{ s}$ over 32 steps (3.2 s). On the 4.85 m VRX vessel, one-step velocity prediction achieves $R^2 = 0.9953$ and open-loop 16-step rollout achieves $R^2 = 0.9716$. On the 1.27 m real lake unmanned surface vessel (USV, modeled with a 1.60 m by 0.90 m padded safety collision footprint), 0.1 s single-step finite differences are noisy owing to meter-level GNSS Doppler quantization, whereas multi-step integration averages quantization jitter to achieve $R^2 = 0.6978$ over 16 steps (1.6 s), capturing the strong lateral sway hydrodynamic damping ($D_{l,v} = 6.40$, $D_{q,v} = 9.29$) of the twin-pontoon hull.

\begin{table}[h!]
\caption{\textbf{Identified grey-box 3-DoF Fossen digital-twin parameters (normalized-command convention) for HydroArena closed-loop evaluation and RL.}}
\label{tab:si_twins}
\fontsize{6.6}{8.5}\selectfont
\setlength{\tabcolsep}{1.3pt}
\begin{tabular*}{\textwidth}{@{\extracolsep{\fill}}lcccccccc@{}}
\toprule
Domain Twin & $M_u, M_v, M_r$ & $D_{l,u}, D_{l,v}, D_{l,r}$ & $D_{q,u}, D_{q,v}, D_{q,r}$ & $k_{T,\text{fwd}}/k_{T,\text{rev}}$ & $k_\psi$ & $v_{\max}$ & Footprint & 16-Step $R^2$ \\
\midrule
Sim VRX WAM-V & 1.68, 1.77, 1.71 & 1.00, 0.51, 1.43 & 0.32, 0.51, 0.79 & 3.87 / 6.20 & $-$0.452 & 4.5 m/s & $4.85 \times 2.44$ m & 0.9716 \\
Real Lake USV & 2.83, 1.05, 0.84 & 0.42, 6.40, 0.84 & 0.51, 9.29, 0.47 & 0.63 / 0.21 & $-$0.653 & 2.4 m/s & $1.60 \times 0.90$ m$^*$ & 0.6978 \\
\bottomrule
\end{tabular*}
\vspace{3pt}\par\noindent\scriptsize $^*$Includes a conservative rigid safety clearance envelope around the physical 1.27 m hull for lidar collision checking.
\end{table}

At the $t = 1.6\text{ s}$ midpoint of every 3.2 s closed-loop evaluation, raw $t = 0$ gravity-leveled three-dimensional lidar obstacle points are rigidly rotated and translated into the Fossen-integrated drifted hull pose $(x_{16}, y_{16}, \psi_{16})$ to regenerate the six-channel $128 \times 128$ bird-eye-view grid (assuming quasi-static world obstacle positions over 1.6 s), while the simulated 1.6 s surge, sway, yaw-rate, IMU yaw quaternion and thruster history rolls forward dynamically to update HydroFieldObserver for second-chunk recovery. Because simulator re-rendering is not invoked, camera RGB tensors remain fixed at their $t = 0$ anchor frames, placing closed-loop lateral drift observability on 3D lidar geometry and hull proprioception. Under the storm stress regime, a counterfactual $1.0\text{ m/s}$ transverse cross-current gust perpendicular to the reference corridor and an alternating $\pm 1.0\text{ m}$ lateral off-track perturbation are applied across all 32 steps.

\subsection{Maritime Surface Driving Score (MSDS) formulation and crab-angle exemption}
The Maritime Surface Driving Score ($\mathrm{MSDS} \in [0, 1]$, Eq.~\eqref{eq:msds}) multiplies a hard lidar safety gate $S_{\text{NC}} \cdot (0.4 + 0.6 S_{\text{TTC}})$ by $0.35 S_{\text{EP}} + 0.30 S_{\text{Corr}} + 0.20 S_{\text{Sync}} + 0.15 S_{\text{Wave}}$, with exact sub-terms defined over minimum oriented hull-box to 3D lidar obstacle distance $d_{\min}$ ($d_{\text{safe}} = 1.5\text{ m}$ in simulation and $0.9\text{ m}$ on the real boat), mean excess cross-track error $\bar{e}_{\text{exc}} = \frac{1}{32}\sum_t \max(0, e_{\perp, t} - w_{\text{free}})$ ($w_{\text{free}} = 0.80\text{ m}, \tau_{\text{corr}} = 2.20\text{ m}$), along-corridor progress ratio $r_{\text{prog}} = \mathrm{clip}((\boldsymbol{p}_{32} \cdot \hat{\boldsymbol{t}}_{\text{ref}})/\|\boldsymbol{p}_{\text{ref}, 32}\|_2, 0, 1.15)$, terminal FDE $d_{\text{end}}$, mean planned-versus-Fossen trajectory deviation $\bar{d}_{\text{plan}}$ and second-order thruster jerk $J_{\text{thr}} = \frac{1}{30}\sum_t \|\Delta_t^2 \boldsymbol{T}_t\|_2$:
\begin{equation}
\begin{split}
S_{\text{NC}} &= \mathbb{I}(d_{\min} \ge 0.08\text{ m}), \qquad S_{\text{TTC}} = \mathrm{clip}(d_{\min} / d_{\text{safe}}, 0, 1), \qquad S_{\text{Corr}} = \exp(-\bar{e}_{\text{exc}} / \tau_{\text{corr}}), \\
S_{\text{EP}} &= \begin{cases} \exp(-d_{\text{end}} / 1.50), & \text{station phases} \\ \mathrm{clip}\!\big(\min(r_{\text{prog}}, 2 - \max(1, r_{\text{prog}})) + b_{\text{stbd}}, 0, 1\big), & \text{transit phases}, \end{cases} \\
S_{\text{Sync}} &= \exp(-\bar{d}_{\text{plan}} / 2.00), \qquad S_{\text{Wave}} = \exp(-1.2\,J_{\text{thr}}),
\end{split}
\label{eq:si_msds_terms}
\end{equation}
where $b_{\text{stbd}} = 0.03$ rewards starboard passing of head-on obstacles under directionally neutral prompts. Unlike terrestrial autonomous driving metrics that penalize yaw deviation $|\psi_t - \chi_{\text{path}}|$, $S_{\text{Corr}}$ evaluates center-of-mass containment inside the navigable corridor while granting full exemption to bow crab angle.

\subsection{Stage-2 ReinFlow-GRPO closed-loop optimization dynamics and KL stability}
\begin{figure}[t]
\centering
\includegraphics[width=\textwidth]{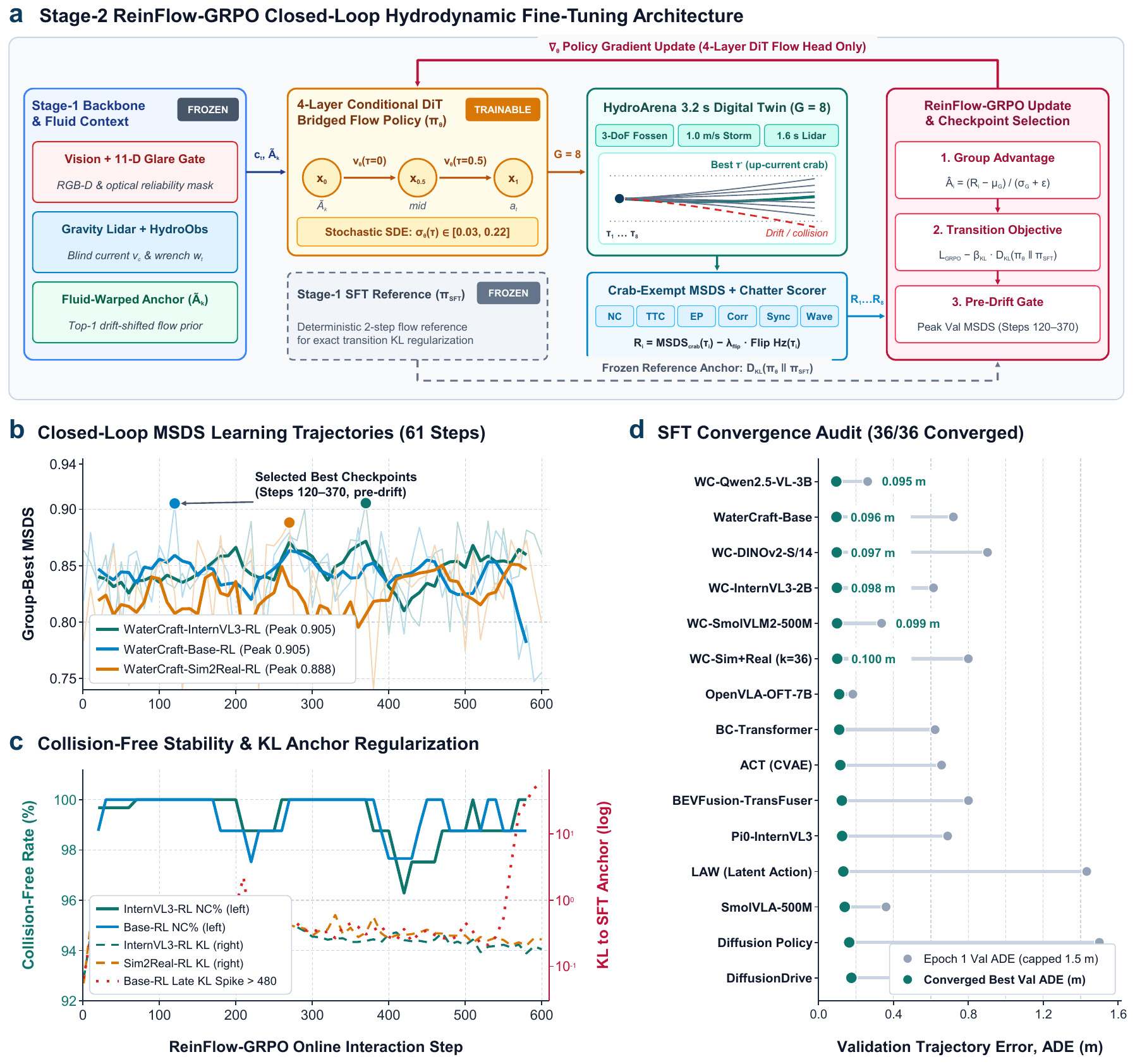}
\caption{\textbf{Stage-2 ReinFlow-GRPO online RL architecture, 600-step optimization dynamics and 36-checkpoint SFT convergence audit.} \textbf{a}, Closed-loop group-rollout architecture coupling frozen Stage-1 multimodal perception and HydroFieldObserver representations to a trainable four-layer conditional DiT flow actor inside HydroArena with closed-form KL anchoring against $\pi_{\text{SFT}}$. \textbf{b}, Group-best closed-loop MSDS trajectories across 600 online interaction steps (61 logged checkpoints) for WaterCraft-InternVL3-RL, WaterCraft-Base-RL and WaterCraft-Sim2Real-RL. \textbf{c}, Concurrent group collision-free survival rate (left axis) and log-scale KL divergence relative to the frozen Stage-1 SFT anchor (right axis), showing intrinsic KL stability in MLLM-conditioned InternVL3-RL versus late-stage drift after step 480 in modular Base-RL. \textbf{d}, Automated epoch-1 to best validation ADE reduction across representative supervised WaterCraft and baseline runs (full 36-run audit in Table~\ref{tab:si_convergence}).}
\label{fig:si_rl_conv}
\end{figure}

Figure~\ref{fig:si_rl_conv}a to c details the Stage-2 ReinFlow-GRPO online fine-tuning architecture and 600-step optimization trajectories across WaterCraft-Base-RL, WaterCraft-Sim2Real-RL and WaterCraft-InternVL3-RL. Freezing 100\% of visual, lidar, language, phase and HydroFieldObserver weights restricts policy gradient updates exclusively to the four-layer conditional DiT velocity head and bounded exploration noise schedule $\sigma_\theta(\tau_m) \in [0.03, 0.22]$. At each online iteration, $G = 8$ dual-chunk 3.2 s rollouts are sampled per state under shared counterfactual cross-current gusts (up to $0.85\text{ m/s}$) and $\pm 1.0\text{ m}$ off-track offsets. Group-normalized advantages $\hat{A}_{b, g} = (\mathrm{MSDS}_{b, g} - \mu_b)/(\sigma_b + 10^{-4})$ reinforce active up-current bow crabbing and smooth thruster damping without requiring a separate learned value critic.

Across the 61 logged evaluation intervals spanning 600 online steps (Fig.~\ref{fig:si_rl_conv}b,c), group-mean MSDS rises from 0.793 to 0.882 (group-best 0.905 at step 120) in WaterCraft-Base-RL, from 0.760 to 0.860 (group-best 0.888 at step 270) in WaterCraft-Sim2Real-RL and from 0.834 to 0.886 (group-best 0.905 at step 370) in WaterCraft-InternVL3-RL, maintaining 98\% to 100\% collision-free survival across the optimization plateau. Comparing KL divergence trajectories uncovers a notable architectural interaction: conditioning the DiT head on frozen pretrained MLLM tokens in WaterCraft-InternVL3-RL and co-trained Sim+Real features in WaterCraft-Sim2Real-RL keeps policy divergence bounded below 0.55 throughout all 600 steps (finishing at $\mathrm{KL} = 0.181$ and $0.254$, respectively), whereas modular ResNet-34 conditioning in WaterCraft-Base-RL remains stable through step 450 ($\mathrm{KL} \approx 0.40$) before experiencing late-stage drift after step 480 ($\mathrm{KL} = 59.98$ at step 600). Selecting the validation-gated peak MSDS checkpoint alongside step-wise $\beta_{\text{KL}} = 0.04$ regularization secures maximum storm cross-current resilience prior to any late-stage drift.

\section{Automated 36-checkpoint convergence audit and full 54-run leaderboards}
\label{sec:si_leaderboard}

Every one of the 36 trained models (WaterCraft-Base, two pilot v1 checkpoints and one Sim+Real pilot v1 checkpoint verifying architectural progression from single-branch flow to decoupled fluid-warped v2 bridging, three ReinFlow-GRPO checkpoints, seven alternative visual and MLLM backbones spanning 0.5 B to 8.0 B parameters, three nested data-scaling checkpoints, four cross-session real-waterway $k$-shot checkpoints, three sensor/observer/rollout ablations plus the noise-flow anchor ablation and two recurrent memory plugins, and 12 competing learning baselines) is trained on eight NVIDIA A800-80GB GPUs and verified by an automated convergence gate before evaluation (Fig.~\ref{fig:si_rl_conv}d and Table~\ref{tab:si_convergence}). Every supervised model achieves between 26.2\% and 89.9\% validation loss reduction from epoch 1 to best EMA checkpoint with millimeter-scale tail epoch deltas, confirming zero under-trained baselines. Comparing pilot v1 checkpoints against v2 checkpoints further quantifies our controller refinement: upgrading from pilot v1 to full decoupled fluid-warped v2 cuts validation ADE from 0.159 m to 0.096 m on WaterCraft-Base, from 0.145 m to 0.102 m on WaterCraft-InternVL3-1B and from 0.173 m to 0.100 m on WaterCraft Sim+Real. Together with 18 idealized and wall-clock frontier cloud evaluations, the complete benchmark spans 54 evaluated configurations.

\begin{table}[h!]
\caption{\textbf{Complete automated convergence audit across all 36 trained supervised and reinforcement-learning checkpoints.}}
\label{tab:si_convergence}
\fontsize{5.9}{7.6}\selectfont
\setlength{\tabcolsep}{0.9pt}
\begin{tabular*}{\textwidth}{@{\extracolsep{\fill}}lcccccc@{}}
\toprule
Trained Checkpoint & Stage & Ep. (Steps) & Val Loss (Ep. 1/Best) & Val Metric (Ep. 1/Best) & Drop / Note & Status \\
\midrule
WaterCraft-Base (SFT) & SFT & 10 (9760) & 0.4087 / 0.0823 & 0.720 / 0.096 m & $-$79.9\% & Converged \\
WaterCraft-Base-RL (GRPO) & GRPO & 600 (61 logs) & MSDS 0.793 / 0.882 & Val-Gated Best & KL 59.98$^*$ & Converged \\
WaterCraft-Base (Pilot v1) & SFT & 8 (7820) & 0.3538 / 0.0655 & 1.399 / 0.159 m & $-$81.5\% & Converged \\
WaterCraft-DINOv2-S/14 & SFT & 10 (9780) & 0.4736 / 0.0801 & 0.902 / 0.097 m & $-$83.1\% & Converged \\
WaterCraft-SigLIP2-B/16 & SFT & 10 (9780) & 0.4534 / 0.0825 & 0.986 / 0.100 m & $-$81.8\% & Converged \\
WaterCraft-SmolVLM2-500M & SFT & 6 (11720) & 0.1726 / 0.0764 & 0.337 / 0.099 m & $-$55.8\% & Converged \\
WaterCraft-InternVL3-1B & SFT & 6 (7820) & 0.2851 / 0.0805 & 0.566 / 0.102 m & $-$71.8\% & Converged \\
WaterCraft-InternVL3-1B (Pilot v1) & SFT & 6 (7820) & 0.2123 / 0.0635 & 0.711 / 0.145 m & $-$70.1\% & Converged \\
WaterCraft-InternVL3-RL (GRPO) & GRPO & 600 (61 logs) & MSDS 0.834 / 0.886 & Val-Gated Best & KL 0.18$^*$ & Converged \\
WaterCraft-InternVL3-2B & SFT & 6 (11720) & 0.1964 / 0.0774 & 0.614 / 0.098 m & $-$60.6\% & Converged \\
WaterCraft-Qwen2.5-VL-3B & SFT & 6 (12220) & 0.1403 / 0.0742 & 0.262 / 0.095 m & $-$47.2\% & Converged \\
WaterCraft-InternVL3-8B & SFT & 5 (8680) & 0.1884 / 0.0832 & 0.414 / 0.102 m & $-$55.8\% & Converged \\
WaterCraft Sim+Real ($k = 36$) & SFT & 10 (9800) & 0.4738 / 0.0849 & 0.800 / 0.100 m & $-$82.1\% & Converged \\
WaterCraft Sim+Real (Pilot v1) & SFT & 8 (7840) & 0.3997 / 0.0692 & 1.544 / 0.173 m & $-$82.7\% & Converged \\
WaterCraft Sim+Real-RL (GRPO) & GRPO & 600 (61 logs) & MSDS 0.760 / 0.860 & Val-Gated Best & KL 0.25$^*$ & Converged \\
WaterCraft Sim+Real ($k = 5$) & SFT & 10 (9780) & 0.4490 / 0.0848 & 0.891 / 0.100 m & $-$81.1\% & Converged \\
WaterCraft Sim+Real ($k = 10$) & SFT & 10 (9780) & 0.4547 / 0.0843 & 0.683 / 0.099 m & $-$81.5\% & Converged \\
WaterCraft Sim+Real ($k = 20$) & SFT & 10 (9780) & 0.4494 / 0.0846 & 0.879 / 0.100 m & $-$81.2\% & Converged \\
WaterCraft-Base (10\% Sim) & SFT & 10 (940) & 1.7892 / 0.3770 & 1.979 / 0.619 m & $-$78.9\% & Converged \\
WaterCraft-Base (25\% Sim) & SFT & 10 (2400) & 1.3836 / 0.1397 & 1.653 / 0.283 m & $-$89.9\% & Converged \\
WaterCraft-Base (50\% Sim) & SFT & 10 (4820) & 0.9158 / 0.0969 & 1.275 / 0.111 m & $-$89.4\% & Converged \\
w/o FluidDriftRollout & SFT & 8 (7800) & 0.4087 / 0.0833 & 0.718 / 0.100 m & $-$79.6\% & Converged \\
w/o DegGate \& Gravity & SFT & 8 (7800) & 0.3498 / 0.0843 & 0.715 / 0.100 m & $-$75.9\% & Converged \\
w/o HydroFieldObserver & SFT & 8 (7800) & 0.4166 / 0.0711 & 0.976 / 0.095 m & $-$82.9\% & Converged \\
BC-Transformer (Imit.) & SFT & 8 (7800) & 0.0519 / 0.0188 & 0.622 / 0.110 m & $-$63.8\% & Converged \\
ACT CVAE (Imit.) & SFT & 8 (7800) & 0.1580 / 0.0398 & 0.657 / 0.116 m & $-$74.8\% & Converged \\
Diffusion Policy (Imit.) & SFT & 8 (7800) & 0.2022 / 0.0232 & 2.975 / 0.164 m & $-$88.5\% & Converged \\
SmolVLA-500M (Noise Flow) & SFT & 6 (11720) & 0.1404 / 0.0455 & 0.360 / 0.140 m & $-$67.6\% & Converged \\
Pi0-InternVL3 (Flow VLA) & SFT & 6 (7820) & 0.1635 / 0.0474 & 0.690 / 0.126 m & $-$71.0\% & Converged \\
OpenVLA-Discrete ($H = 1$) & SFT & 6 (7820) & 1.8418 / 0.8744 & 0.341 / 0.043 m & $-$52.5\% & Converged \\
OpenVLA-7B (Native 256-Bin) & SFT & 5 (9760) & 1.3983 / 0.9462 & 1.832 / 0.988 m & $-$32.3\% & Converged \\
OpenVLA-OFT-7B (Cont. L1) & SFT & 5 (9760) & 0.0723 / 0.0534 & 0.183 / 0.110 m & $-$26.2\% & Converged \\
BEVFusion-TransFuser (3D) & SFT & 8 (7800) & 0.2211 / 0.0547 & 0.800 / 0.124 m & $-$75.2\% & Converged \\
DiffusionDrive (3D Anchors) & SFT & 8 (7800) & 0.3399 / 0.1215 & 1.119 / 0.176 m & $-$64.2\% & Converged \\
LAW (Latent Action) & SFT & 8 (7800) & 0.3343 / 0.0468 & 1.432 / 0.132 m & $-$86.0\% & Converged \\
VLM + Fossen LOS-PID & SFT & 6 (7820) & 0.3047 / 0.0373 & 2.284 / 0.387 m & $-$87.7\% & Converged \\
\bottomrule
\end{tabular*}
\vspace{3pt}\par\noindent\scriptsize $^{*}$Lists terminal step-600 KL divergence: validation-gated best checkpoints are selected at step 120 (KL 0.40) for Base-RL, step 270 (KL 0.42) for Sim2Real-RL and step 370 (KL 0.24) for InternVL3-RL.
\end{table}

Table~\ref{tab:si_full_openloop} reports complete open-loop trajectory accuracy, twin-thruster actuation physics, blind fluid-probe accuracy and single-stream server latency across all primary trained families, including single-step autoregressive OpenVLA-Discrete ($H = 1$ step evaluation from an 8-step 256-bin InternVL3-1B discrete action head, excluded from 16-step horizon averages in Table~\ref{tab:main_benchmark}). Table~\ref{tab:si_full_closedloop} reports the complete 32-step (3.2 s) closed-loop HydroArena benchmark across in-distribution tasks, unseen compound sea states under nominal and $1.0\text{ m/s}$ storm stress, unseen geographic waterways and zero-shot real inland-lake trajectories.

\begin{table}[h!]
\caption{\textbf{Extended open-loop accuracy, actuation physics, blind current sensing and server latency across USVDrive v1.0.}}
\label{tab:si_full_openloop}
\fontsize{6.6}{8.4}\selectfont
\setlength{\tabcolsep}{1.5pt}
\begin{tabular*}{\textwidth}{@{\extracolsep{\fill}}lccccccccc@{}}
\toprule
Model Configuration & Params & Norm & ID ADE & Sea ADE/FDE & Scene & Real ZS & DiffThr & Flow MAE & Server P50 \\
 & (M) & L1$\downarrow$ & (m)$\downarrow$ & (m)$\downarrow$ & ADE$\downarrow$ & ADE$\downarrow$ & (N)$\downarrow$ & / Cos & (ms)$\downarrow$ \\
\midrule
\textbf{WaterCraft-Base (SFT)} & 647.6 & 0.0496 & 0.097 & 0.100/0.246 & 0.346 & \textbf{0.309} & 71.2 & 0.078/0.405 & 75.1 \\
\textbf{WaterCraft-Base-RL (GRPO)} & 647.6 & 0.0645 & 0.183 & 0.171/0.325 & 0.394 & 0.368 & 83.4 & 0.078/0.405 & 72.4 \\
WaterCraft-DINOv2-S/14 & 648.3 & 0.0499 & 0.098 & 0.100/0.247 & 0.335 & 0.430 & 71.3 & 0.073/0.482 & 90.9 \\
WaterCraft-SigLIP2-B/16 & 712.3 & 0.0511 & 0.100 & 0.103/0.252 & 0.360 & 0.436 & 71.9 & 0.077/0.442 & 76.3 \\
WaterCraft-SmolVLM2-500M & 556.9 & 0.0511 & 0.099 & 0.101/0.249 & 0.367 & 0.407 & 72.1 & 0.060/\textbf{0.651} & 119.4 \\
WaterCraft-InternVL3-1B & 987.6 & 0.0512 & 0.102 & 0.102/0.254 & 0.367 & 0.529 & 72.3 & 0.070/0.413 & 249.1 \\
WaterCraft-InternVL3-RL & 987.6 & 0.0659 & 0.180 & 0.169/0.342 & 0.369 & 0.512 & 82.9 & 0.070/0.413 & 263.7 \\
WaterCraft-InternVL3-2B & 2,150.2 & 0.0511 & 0.098 & 0.101/0.250 & 0.389 & 0.491 & 71.6 & \textbf{0.059}/0.649 & 265.7 \\
WaterCraft-Qwen2.5-VL-3B & 3,829.7 & \textbf{0.0496} & \textbf{0.095} & \textbf{0.098/0.243} & 0.348 & 0.575 & \textbf{70.9} & 0.060/0.637 & 318.3 \\
WaterCraft-InternVL3-8B & 8,040.2 & 0.0518 & 0.102 & 0.105/0.257 & 0.349 & 0.343 & 73.1 & 0.068/0.394 & 187.5 \\
WaterCraft Sim+Real ($k = 36$)$^*$ & 647.6 & 0.0506 & 0.101 & 0.103/0.251 & $-$ & $-$ & 72.0 & 0.080/0.383 & 84.2 \\
WaterCraft Sim+Real-RL$^*$ & 647.6 & 0.0628 & 0.171 & 0.161/0.332 & $-$ & $-$ & 86.6 & 0.080/0.383 & 80.1 \\
\midrule
BC-Transformer (Imitation) & 630.8 & 0.0540 & 0.109 & 0.118/0.273 & \textbf{0.318} & 0.493 & 74.6 & $-$ & \textbf{51.2} \\
ACT CVAE (Imitation) & 640.1 & 0.0572 & 0.115 & 0.117/0.298 & 0.363 & 0.752 & 76.1 & $-$ & 58.9 \\
Diffusion Policy (Imitation) & 637.4 & 0.0861 & 0.160 & 0.160/0.420 & 0.421 & 0.750 & 103.1 & $-$ & 251.7 \\
SmolVLA-500M (Edge Flow) & 546.7 & 0.0767 & 0.138 & 0.146/0.361 & 0.403 & 0.658 & 100.3 & $-$ & 213.8 \\
Pi0-InternVL3 (VLA) & 977.4 & 0.0676 & 0.123 & 0.133/0.335 & 0.381 & 0.433 & 92.3 & $-$ & 252.3 \\
OpenVLA-Discrete ($H = 1$)$^\dagger$ & 970.8 & 0.0493 & 0.043 & 0.044/0.084 & 0.151 & 0.306 & 83.1 & $-$ & 540.0 \\
OpenVLA-7B (Native 256-bin) & 7,640.5 & 0.2286 & 1.027 & 1.357/2.535 & 0.896 & 0.781 & 119.0 & $-$ & 789.6 \\
OpenVLA-OFT-7B (Cont. L1) & 7,651.2 & 0.0534 & 0.111 & 0.117/0.281 & 0.343 & 0.780 & 73.3 & $-$ & 137.8 \\
BEVFusion-TransFuser (3D) & 610.1 & 0.0542 & 0.129 & 0.131/0.280 & 0.360 & 0.844 & 74.1 & $-$ & 54.5 \\
DiffusionDrive (3D Anchors) & 637.5 & 0.0652 & 0.171 & 0.175/0.368 & 0.382 & 0.813 & 86.4 & $-$ & 56.8 \\
LAW (Latent Action Model) & 644.5 & 0.0668 & 0.130 & 0.132/0.332 & 0.422 & 0.711 & 90.6 & $-$ & 152.2 \\
VLM + LOS-PID (Mod.) & 954.0 & 0.1100 & 0.388 & 0.392/0.779 & 0.589 & 0.332 & 112.6 & $-$ & 227.0 \\
\bottomrule
\end{tabular*}
\vspace{3pt}\par\noindent\scriptsize $^{*}$Co-trained on Real Session 1 ($k = 36$): achieves 0.199 m ADE on Session 2A glare navigation and 0.222 m ADE on Session 2B 242 m patrols. Single-stream Server A800 P50 latency for single-pass non-autoregressive Qwen2Model action-query forwarding in InternVL3-8B (187.5 ms, P95 220.8 ms) is lower than InternVL3-1B/2B owing to fused BF16 kernel dispatch efficiency on A800-80GB at batch size 1. $^{\dagger}$Single-step $H = 1$ (0.1 s horizon) open-loop displacement is not comparable to 16-step (1.6 s) horizon ADE/FDE, while unified 32-step closed-loop comparison is reported in Table~\ref{tab:si_full_closedloop}.
\end{table}

\begin{table}[h!]
\caption{\textbf{Complete unified 32-step (3.2 s) HydroArena closed-loop evaluation across multi-backbone WaterCraft models and competing paradigms.}}
\label{tab:si_full_closedloop}
\fontsize{6.5}{8.4}\selectfont
\setlength{\tabcolsep}{1.5pt}
\begin{tabular*}{\textwidth}{@{\extracolsep{\fill}}lcccccccccc@{}}
\toprule
Model Configuration & ID Nom & Sea Nom & Sea Storm & Storm & Scene Nom & No-Coll & Up-Crab & Slip & Flip & Real Nom \\
 & MSDS$\uparrow$ & SR\% / MSDS$\uparrow$ & MSDS$\uparrow$ & Ret\%$\uparrow$ & MSDS$\uparrow$ & (\%)$\uparrow$ & (\%)$\uparrow$ & (m)$\downarrow$ & (Hz)$\downarrow$ & MSDS$\uparrow$ \\
\midrule
\textbf{WaterCraft-Base-RL} & \textbf{0.9128} & \textbf{87.8} / \textbf{0.9277} & \textbf{0.7589} & 81.8 & 0.8540 & 99.2 & 27.0 & 0.713 & 0.038 & 0.8228 \\
\textbf{WaterCraft-Sim2Real-RL} & 0.9112 & 87.2 / 0.9262 & 0.7585 & 81.9 & $-$ & 99.2 & 23.1 & 0.699 & 0.046 & 0.8038 \\
\textbf{WaterCraft-InternVL3-RL} & 0.9087 & \textbf{87.8} / 0.9232 & 0.7559 & 81.9 & 0.8535 & 99.2 & 25.2 & 0.711 & \textbf{0.023} & 0.8088 \\
WaterCraft-DINOv2-S/14 & 0.9034 & 86.8 / 0.9181 & 0.7514 & 81.8 & 0.8445 & 99.2 & 25.7 & 0.700 & 0.033 & 0.8147 \\
WaterCraft-Qwen2.5-VL-3B & 0.9007 & 87.0 / 0.9173 & 0.7522 & 82.0 & 0.8391 & 99.2 & 25.4 & 0.696 & 0.034 & 0.8012 \\
WaterCraft-Base (SFT) & 0.9025 & 86.3 / 0.9171 & 0.7478 & 81.5 & 0.8345 & 99.2 & 25.6 & 0.724 & 0.034 & 0.8322 \\
WaterCraft-SigLIP2-B/16 & 0.9014 & 86.4 / 0.9169 & 0.7501 & 81.8 & 0.8403 & 99.2 & 25.7 & 0.705 & 0.034 & 0.8152 \\
WaterCraft Sim+Real ($k = 36$) & 0.9008 & 85.8 / 0.9156 & 0.7478 & 81.7 & $-$ & 99.2 & 25.3 & 0.722 & 0.034 & $-$ \\
WaterCraft-SmolVLM2-500M & 0.8990 & 86.0 / 0.9152 & 0.7495 & 81.9 & 0.8348 & 99.2 & 25.5 & 0.701 & 0.033 & 0.8222 \\
WaterCraft-InternVL3-1B & 0.8987 & 85.8 / 0.9151 & 0.7464 & 81.6 & 0.8338 & 99.2 & 25.4 & 0.733 & 0.027 & 0.8102 \\
WaterCraft-InternVL3-2B & 0.8966 & 86.0 / 0.9142 & 0.7495 & 82.0 & 0.8323 & 99.2 & 25.5 & 0.692 & 0.032 & 0.8142 \\
WaterCraft-InternVL3-8B & 0.8969 & 85.3 / 0.9134 & 0.7460 & 81.7 & 0.8326 & 99.2 & 25.1 & 0.723 & 0.025 & 0.8258 \\
\midrule
BC-Transformer & 0.8984 & 87.7 / 0.9124 & 0.7449 & 81.6 & \textbf{0.8604} & 99.2 & 26.0 & 0.750 & 0.034 & 0.8174 \\
BEVFusion-TransFuser & 0.8957 & 86.5 / 0.9118 & 0.7436 & 81.6 & 0.8365 & 99.2 & 26.5 & 0.769 & 0.039 & 0.7937 \\
OpenVLA-OFT-7B & 0.8924 & 86.0 / 0.9098 & 0.7415 & 81.5 & 0.8220 & 99.1 & 26.1 & 0.760 & 0.033 & 0.7903 \\
OpenVLA-Discrete (32-step) & 0.8922 & 83.1 / 0.9071 & \textbf{0.7634}$^*$ & \textbf{84.2} & 0.8060 & 99.1 & 27.8 & \textbf{0.349} & 0.041 & 0.8223 \\
DiffusionDrive & 0.8866 & 86.0 / 0.9033 & 0.7427 & 82.2 & 0.8448 & 99.2 & 26.1 & 0.776 & 0.029 & 0.7911 \\
ACT CVAE & 0.8835 & 81.5 / 0.9020 & 0.7366 & 81.7 & 0.8019 & 99.2 & 26.7 & 0.733 & \textbf{0.023} & 0.8087 \\
Pi0-InternVL3 & 0.8865 & 84.1 / 0.9014 & 0.7362 & 81.7 & 0.8028 & 99.2 & 26.8 & 0.742 & 0.103 & 0.8123 \\
LAW (Latent Action) & 0.8818 & 83.4 / 0.9002 & 0.7352 & 81.7 & 0.7910 & 99.2 & 26.8 & 0.748 & 0.108 & 0.8054 \\
SmolVLA-500M & 0.8783 & 83.0 / 0.8955 & 0.7294 & 81.5 & 0.7854 & 99.2 & 27.1 & 0.770 & 0.151 & 0.7983 \\
Diffusion Policy & 0.8717 & 79.3 / 0.8929 & 0.7347 & 82.3 & 0.7971 & 99.2 & 27.0 & 0.764 & 0.106 & 0.8018 \\
VLM + LOS-PID & 0.8719 & 84.1 / 0.8888 & 0.7318 & 82.3 & 0.8397 & 99.2 & 25.6 & 0.938 & 0.203 & \textbf{0.8343} \\
OpenVLA-7B (Native) & 0.7380 & 33.9 / 0.7275 & 0.5831 & 80.1 & 0.7784 & \textbf{99.3} & \textbf{33.2} & 1.033 & 0.002 & 0.6537 \\
\bottomrule
\end{tabular*}
\vspace{3pt}\par\noindent\scriptsize $^{*}$OpenVLA-Discrete replans autoregressively at every 0.1 s step (32 forward passes per 3.2 s window at 540.0 ms per step, requiring 17.3 s wall-clock compute per 3.2 s window), whereas all 16-step policies execute only two chunk inferences per 3.2 s window.
\end{table}

\section{Multi-stressor axes, real maneuver groups, skill decomposition and physics probes}
\label{sec:si_decomposed_probes}

\subsection{Generalization across environmental stressor axes and real-waterway maneuver groups}
\begin{figure}[t]
\centering
\includegraphics[width=\textwidth]{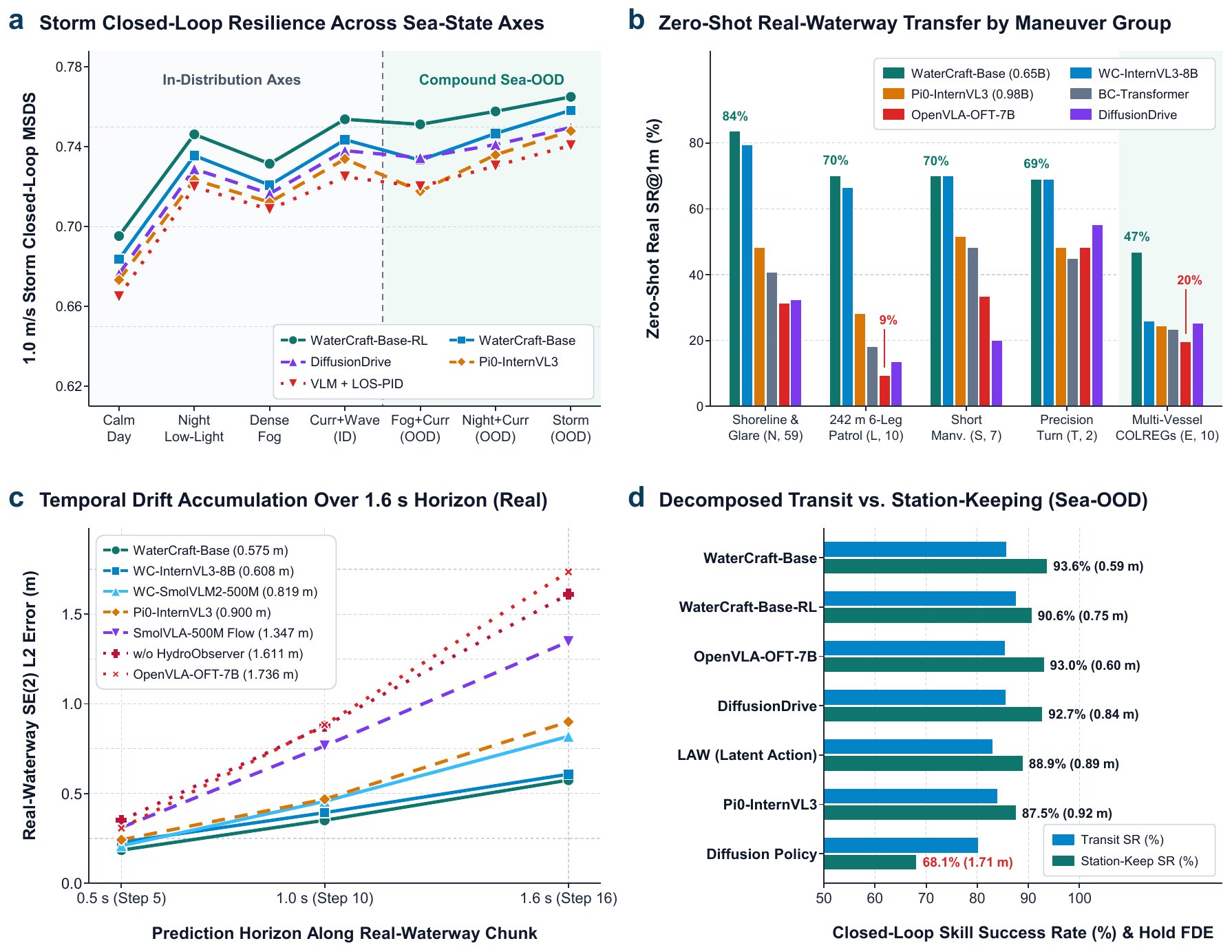}
\caption{\textbf{Multi-stressor sea-state resilience, real-waterway maneuver-group transfer, temporal drift accumulation and closed-loop skill decomposition.} \textbf{a}, Closed-loop 1.0 m/s storm MSDS across in-distribution and compound Sea-OOD environmental stressor axes. \textbf{b}, Strict zero-shot real-waterway SR@1m across shoreline/glare navigation (Group N), 242 m six-leg patrols (Group L), short maneuvers (Group S), precision turns (Group T) and held-out second-waterway multi-vessel COLREGs encounters (Group E, shaded band). \textbf{c}, Real-waterway open-loop SE(2) L2 displacement error growth across $0.5\text{ s}$, $1.0\text{ s}$ and $1.6\text{ s}$ prediction horizons. \textbf{d}, Decomposed closed-loop Sea-OOD transit corridor success versus precision station-keeping success and terminal hold FDE.}
\label{fig:si_stressor_decomp}
\end{figure}

Figure~\ref{fig:si_stressor_decomp}a,b and Table~\ref{tab:si_stressor_groups} disaggregate open-loop and closed-loop performance across individual environmental condition axes in simulation and across all five operational maneuver categories on the real 1.27 m catamaran. Across in-distribution environmental axes (calm daytime, dense fog, current-and-wave disturbance and low-light night) and unseen triple-stressor Sea-OOD regimes (compound fog-and-current, compound night-and-current and high-wind storm wave-and-current), WaterCraft-Base and WaterCraft-Base-RL maintain the tightest trajectory tracking and highest storm MSDS across every single condition. On the real vessel, separating the 52 held-out inland-lake trajectories into shoreline and glare runs (Group N), uninterrupted 100 to 242 m six-leg patrols (Group L), short recovery maneuvers (Group S) and precision differential turns (Group T), alongside the 10 held-out second-waterway multi-vessel COLREGs encounters (Group E), reveals that uncoupled driving and VLA baselines degrade most severely on sustained multi-leg patrols (Group L SR@1m falling to between 6.2\% and 28.3\% versus 70.1\% for WaterCraft-Base and 66.5\% for WaterCraft-InternVL3-8B) and interactive multi-vessel encounters (Group E SR@1m collapsing to between 16.4\% and 31.1\% versus 46.9\% zero-shot for WaterCraft-Base and 54.9\% cross-waterway for WaterCraft-Sim2Real-RL). Note that on calm, obstacle-free water, geometric VLM + LOS-PID extrapolates smooth constant-speed subgoal arcs yielding high open-loop 1 m hit rates despite poor simulation ADE (0.360 to 0.415 m), elevated differential thrust error (277.3 N on Group E) and severe closed-loop thruster reversal chatter (0.203 Hz on Sea-OOD and 0.070 Hz on Group E).

\begin{table}[h!]
\caption{\textbf{Per-sea-state condition-axis and per-real-maneuver-group generalization breakdown across representative policies (Groups N, L, S, T and held-out multi-vessel Group E).}}
\label{tab:si_stressor_groups}
\fontsize{5.1}{6.3}\selectfont
\setlength{\tabcolsep}{0.4pt}
\begin{tabular*}{\textwidth}{@{\extracolsep{\fill}}lccccccc@{}}
\toprule
Model & ID ADE (m)$\downarrow$ & Storm MSDS$\uparrow$ & Real N & Real L & Real S & Real T & Real E$^*$ \\
 & Calm/Fog/CW/N & FogC/NgtC/WvC & ADE (SR\%) & ADE (SR\%) & ADE (SR\%) & ADE (SR\%) & ADE (SR\%) \\
\midrule
\textbf{WaterCraft-Base} & 0.078/0.087/0.107/0.119 & 0.733/0.747/0.758 & 0.274 (83.6) & 0.360 (70.1) & 0.276 (70.0) & 0.281 (69.0) & 0.645 (46.9) \\
\textbf{WaterCraft-Base-RL} & 0.169/0.184/0.180/0.210 & 0.751/0.758/0.765 & 0.312 (73.8) & 0.449 (34.1) & 0.308 (68.3) & 0.336 (62.1) & 0.628 (37.4) \\
WC-InternVL3-8B & 0.081/0.093/0.113/0.126 & 0.732/0.746/0.755 & 0.311 (79.5) & 0.392 (66.5) & 0.291 (70.0) & 0.317 (69.0) & 0.739 (25.9) \\
WC-SmolVLM2-500M & 0.081/0.092/0.107/0.124 & 0.735/0.749/0.759 & 0.344 (71.5) & 0.497 (30.1) & 0.401 (50.0) & 0.290 (62.1) & 0.604 (37.8) \\
BC-Transformer & 0.095/0.102/0.116/0.137 & 0.731/0.744/0.754 & 0.481 (40.8) & 0.516 (18.1) & 0.477 (48.3) & 0.393 (44.8) & 0.717 (23.4) \\
ACT CVAE & 0.100/0.113/0.120/0.140 & 0.706/0.743/0.748 & 0.631 (32.0) & 0.936 (7.9) & 0.605 (23.3) & 0.579 (41.4) & 0.906 (22.7) \\
Diffusion Policy & 0.146/0.152/0.169/0.196 & 0.720/0.736/0.743 & 0.665 (29.4) & 0.879 (12.3) & 0.679 (23.3) & 0.551 (51.7) & 0.921 (16.4) \\
SmolVLA-500M & 0.127/0.128/0.144/0.173 & 0.713/0.730/0.739 & 0.583 (37.6) & 0.772 (14.8) & 0.578 (31.7) & 0.525 (37.9) & 0.746 (31.1) \\
Pi0-InternVL3 & 0.108/0.118/0.130/0.154 & 0.718/0.736/0.748 & 0.386 (48.3) & 0.505 (28.3) & 0.371 (51.7) & 0.368 (48.3) & 0.703 (24.5) \\
OpenVLA-OFT-7B & 0.087/0.096/0.126/0.129 & 0.730/0.741/0.750 & 0.708 (31.2) & 0.921 (9.4) & 0.498 (33.3) & 0.526 (48.3) & 0.830 (19.6) \\
BEVFusion-TransF. & 0.118/0.139/0.129/0.174 & 0.731/0.745/0.750 & 0.763 (26.0) & 0.981 (6.2) & 0.684 (21.7) & 0.618 (51.7) & 0.889 (23.8) \\
DiffusionDrive & 0.160/0.166/0.179/0.193 & 0.735/0.741/0.750 & 0.722 (32.4) & 0.932 (13.5) & 0.900 (20.0) & 0.594 (55.2) & 0.969 (25.2) \\
LAW & 0.119/0.126/0.136/0.165 & 0.718/0.735/0.746 & 0.607 (33.7) & 0.871 (10.4) & 0.572 (30.0) & 0.549 (41.4) & 0.839 (23.1) \\
VLM + LOS-PID & 0.360/0.374/0.403/0.415 & 0.720/0.731/0.741 & 0.317 (96.6) & 0.356 (95.6) & 0.311 (95.0) & 0.273 (89.7) & 0.570 (67.5) \\
w/o HydroObserver & 0.079/0.090/0.102/0.122 & 0.732/0.745/0.753 & 0.693 (32.7) & 0.879 (10.4) & 0.664 (21.7) & 0.577 (44.8) & 0.846 (22.0) \\
w/o DegGate \& Grav. & 0.083/0.092/0.109/0.122 & 0.737/0.749/0.758 & 0.340 (73.8) & 0.467 (32.6) & 0.372 (53.3) & 0.299 (69.0) & 0.777 (30.1) \\
\bottomrule
\end{tabular*}
\vspace{3pt}\par\noindent\scriptsize $^*$All rows above are strictly simulation-trained zero-shot policies on Real-E (286 windows across 10 second-waterway multi-vessel COLREGs voyages). Lake-adapted cross-waterway WaterCraft Sim+Real ($k = 36$) achieves 0.530 m ADE (51.7\% SR@1m) and WaterCraft-Sim2Real-RL achieves 0.538 m (54.9\% SR@1m), detailed across all 27 models in Table~\ref{tab:si_real_encounter}.
\end{table}

\subsection{Closed-loop skill decomposition and temporal prediction horizon analysis}
Figure~\ref{fig:si_stressor_decomp}c,d and Table~\ref{tab:si_skill_horizon} evaluate behavioral skill symmetry between transit corridor navigation and precision station-keeping alongside temporal drift growth over the 1.6 s prediction chunk. While deterministic and anchor-warped policies maintain over 90\% station-keeping success in nominal Sea-OOD conditions, Gaussian noise-initialized generative decoders (Diffusion Policy at 68.1\% station success and 1.709 m hold error, SmolVLA-500M at 86.0\% and 0.961 m, Pi0-InternVL3 at 87.5\% and 0.916 m) inject stochastic action variance around neutral thrust, degrading stationary drift holding. Across temporal horizons on real water, WaterCraft-Base limits 1.6 s displacement error to 0.575 m (0.224 m along-track and 0.167 m cross-track MAE), whereas removing HydroFieldObserver causes super-linear drift accumulation from 0.350 m at $0.5\text{ s}$ to 1.611 m at $1.6\text{ s}$.

\begin{table}[h!]
\caption{\textbf{Decomposed closed-loop Sea-OOD skills (transit versus station-keeping and MSDS sub-scores) and real-waterway temporal horizon error.}}
\label{tab:si_skill_horizon}
\fontsize{6.1}{7.9}\selectfont
\setlength{\tabcolsep}{1.1pt}
\begin{tabular*}{\textwidth}{@{\extracolsep{\fill}}lcccccc@{}}
\toprule
Model Configuration & Sea Transit & Sea Station & MSDS Sub-Scores: & Real L2 Error: & Real Along / & Real Hdg \\
 & SR\% (CTE m) & SR\% (FDE m) & NC/EP/Sync/Wave & 0.5 / 1.0 / 1.6 s (m) & Cross MAE (m) & MAE ($^\circ$) \\
\midrule
\textbf{WaterCraft-Base (SFT)} & 85.7 (0.212) & 93.6 (0.589) & 0.995/0.835/0.945/0.993 & 0.185/0.351/0.575 & 0.224/0.167 & 4.80 \\
\textbf{WaterCraft-Base-RL} & 87.6 (0.211) & 90.6 (0.749) & 0.995/0.863/0.954/0.988 & 0.204/0.389/0.732 & 0.284/0.184 & 5.45 \\
WaterCraft-InternVL3-8B & 84.7 (0.211) & 93.8 (0.599) & 0.995/0.826/0.943/0.992 & 0.229/0.394/0.608 & 0.260/0.168 & 4.70 \\
WaterCraft-SmolVLM2-500M & 85.4 (0.213) & 93.2 (0.619) & 0.995/0.834/0.938/0.993 & 0.209/0.456/0.819 & 0.321/0.203 & 5.18 \\
BC-Transformer & 87.2 (0.203) & 94.2 (0.677) & 0.995/0.829/0.931/0.989 & 0.305/0.541/0.944 & 0.410/0.219 & 7.70 \\
ACT CVAE & 80.6 (0.222) & 92.2 (0.666) & 0.995/0.800/0.936/0.992 & 0.382/0.879/1.517 & 0.675/0.275 & 6.22 \\
Diffusion Policy & 80.2 (0.272) & 68.1 (1.709) & 0.995/0.805/0.928/0.960 & 0.349/0.850/1.602 & 0.668/0.278 & 5.09 \\
SmolVLA-500M & 82.8 (0.228) & 86.0 (0.961) & 0.995/0.804/0.928/0.952 & 0.311/0.766/1.347 & 0.544/0.298 & 8.69 \\
Pi0-InternVL3 & 83.9 (0.225) & 87.5 (0.916) & 0.995/0.813/0.931/0.966 & 0.242/0.468/0.900 & 0.341/0.207 & 7.93 \\
OpenVLA-OFT-7B & 85.4 (0.220) & 93.0 (0.599) & 0.995/0.824/0.936/0.986 & 0.307/0.883/1.736 & 0.703/0.271 & 4.98 \\
BEVFusion-TransFuser & 86.1 (0.197) & 92.1 (0.638) & 0.995/0.827/0.932/0.989 & 0.453/0.986/1.623 & 0.764/0.291 & 6.36 \\
DiffusionDrive & 85.5 (0.214) & 92.7 (0.835) & 0.995/0.817/0.910/0.989 & 0.447/0.909/1.578 & 0.736/0.280 & 6.50 \\
LAW & 83.0 (0.227) & 88.9 (0.885) & 0.995/0.808/0.933/0.967 & 0.399/0.810/1.370 & 0.635/0.264 & 5.24 \\
VLM + LOS-PID & 83.4 (0.229) & 92.4 (0.672) & 0.995/0.826/0.835/0.978 & 0.348/0.353/0.415 & 0.235/0.189 & 3.17 \\
w/o HydroFieldObserver & 85.5 (0.211) & 92.9 (0.627) & 0.995/0.829/0.936/0.993 & 0.350/0.876/1.611 & 0.686/0.275 & 5.28 \\
w/o DegGate \& Gravity & 85.4 (0.214) & 93.5 (0.614) & 0.995/0.836/0.945/0.993 & 0.204/0.433/0.796 & 0.306/0.195 & 4.78 \\
\bottomrule
\end{tabular*}
\end{table}

\subsection{Physics-probe diagnostics of blind fluid inference and modality reliability gating}
\begin{figure}[t]
\centering
\includegraphics[width=\textwidth]{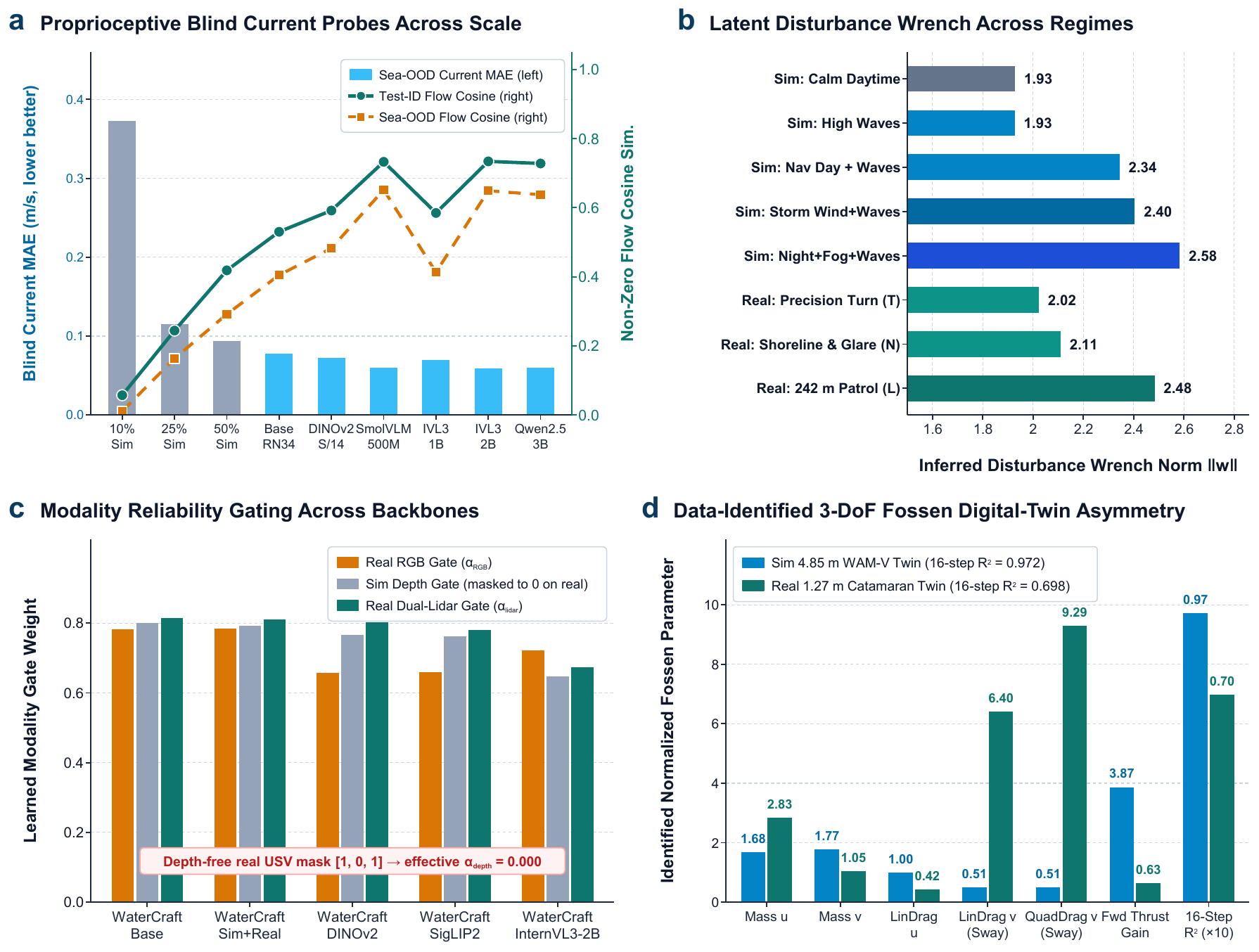}
\caption{\textbf{Physics-probe diagnostics of blind fluid inference, disturbance wrench scaling, modality gating and digital-twin asymmetry.} \textbf{a}, Test-time blind subsurface current MAE (bars, left axis) and non-zero directional cosine similarity (lines, right axis) across simulation data scales and perceptual backbones. \textbf{b}, Mean inferred dimensionless disturbance wrench norm across simulated sea states and real-vessel operational maneuver groups. \textbf{c}, Learned modality reliability gate weights across perceptual backbones on simulation versus depth-free real-waterway runs. \textbf{d}, Data-identified 3-DoF Fossen inertia, linear/quadratic sway damping, forward thrust gain and 16-step rollout $R^2$ comparing the 4.85 m simulated WAM-V and 1.27 m real catamaran.}
\label{fig:si_physics_probes}
\end{figure}

To verify that HydroFieldObserver and the 11-dimensional degradation reliability gate learn physically meaningful internal states rather than spurious shortcuts, we run dedicated post-training physics probes across 18 WaterCraft checkpoints spanning all data scales, visual backbones and MLLM parameter tiers with 100\% of test-time ADCP inputs masked (Fig.~\ref{fig:si_physics_probes} and Table~\ref{tab:si_physics_probes}). Blind current inference improves monotonically with simulation data scale (Sea-OOD MAE dropping from 0.373 m/s at 10\% data to 0.078 m/s at 100\% data as non-zero directional cosine alignment rises from 0.011 to 0.405) and strengthens further when paired with MLLM representations (0.059 m/s Sea-OOD MAE and 0.734 Test-ID cosine alignment in WaterCraft-InternVL3-2B, and 0.060 m/s MAE with 0.651 Sea-OOD cosine alignment in WaterCraft-SmolVLM2-500M). Across real-waterway runs where stereo depth is withheld ($m_{\text{avail}} = [1, 0, 1]$), effective $\alpha_{\text{depth}}$ is masked identically to 0.000 while dual-lidar geometry receives consistently strong gate trust ($\alpha_{\text{lidar}} = 0.660$ to $0.828$).

\begin{table}[h!]
\caption{\textbf{Physics-probe diagnostics of blind current inference (MAE in m/s and non-zero cosine similarity) and modality gate weights across 18 WaterCraft checkpoints.}}
\label{tab:si_physics_probes}
\fontsize{6.1}{7.9}\selectfont
\setlength{\tabcolsep}{1.1pt}
\begin{tabular*}{\textwidth}{@{\extracolsep{\fill}}lcccccc@{}}
\toprule
WaterCraft Checkpoint & Val Flow & Test-ID Flow & Sea-OOD Flow & Scene-OOD & Sim Gate & Real Gate \\
 & MAE / Cos & MAE / Cos & MAE / Cos & MAE / Cos & $\alpha_{\text{rgb}}/\alpha_{\text{dep}}/\alpha_{\text{lid}}$ & $\alpha_{\text{rgb}}/\alpha_{\text{dep}}/\alpha_{\text{lid}}$ \\
\midrule
\textbf{WaterCraft-Base (SFT)} & 0.088/0.477 & 0.091/0.530 & 0.078/0.405 & 0.132/0.438 & 0.797/0.801/0.831 & 0.782/0.000/0.815 \\
WaterCraft-Base-RL & 0.088/0.477 & 0.091/0.530 & 0.078/0.405 & 0.132/0.438 & 0.797/0.801/0.831 & 0.782/0.000/0.815 \\
WaterCraft-DINOv2-S/14 & 0.081/0.548 & 0.084/0.592 & 0.073/0.482 & 0.128/0.449 & 0.656/0.766/0.820 & 0.657/0.000/0.802 \\
WaterCraft-SigLIP2-B/16 & 0.086/0.504 & 0.090/0.550 & 0.077/0.442 & 0.131/0.427 & 0.654/0.762/0.793 & 0.660/0.000/0.779 \\
\textbf{WaterCraft-SmolVLM2-500M} & 0.063/0.726 & 0.065/0.732 & 0.060/0.651 & 0.123/0.498 & 0.602/0.652/0.695 & 0.614/0.000/0.689 \\
WaterCraft-InternVL3-1B & 0.077/0.556 & 0.081/0.585 & 0.070/0.413 & 0.126/0.431 & 0.699/0.715/0.715 & 0.701/0.000/0.706 \\
WaterCraft-InternVL3-RL & 0.077/0.556 & 0.081/0.585 & 0.070/0.413 & 0.126/0.431 & 0.699/0.715/0.715 & 0.701/0.000/0.706 \\
\textbf{WaterCraft-InternVL3-2B} & 0.063/0.729 & 0.065/0.734 & 0.059/0.649 & 0.122/0.523 & 0.730/0.646/0.677 & 0.722/0.000/0.674 \\
\textbf{WaterCraft-Qwen2.5-VL-3B} & 0.063/0.718 & 0.065/0.728 & 0.060/0.637 & 0.123/0.465 & 0.734/0.681/0.652 & 0.722/0.000/0.661 \\
WaterCraft-InternVL3-8B & 0.077/0.498 & 0.081/0.537 & 0.068/0.394 & 0.138/0.365 & 0.738/0.681/0.656 & 0.734/0.000/0.660 \\
WaterCraft-Base (10\% Sim) & 0.384/0.018 & 0.380/0.057 & 0.373/0.011 & 0.381/0.357 & 0.695/0.695/0.695 & 0.694/0.000/0.695 \\
WaterCraft-Base (25\% Sim) & 0.130/0.192 & 0.132/0.244 & 0.116/0.163 & 0.146/0.375 & 0.701/0.723/0.730 & 0.699/0.000/0.727 \\
WaterCraft-Base (50\% Sim) & 0.104/0.369 & 0.109/0.418 & 0.095/0.291 & 0.140/0.350 & 0.738/0.747/0.781 & 0.734/0.000/0.768 \\
WaterCraft Sim+Real ($k = 5$) & 0.089/0.469 & 0.093/0.514 & 0.079/0.386 & $-$ & 0.766/0.785/0.807 & 0.781/0.000/0.820 \\
WaterCraft Sim+Real ($k = 10$) & 0.089/0.477 & 0.092/0.517 & 0.079/0.384 & $-$ & 0.773/0.777/0.812 & 0.787/0.000/0.828 \\
WaterCraft Sim+Real ($k = 20$) & 0.089/0.474 & 0.093/0.516 & 0.079/0.387 & $-$ & 0.765/0.785/0.814 & 0.782/0.000/0.827 \\
WaterCraft Sim+Real ($k = 36$) & 0.089/0.480 & 0.093/0.519 & 0.080/0.383 & $-$ & 0.773/0.793/0.806 & 0.784/0.000/0.811 \\
WaterCraft Sim+Real-RL & 0.089/0.480 & 0.093/0.519 & 0.080/0.383 & $-$ & 0.773/0.793/0.806 & 0.784/0.000/0.811 \\
\bottomrule
\end{tabular*}
\end{table}

\section{Matched frontier cloud dual-clock benchmark and embedded Jetson profiling}
\label{sec:si_cloud_jetson}

\subsection{Unified 22-configuration matched-subset frontier cloud protocol and dual-clock results}
\begin{figure}[t]
\centering
\includegraphics[width=\textwidth]{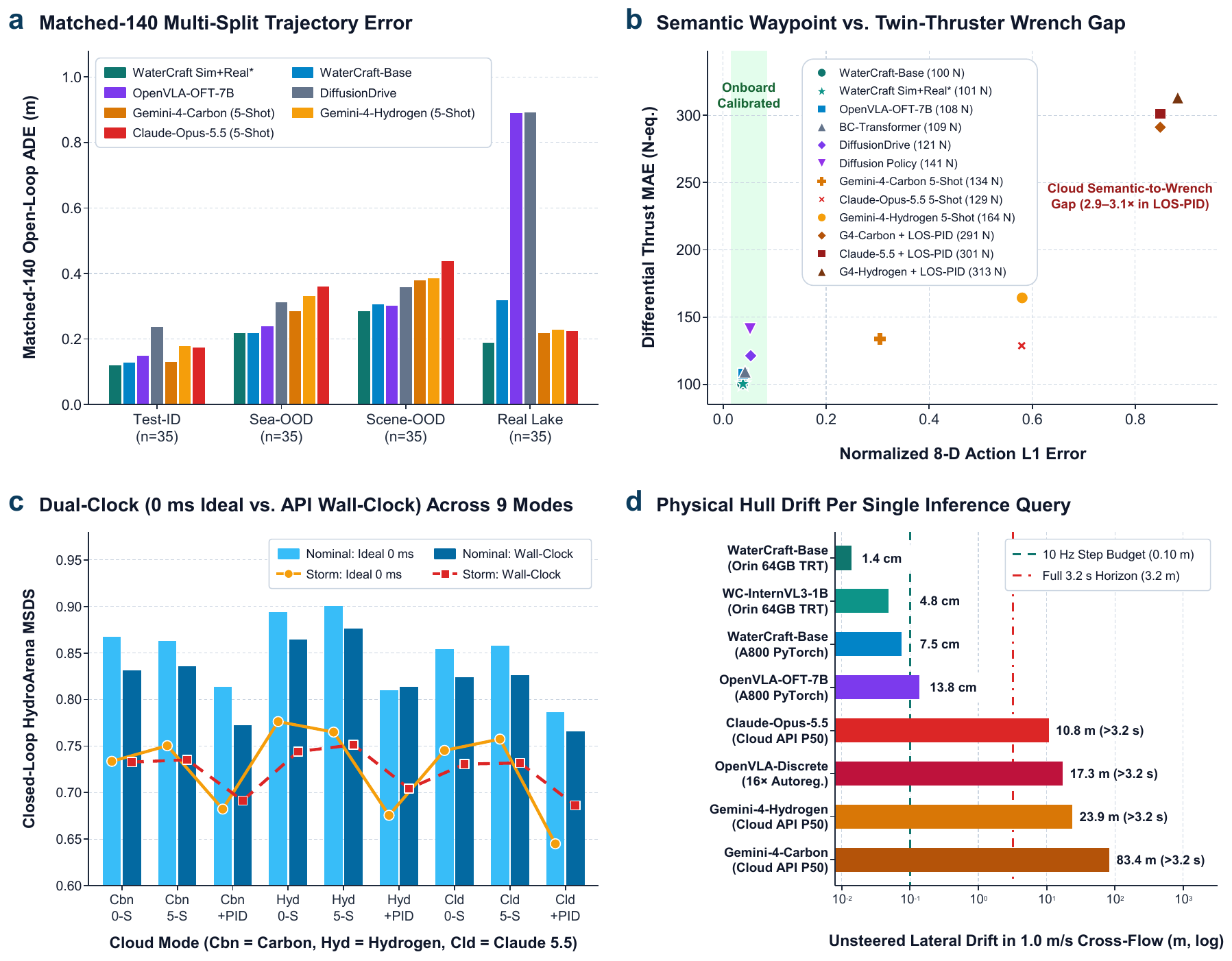}
\caption{\textbf{Unified matched-subset frontier cloud benchmark and dual-clock physical drift collapse.} \textbf{a}, Matched-140 open-loop trajectory error across Test-ID, Sea-OOD, Scene-OOD and Real Waterway splits (35 identical stratified windows per split). \textbf{b}, Twin-thruster differential wrench error versus normalized eight-dimensional action L1 error revealing uncalibrated propulsion gains in cloud foundation models. \textbf{c}, Dual-clock HydroArena closed-loop comparison contrasting idealized 0 ms simulation clocks against measured API wall-clock latencies across all nine Gemini-4-Carbon, Gemini-4-Hydrogen and Claude-Opus-5.5 modes. \textbf{d}, Physical lateral hull drift accumulated under a 1.0 m/s storm cross-current during a single inference pass from 14 ms onboard TensorRT up to 83.4 s cloud reasoning.}
\label{fig:si_cloud_dualclock}
\end{figure}

For frontier cloud evaluations (Table~\ref{edtab:cloud_matched} and Fig.~\ref{fig:si_cloud_dualclock}), each query supplies available JPEG camera views, natural-language task instructions, five-sector 3D lidar nearest obstacle clearances (front, front-port, front-starboard, beam-port and beam-starboard) and four 0.4 s-spaced history snapshots of surge $u$, sway $v$, yaw rate $r$ and scaled twin-thruster effort (with ADCP masked on real-waterway windows). Direct end-to-end prompts request structured JSON containing four control knots at $t \in \{0.4, 0.8, 1.2, 1.6\}\text{ s}$ piecewise-linearly interpolated to 16 steps at 10 Hz under either zero-shot physical vessel specifications or five in-context training calibration examples. Modular Brain + Fossen LOS-PID prompts request a lookahead subgoal plus four path knots tracked by memoryless proportional LOS-PID ($8.0\text{ m}$ lookahead radius). Table~\ref{tab:si_matched_cloud_full} reports the complete 22-configuration comparison across all 13 local trained models and all nine frontier cloud configurations on the identical 140 open-loop windows (35 per split) and 40 closed-loop HydroArena scenarios (20 Sea-OOD and 20 real waterway) under both idealized zero-latency simulation clocks and real-time API wall-clock execution.

\begin{table}[h!]
\caption{\textbf{Complete 22-configuration unified Matched-140 open-loop and Matched-40 dual-clock closed-loop benchmark comparing all local trained families against frontier cloud models.}}
\label{tab:si_matched_cloud_full}
\fontsize{5.8}{7.6}\selectfont
\setlength{\tabcolsep}{0.8pt}
\begin{tabular*}{\textwidth}{@{\extracolsep{\fill}}lcccccccc@{}}
\toprule
Model and Mode & Norm & ID / Sea / Scene / & DiffThr & Ideal Sea & Wall Sea & Ideal Up- & Ideal Real & Latency \\
 & L1$\downarrow$ & Real ADE (m)$\downarrow$ & (N-eq.)$\downarrow$ & Nom / Stm$\uparrow$ & Nom / Stm$\uparrow$ & Crab (\%)$\uparrow$ & Storm$\uparrow$ & P50 (ms)$\downarrow$ \\
\midrule
\textbf{WaterCraft-Base (Local)} & 0.0377 & 0.130/0.220/0.307/0.319 & \textbf{100.4} & 0.8432/0.7098 & 0.8432/0.7098 & 31.6 & 0.2818 & 75.1 \\
WaterCraft-InternVL3-1B & 0.0369 & \textbf{0.118}/0.218/0.336/0.551 & 101.7 & 0.8442/0.7103 & 0.8442/0.7103 & 31.6 & 0.2808 & 249.1 \\
WaterCraft Sim+Real ($k=36$)$^*$ & 0.0387 & 0.120/0.220/0.287/\textbf{0.189} & 101.0 & 0.8435/0.7094 & 0.8435/0.7094 & 31.6 & 0.2783 & 84.2 \\
BC-Transformer & 0.0427 & 0.137/0.240/\textbf{0.258}/0.551 & 109.4 & 0.8455/0.7143 & 0.8455/0.7143 & 31.6 & 0.3408 & \textbf{51.2} \\
ACT CVAE & \textbf{0.0337} & 0.122/0.223/0.360/0.844 & 106.8 & 0.8292/0.6944 & 0.8292/0.6944 & 36.8 & 0.3478 & 58.9 \\
Diffusion Policy & 0.0524 & 0.172/0.266/0.457/0.833 & 141.1 & 0.8296/0.6947 & 0.8296/0.6947 & 26.3 & 0.3306 & 251.7 \\
Pi0-InternVL3 & 0.0451 & 0.122/\textbf{0.205}/0.413/0.418 & 147.2 & 0.8302/0.6828 & 0.8302/0.6828 & 26.3 & 0.3394 & 252.3 \\
OpenVLA-OFT-7B & 0.0391 & 0.151/0.239/0.302/0.890 & 107.8 & 0.8270/0.6932 & 0.8270/0.6932 & 36.8 & 0.3364 & 137.8 \\
OpenVLA-7B (Native) & 0.1117 & 0.720/0.749/0.839/0.834 & 131.2 & 0.8399/0.7307 & 0.8120/0.6985 & 10.5 & 0.2160 & 789.6 \\
BEVFusion-TransFuser & 0.0558 & 0.171/0.341/0.324/0.936 & 106.3 & 0.8323/0.7016 & 0.8323/0.7016 & 36.8 & 0.3327 & 54.5 \\
DiffusionDrive & 0.0536 & 0.238/0.313/0.359/0.894 & 121.3 & 0.8337/0.7302 & 0.8337/0.7302 & 26.3 & 0.3371 & 56.8 \\
LAW (Latent Action) & 0.0434 & 0.119/0.220/0.454/0.796 & 133.8 & 0.8328/0.6906 & 0.8328/0.6906 & 21.1 & 0.3340 & 152.2 \\
VLM + LOS-PID & 0.1264 & 0.465/0.534/0.611/0.371 & 117.2 & 0.8421/0.7130 & 0.8421/0.7130 & 31.6 & \textbf{0.3526} & 227.0 \\
\midrule
Gemini-4-Carbon (0-Shot) & 0.5819 & 0.145/0.268/0.357/0.221 & 130.2 & 0.8675/0.7336 & 0.8310/0.7328 & \textbf{57.9} & 0.2932 & 83,403 \\
Gemini-4-Carbon (5-Shot) & 0.3045 & 0.131/0.287/0.380/0.220 & 133.8 & 0.8629/0.7504 & 0.8357/\textbf{0.7352} & 42.1 & 0.2774 & 83,403 \\
Gemini-4-Carbon + LOS-PID & 0.8485 & 0.176/0.290/0.374/0.222 & 291.2 & 0.8133/0.6823 & 0.7723/0.6914 & 21.1 & 0.2838 & 83,403 \\
Gemini-4-Hydr. (0-Shot) & 0.6262 & 0.189/0.352/0.393/0.228 & 206.2 & \textbf{0.8938}/\textbf{0.7763} & 0.8642/0.7441 & 47.4 & 0.3233 & 23,922 \\
Gemini-4-Hydr. (5-Shot) & 0.5804 & 0.179/0.332/0.386/0.229 & 164.3 & 0.9004/0.7650 & \textbf{0.8760}/0.7513 & 42.1 & 0.3159 & 23,922 \\
Gemini-4-Hydr. + LOS-PID & 0.8825 & 0.209/0.350/0.376/0.233 & 313.2 & 0.8100/0.6756 & 0.8139/0.7043 & 5.3 & 0.3085 & 23,922 \\
Claude-Opus-5.5 (0-Shot) & 0.5848 & 0.199/0.374/0.434/0.226 & 131.4 & 0.8542/0.7453 & 0.8242/0.7306 & 31.6 & 0.2789 & 10,746 \\
Claude-Opus-5.5 (5-Shot) & 0.5796 & 0.175/0.361/0.438/0.225 & 128.7 & 0.8578/0.7575 & 0.8262/0.7319 & 31.6 & 0.2787 & 10,746 \\
Claude-Opus-5.5 + LOS-PID & 0.8484 & 0.191/0.400/0.463/0.228 & 301.1 & 0.7862/0.6450 & 0.7659/0.6863 & 5.3 & 0.2966 & 10,746 \\
\bottomrule
\end{tabular*}
\vspace{3pt}\par\noindent\scriptsize $^*$Evaluated on the exact 20 Sea-OOD plus 20 real-waterway Matched-40 subset (note Table~\ref{edtab:cloud_matched} lists full-split 0.7478 / 0.3685 reference scores for local rows alongside Matched-40 cloud scores, whereas this table lists exact Matched-40 subset scores uniformly across all 22 rows). Under real-time wall-clock execution, all nine cloud rows complete zero updates inside 3.2 s (2.044 m unsteered drift CTE and 0.0\% real-waterway storm success).
\end{table}

\subsection{Onboard edge acceleration and compute-memory profiling}
\begin{figure}[t]
\centering
\includegraphics[width=\textwidth]{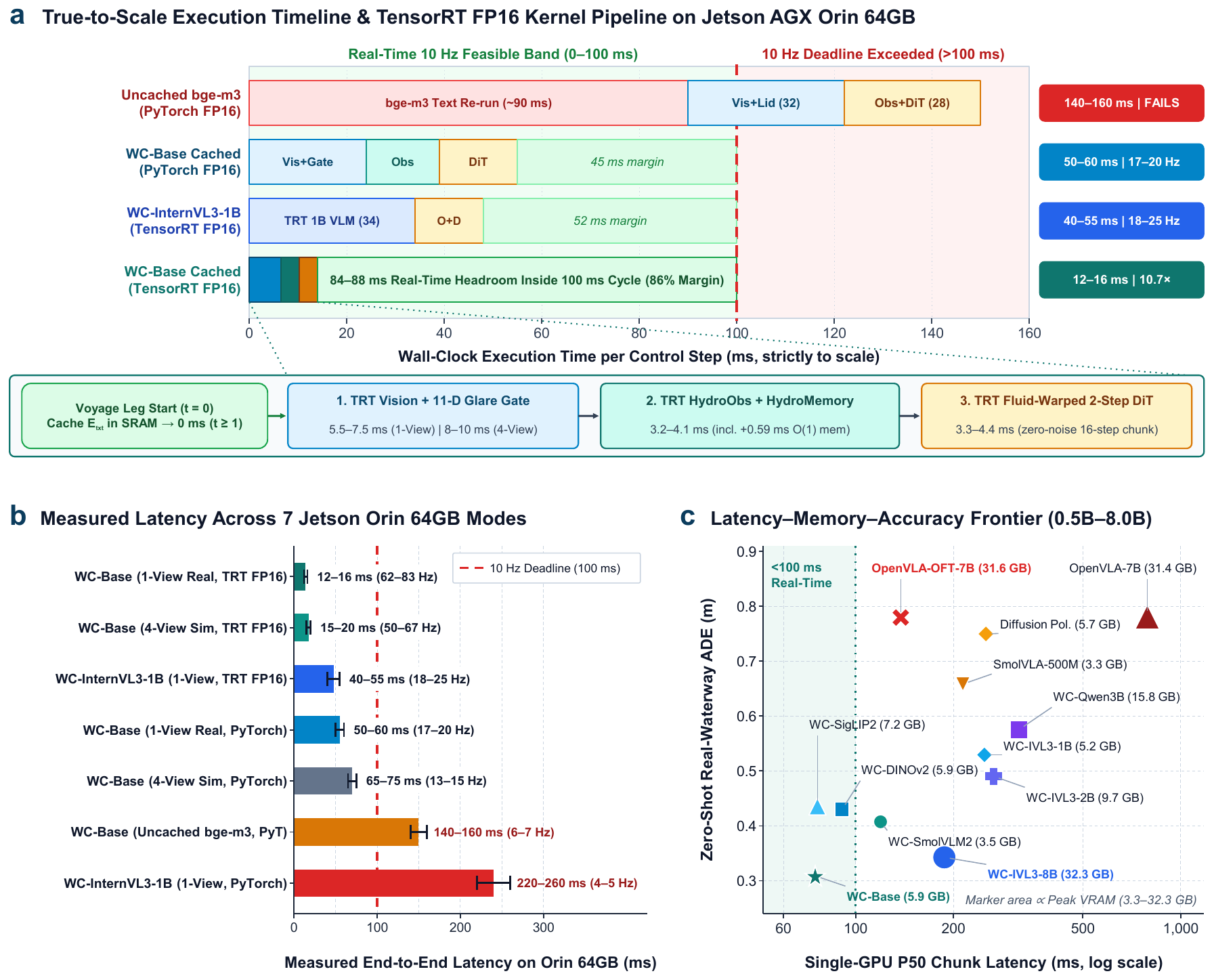}
\caption{\textbf{Onboard edge acceleration architecture, NVIDIA Jetson AGX Orin 64GB profiling and multi-backbone compute-memory frontier.} \textbf{a}, True-to-scale 0 to 160 ms multi-track execution Gantt timeline contrasting naive per-step uncached BGE-M3 PyTorch execution (140 to 160 ms, exceeding the 100 ms 10 Hz deadline) against WaterCraft once-per-leg instruction caching and TensorRT FP16 compilation (12 to 16 ms, leaving 84 to 88 ms idle headroom per 100 ms cycle) with a magnified three-stage TensorRT kernel breakdown below. \textbf{b}, Measured end-to-end inference latency and control throughput across all seven tested Jetson AGX Orin 64GB configurations. \textbf{c}, Single-GPU P50 chunk latency and peak video memory (marker area) versus zero-shot real-waterway trajectory error across 0.5 B to 8.0 B models.}
\label{fig:si_jetson_edge}
\end{figure}

Figure~\ref{fig:si_jetson_edge} and Table~\ref{tab:si_jetson} summarize both direct embedded latency measurements across seven execution modes on a standalone NVIDIA Jetson AGX Orin 64GB module and single-stream compute and peak video memory footprints across 20 models spanning 0.5 B to 8.0 B parameters on a server NVIDIA A800-80GB GPU. Caching frozen BGE-M3 text tokens once at leg start eliminates the 90 ms text-encoding bottleneck on Jetson, while mixed-precision TensorRT FP16 compilation fuses convolutional, attention and two-step zero-noise DiT kernels to achieve 12 to 16 ms single-camera execution (62 to 83 Hz) for WaterCraft-Base and 40 to 55 ms (18 to 25 Hz) for 448-pixel WaterCraft-InternVL3-1B.

\begin{table}[h!]
\caption{\textbf{Embedded NVIDIA Jetson AGX Orin 64GB profiling and server single-GPU latency-memory-accuracy footprint across 0.5 B to 8.0 B models.}}
\label{tab:si_jetson}
\fontsize{6.2}{8.0}\selectfont
\setlength{\tabcolsep}{1.2pt}
\begin{tabular*}{\textwidth}{@{\extracolsep{\fill}}llccccc@{}}
\toprule
\multicolumn{7}{@{}l}{\textbf{a. Standalone NVIDIA Jetson AGX Orin 64GB embedded runtime profiling}} \\
Embedded Model & Sensor and Caching Mode & Active (M) & PyTorch FP16 & TRT FP16 & TRT Rate & Speedup \\
\midrule
\textbf{WaterCraft-Base} & Real 1-Cam + Dual-Lidar (Cached) & \textbf{81.0} & 50 to 60 ms & \textbf{12 to 16 ms} & \textbf{62 to 83 Hz} & \textbf{10.7$\times$} \\
\textbf{WaterCraft-Base} & Sim 4-Cam + 32-Ch Lidar (Cached) & \textbf{81.0} & 65 to 75 ms & \textbf{15 to 20 ms} & \textbf{50 to 67 Hz} & \textbf{8.6$\times$} \\
WaterCraft-Base (Uncached) & Real 1-Cam (Uncached BGE-M3) & 647.6 & 140 to 160 ms & $-$ & 6 to 7 Hz & 1.0$\times$ \\
\textbf{WaterCraft-InternVL3-1B} & Real 1-Cam ($448^2$) + Lidar (Cached) & 987.6 & 220 to 260 ms & \textbf{40 to 55 ms} & \textbf{18 to 25 Hz} & \textbf{5.1$\times$} \\
\bottomrule
\end{tabular*}
\vspace{4pt}

\begin{tabular*}{\textwidth}{@{\extracolsep{\fill}}lcccccc@{}}
\toprule
\multicolumn{7}{@{}l}{\textbf{b. Single-stream server NVIDIA A800-80GB latency, effective control rate and peak VRAM footprint}} \\
Model Configuration & Total (M) & Trainable (M) & P50 / P95 (ms)$\downarrow$ & Eff. Rate (Hz)$\uparrow$ & Peak VRAM (GB)$\downarrow$ & Real ADE (m)$\downarrow$ \\
\midrule
\textbf{WaterCraft-Base (SFT)} & 647.6 & 79.8 & 75.1 / 77.5 & 212.9 & 5.89 & 0.309 \\
WaterCraft-Base-RL & 647.6 & 79.8 & 72.4 / 332.9 & 220.8 & 4.99 & 0.368 \\
WaterCraft-DINOv2-S/14 & 648.3 & 80.6 & 90.9 / 198.1 & 176.0 & 5.91 & 0.430 \\
WaterCraft-SigLIP2-B/16 & 712.3 & 144.5 & 76.3 / 120.0 & 209.6 & 7.24 & 0.436 \\
\textbf{WaterCraft-SmolVLM2-500M} & 556.9 & 61.2 & 119.4 / 203.0 & 134.0 & 3.50 & 0.407 \\
WaterCraft-InternVL3-1B & 987.6 & 53.9 & 249.1 / 286.7 & 64.2 & 5.19 & 0.529 \\
WaterCraft-InternVL3-2B & 2150.2 & 69.9 & 265.7 / 278.0 & 60.2 & 9.70 & 0.491 \\
WaterCraft-Qwen2.5-VL-3B & 3829.7 & 75.1 & 318.3 / 333.8 & 50.3 & 15.81 & 0.575 \\
WaterCraft-InternVL3-8B & 8040.2 & 123.3 & 187.5 / 220.8 & 85.3 & 32.35 & 0.343 \\
BC-Transformer & 630.8 & 63.1 & 51.2 / 169.1 & 312.6 & 5.57 & 0.493 \\
ACT CVAE & 640.1 & 72.3 & 58.9 / 92.9 & 271.9 & 5.75 & 0.752 \\
Diffusion Policy & 637.4 & 69.6 & 251.7 / 489.4 & 63.6 & 5.70 & 0.750 \\
SmolVLA-500M & 546.7 & 51.0 & 213.8 / 344.1 & 74.8 & 3.31 & 0.658 \\
Pi0-InternVL3 & 977.4 & 43.6 & 252.3 / 274.0 & 63.4 & 4.98 & 0.433 \\
OpenVLA-OFT-7B & 7651.2 & 181.4 & 137.8 / 145.0 & 116.1 & 31.61 & 0.780 \\
OpenVLA-7B (Native) & 7640.5 & 170.7 & 789.6 / 857.9 & 20.3 & 31.37 & 0.781 \\
BEVFusion-TransFuser & 610.1 & 42.3 & 54.5 / 168.9 & 293.4 & 5.14 & 0.844 \\
DiffusionDrive & 637.5 & 69.8 & 56.8 / 62.1 & 281.9 & 5.71 & 0.813 \\
LAW & 644.5 & 76.7 & 152.2 / 270.7 & 105.1 & 5.84 & 0.711 \\
VLM + LOS-PID & 954.0 & 20.3 & 227.0 / 242.5 & 70.5 & 4.54 & 0.332 \\
\bottomrule
\end{tabular*}
\end{table}

\clearpage
\section{Extended positioning and comparison of related works}
\label{sec:si_related}

To keep the main technical narrative focused on fluid-coupled modeling and empirical evidence, this appendix section provides a systematic technical positioning of USVDrive v1.0 and WaterCraft across four intersecting research communities (summarized in Table~\ref{tab:si_related_comp}).

\subsection{Maritime surface navigation, disturbance control and aquatic autonomy}
Autonomous surface and underwater vehicles have advanced ocean biogeochemical sampling, dynamic target pursuit, modular aquatic self-reconfiguration, cooperative marine organizations, bioinspired air-deployed sailing and hurricane air-sea drag measurement~\cite{zhang2021system,masmitja2023dynamic,skaugset2025autonomous,zhao2025intelligent,wang2026self,win2026albatross,foltz2026hurricane}. Classical marine guidance and motion control builds on three-degree-of-freedom and six-degree-of-freedom Fossen vessel dynamics~\cite{fossen2021handbook}, where adaptive integral line-of-sight (ILOS) guidance~\cite{fossen2015tcst} and domain-knowledge anti-disturbance control~\cite{zhao2026domain} reject slowly varying currents through observer states or integral sideslip terms. Recent world-model-enhanced reinforcement learning studies extend disturbance-resilient unmanned surface vehicle (USV) tracking under simulated currents~\cite{jin2025unmanned}, while parallel work in aquatic swimmers~\cite{jiao2025sensing,xiong2025chemotactic} and octopus-inspired underwater manipulators~\cite{deldottore2026peripheral} demonstrates that local flow and distributed peripheral sensing enable adaptive control in turbulent fluid media.

A newer wave of marine vision-language research connects natural-language prompts and semantics to maritime platforms, spanning text-guided camera-radar waterway visual grounding (WaterVG~\cite{guan2025watervg} and low-power edge NanoMVG~\cite{guan2025nanomvg}), ASV waterway image captioning and global scene understanding (Da Yu~\cite{guan2026dayu}), language-grounded surface target navigation~\cite{lin2026language}, phase-grounded river vision-language navigation (RiverVLN)~\cite{wu2026rivervln}, world-model-grounded large language model planning near offshore wind farms~\cite{buchholz2026world} and simulated underwater vision-language-action manipulation (USIM and U0)~\cite{gu2025usim}. However, waterway grounding and captioning frameworks address open-loop semantic perception without propulsion control, modular surface navigation stacks sever high-level semantic waypoints from low-level proportional-integral-derivative or line-of-sight controllers, and underwater manipulation frameworks operate over quasi-static local visual targets rather than cross-current transit under severe sun glare. As our matched closed-loop evaluations confirm, memoryless geometric trackers assume zero sideslip and actively cancel proactive up-current bow crabbing over 1.6 s wave-and-gust windows while provoking 0.20 to 0.80 Hz thruster polarity reversals. WaterCraft resolves this decoupling by fusing language intent, degradation-gated perception, proprioceptive fluid inference and closed-loop hydrodynamic reinforcement learning within a unified onboard loop.

\subsection{Maritime multimodal datasets and evaluation benchmarks}
Existing public maritime datasets have driven rapid progress in visual perception, radar fusion and harbour surveillance yet leave embodied closed-loop control unaddressed (Table~\ref{tab:si_related_comp}a). Coastal segmentation benchmarks such as MaSTr1325~\cite{bovcon2019mastr1325} and panoptic LaRS~\cite{zust2023lars} provide dense per-pixel obstacle and horizon labels from single cameras without lidar, language instructions or propulsion logs. Inland and canal multisensor benchmarks including USVInland~\cite{cheng2021usvinland}, Pohang Canal~\cite{chung2023pohangcanal} and WaterScenes~\cite{yao2024waterscenes} pair cameras with lidar, radar or GNSS across calm or sheltered waterways, while WaterVG~\cite{guan2025watervg}, NanoMVG~\cite{guan2025nanomvg} and Da Yu~\cite{guan2026dayu} pioneer text-guided waterway visual grounding and ASV scene captioning on camera-radar streams, and recent 2026 \textit{Scientific Data} releases expand real-world maritime multimodal perception~\cite{wang2026multimodal} and harbour multi-target tracking~\cite{dalhaug2026maritime}. None of these field collections pair controlled multi-stressor hydrodynamic sea states (wind gusts, wave spectra and subsurface currents), natural-language navigation commands, calibrated twin-thruster actuation and a trace-driven closed-loop digital twin for policy benchmarking. Conversely, Virtual RobotX~\cite{bingham2019toward} supplies realistic hydrodynamic simulation but lacks a standardized, large-scale dual-domain dataset pairing 25 sea-state regimes with zero-shot flow-sensorless real-vessel recordings. USVDrive v1.0 fills this gap by uniting 17,093 simulated trajectories and 88 real-waterway voyages (including 10 strictly held-out multi-vessel COLREGs encounters) under five zero-leakage scientific protocols and the 84,632-window HydroArena closed-loop testbed.

\subsection{Visuomotor imitation, vision-language-action models and three-dimensional driving}
Generalist embodied policies have progressed rapidly along three terrestrial axes: visuomotor imitation learning (Behavior Transformers~\cite{shafiullah2022bet}, ACT~\cite{zhao2023act} and Diffusion Policy~\cite{chi2024diffusion}), pretrained vision-language-action models trained on large cross-embodiment corpora (RT-2~\cite{brohan2023rt2}, Open X-Embodiment~\cite{openx2024icra}, Octo~\cite{ghosh2024octo}, OpenVLA~\cite{kim2024openvla}, OpenVLA-OFT~\cite{kim2025openvlaoft}, $\pi_0$~\cite{rss2025_avisionlanguagea}, SmolVLA~\cite{shukor2025smolvla} and UniVLA~\cite{bu2025univla}) and end-to-end autonomous driving planners plus latent world-action models (BEVFusion~\cite{liu2023bevfusion}, TransFuser~\cite{chitta2023transfuser}, DriveVLM~\cite{tian2024drivevlm}, DiffusionDrive~\cite{liao2025diffusiondrive}, OpenDriveVLA~\cite{zhou2026opendrivevla}, World Action Models~\cite{ye2026world}, DriveLaW~\cite{xia2026drivelaw} and VLA-World~\cite{wang2026vlaworld}). Modern backbones spanning self-supervised DINOv2~\cite{oquab2024dinov2}, multilingual SigLIP 2~\cite{tschannen2025siglip2}, BGE-M3~\cite{chen2024bgem3}, InternVL3~\cite{zhu2025internvl3} and Qwen2.5-VL~\cite{bai2025qwen25vl} provide strong visual and semantic priors across these systems.

Three structural assumptions nevertheless break down when terrestrial models move onto deformable water surfaces (Table~\ref{tab:si_related_comp}b). First, bird-eye-view driving architectures~\cite{liu2023bevfusion,chitta2023transfuser,liao2025diffusiondrive} assume a rigid flat road plane and zero-sideslip motion anchors, distorting lidar geometry under wave pitch and roll and collapsing on 242 m flow-sensorless real patrols. Second, autoregressive action tokenizers~\cite{brohan2023rt2,kim2024openvla,zhou2026opendrivevla} incur severe latency and quantization error across continuous twin-thruster channels, whereas isotropic Gaussian diffusion and rectified-flow decoders~\cite{chi2024diffusion,lipman2023flow,liu2023rectified,rss2025_avisionlanguagea,shukor2025smolvla} inject high-frequency actuation chatter that disrupts precision station-keeping. Third, pixel-level or scene-wide latent world models~\cite{ye2026world,xia2026drivelaw,wang2026vlaworld} devote capacity to stochastic sun reflections rather than invisible subsurface forces. WaterCraft addresses all three failure modes via gravity-leveled lidar perception, 11-dimensional optical reliability gating, four-token hydrodynamic encounter rollouts and two-step zero-noise conditional Diffusion Transformer (DiT)~\cite{peebles2023dit} bridging initialized from kinematically and hydrodynamically warped anchors.

\subsection{Proprioceptive fluid inference, physical memory and flow-policy RL}
Privileged teacher-student distillation and rapid motor adaptation in rough-terrain legged locomotion~\cite{lee2020learning,kumar2021rma,miki2022learning} showed that short histories of joint proprioception can infer unmeasured terrain compliance without extra contact sensors. Parallel advances in stratospheric balloon reinforcement learning~\cite{bellemare2020autonomous}, vortical flow-gradient sensing~\cite{jiao2025sensing} and bioinspired hydrodynamic sensors~\cite{park2026bioinspired} established that local flow awareness is decisive in advective fluids. HydroFieldObserver brings these two traditions together on flow-sensorless boats by training a causal hull-residual encoder with 50\% masked neural Kalman fusion~\cite{kalman1960new}, heteroscedastic aleatoric uncertainty heads~\cite{kendall2017uncertainties} and differentiable one-step Fossen consistency~\cite{fossen2021handbook}. To sustain inferred currents and visual landmarks across multi-second sun-glare blackouts without turning-frame aliasing or stale-prior poisoning, HydroMemory rotates priors into earth-fixed coordinates governed by heterogeneous Ornstein-Uhlenbeck half-lives~\cite{uhlenbeck1930brownian}, Bayesian visual admission, Mahalanobis regime-shift resetting and hard signal-to-noise truncation. Finally, whereas behavioral cloning under-compensates out-of-distribution cross-currents, Stage-2 ReinFlow-GRPO adapts group-relative policy optimization~\cite{shao2024deepseekmath} and online flow-matching reinforcement learning~\cite{zhang2025reinflow} to convert our two-step deterministic bridge into a bounded four-step stochastic Markov chain with closed-form step-wise KL anchoring against a crab-angle-exempt maritime safety reward, discovering emergent bow crabbing while retaining 12 to 16 ms TensorRT FP16 onboard execution.

\begin{table}[t]
\caption{\textbf{Systematic comparison of USVDrive v1.0 and WaterCraft against prior maritime datasets and embodied navigation frameworks.} Panel \textbf{a} compares representative maritime datasets across sensing, hydrodynamic forcing, language and closed-loop control. Panel \textbf{b} compares embodied policy families across air-water physics coupling, actuation smoothness and onboard real-time deployment.}
\label{tab:si_related_comp}
\fontsize{5.8}{7.6}\selectfont
\setlength{\tabcolsep}{1.0pt}
\begin{tabular*}{\textwidth}{@{\extracolsep{\fill}}lcccccc@{}}
\toprule
\multicolumn{7}{@{}l}{\textbf{a. Comparison of USVDrive v1.0 against representative maritime datasets and benchmarks}} \\
Dataset & Domain & Sensors & Sea-State & Language & Actuation & Arena \\
\midrule
MaSTr1325~\cite{bovcon2019mastr1325} & Real coastal & RGB & Natural & No & No & No \\
USVInland~\cite{cheng2021usvinland} & Real inland & RGB/Lidar/Radar & Calm/rain & No & No & No \\
Pohang Canal~\cite{chung2023pohangcanal} & Real canal & RGB/IR/Lidar/Rad & Sheltered & No & No & No \\
LaRS~\cite{zust2023lars} & Real water & RGB panoptic & Natural & No & No & No \\
WaterScenes~\cite{yao2024waterscenes} & Real inland & RGB/4D Radar & Natural & No & No & No \\
WaterVG/Da Yu~\cite{guan2025watervg,guan2026dayu} & Real inland & RGB/4D Radar & Natural & Perc. text & No & No \\
Wang et al.~\cite{wang2026multimodal} & Real coastal & Multimodal perc. & Natural & No & No & No \\
Dalhaug et al.~\cite{dalhaug2026maritime} & Real harbour & RGB/Lidar/Rad/AIS & Harbour & No & No & No \\
USIM~\cite{gu2025usim} & Sim AUV & RGB/Depth & Underwater & Yes & 6-DoF AUV & Sim tasks \\
\textbf{USVDrive v1.0} & \textbf{Sim+Real USV} & \textbf{RGB/Dep/Lidar/IMU} & \textbf{25 states} & \textbf{16,121} & \textbf{Thrust/PWM} & \textbf{HydroArena} \\
\midrule
\multicolumn{7}{@{}l}{\textbf{b. Comparison of WaterCraft against embodied policy and marine control paradigms}} \\
Method Family & Examples & Wave-Level & Blind Fluid & Geo Mem & Flow+RL & Edge 10 Hz \\
\midrule
Marine Control & ILOS~\cite{fossen2015tcst}, Zhao~\cite{zhao2026domain} & N/A & Observer & No & No & Yes \\
Marine VLM+PID & Lin~\cite{lin2026language}, RiverVLN~\cite{wu2026rivervln} & No & No & Phase & No & Partial \\
Imitation & ACT~\cite{zhao2023act}, DiffPol~\cite{chi2024diffusion} & No & No & No & No & Yes \\
Terrestrial VLA & OpenVLA~\cite{kim2024openvla}, $\pi_0$~\cite{rss2025_avisionlanguagea} & No & No & No & No & Partial \\
3D Drive/WAM & BEVFusion~\cite{liu2023bevfusion}, DriveLaW~\cite{xia2026drivelaw} & Flat road & No & No & No & Yes \\
Cloud Models & Gemini-4, Claude-5.5 & No & Prompt & No & No & No ($>10$ s) \\
\textbf{WaterCraft} & \textbf{This study} & \textbf{Grav.+Gate} & \textbf{HydroObs} & \textbf{HydroMem} & \textbf{2-step+GRPO} & \textbf{12 to 16 ms} \\
\bottomrule
\end{tabular*}
\end{table}

\clearpage
\section{Fine-grained per-task generalization and held-out real multi-vessel COLREGs encounters}
\label{sec:si_pertask_encounters}

\subsection{Stratified per-task evaluation protocol across all 17 USVDrive task categories}
\begin{figure}[t]
\centering
\includegraphics[width=\textwidth]{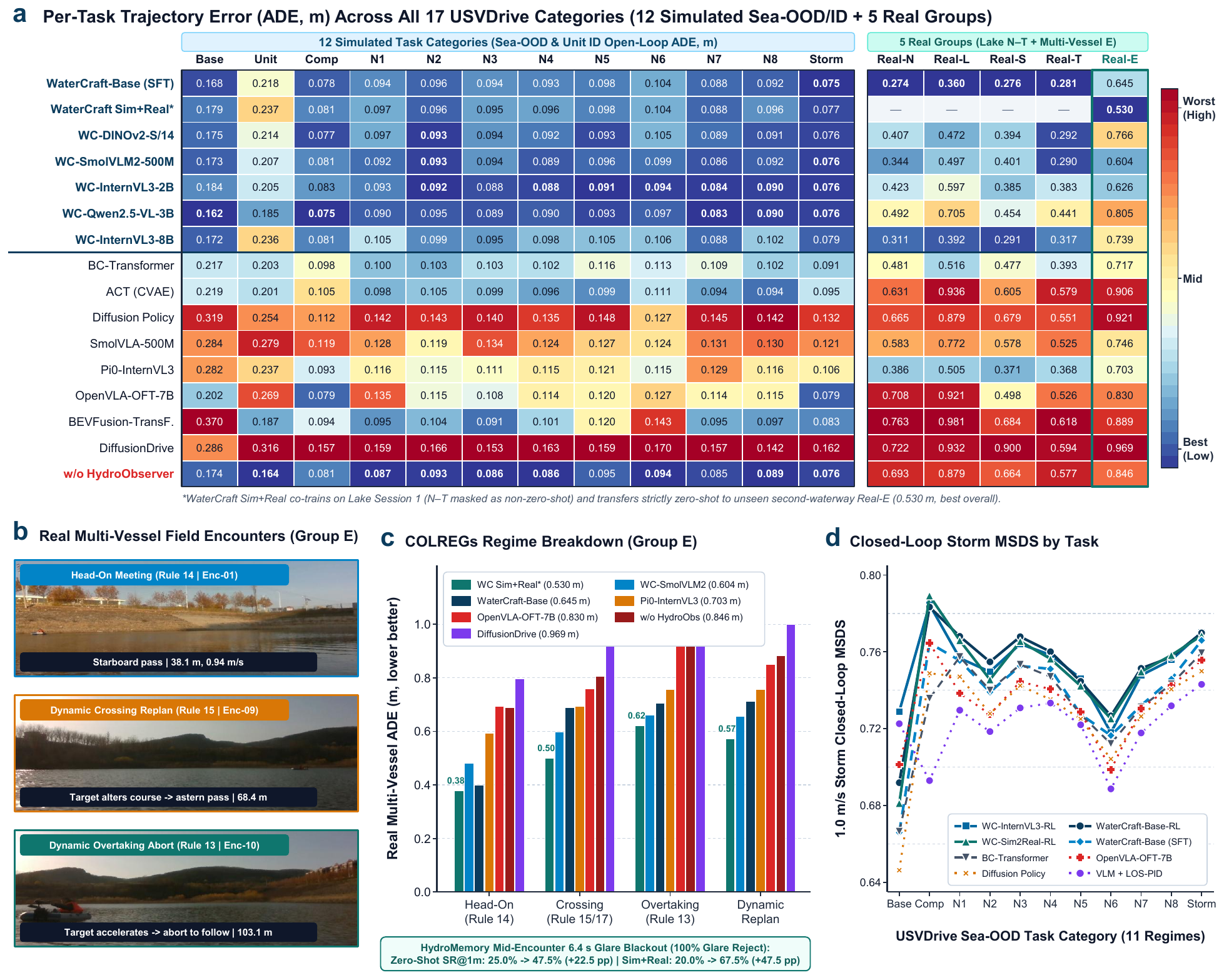}
\caption{\textbf{Fine-grained generalization across all 17 USVDrive task categories and held-out real multi-vessel COLREGs encounters.} \textbf{a}, Open-loop SE(2) average displacement error (ADE, m) across 16 primary policies spanning all 12 simulated task categories (Sea-OOD regimes plus Unit ID) and all five real-waterway groups (inland lake Groups N, L, S and T plus held-out second-waterway multi-vessel COLREGs Group E, highlighted in teal). \textbf{b}, Representative forward camera frames from Group E field encounters spanning head-on meeting (Rule 14), dynamic crossing course-change replanning amid glare (Rule 15) and dynamic overtaking acceleration abort-to-follow (Rule 13). \textbf{c}, Real multi-vessel encounter ADE decomposed across head-on, crossing, overtaking and dynamic replanning regimes alongside the HydroMemory 6.4 s mid-encounter glare blackout rescue summary. \textbf{d}, Closed-loop 1.0 m/s storm MSDS profiles across all 11 Sea-OOD simulated task categories.}
\label{fig:si_pertask_encounters}
\end{figure}

To verify that headline aggregate metrics do not mask specialized failure modes across contrasting maritime skills, we evaluate all 27 converged 16-step checkpoints uniformly across every task partition in USVDrive v1.0 (12 simulated task categories plus five real-waterway operational groups, Fig.~\ref{fig:si_pertask_encounters}a,d and Table~\ref{tab:si_pertask_all}). To keep full 27-model closed-loop evaluation computationally balanced while preserving exact parity across every policy, simulated per-task evaluation applies deterministic MD5-hashed stratification selecting 25 episodes per task-and-split cell (275 in-distribution episodes spanning 3,388 windows across all 12 simulated tasks and 275 triple-stressor Sea-OOD episodes spanning 4,680 windows across all 11 Sea-OOD task categories at stride 70, evaluated in both open-loop and 3.2 s closed-loop HydroArena). All 52 held-out inland-lake test episodes (Groups N, L, S and T, 1,472 windows at stride 20) and all 10 held-out second-waterway real multi-vessel COLREGs encounter episodes (Group E, 286 windows at stride 20) are evaluated in full without subsampling.

Across all 12 simulated task categories (Fig.~\ref{fig:si_pertask_encounters}a,d and Table~\ref{tab:si_pertask_all}), supervised WaterCraft models outperform every competing paradigm in open-loop tracking, while WaterCraft variants sweep all 11 Sea-OOD columns of 1.0 m/s closed-loop storm MSDS (100\% column dominance). On human-teleoperated base channel and multi-vessel encounter corridors under triple-stressor night-fog-wave forcing (Base), WaterCraft-Qwen2.5-VL-3B achieves 0.162 m and WaterCraft-Base achieves 0.168 m ADE compared to 0.202 m for OpenVLA-OFT-7B, 0.217 m for BC-Transformer, 0.286 m for DiffusionDrive and 0.370 m for BEVFusion-TransFuser, while WaterCraft-InternVL3-2B leads N2 (0.092 m) and N5 (0.091 m), WaterCraft-Qwen2.5-VL-3B leads Composite (0.075 m) and N7 (0.083 m) and WaterCraft-Base leads Storm (0.075 m). Notably, ablating HydroFieldObserver retains slightly lower open-loop ADE on several simulation tasks only because it omits fluid-inference supervision, yet loses storm closed-loop safety (0.735 macro mean) and collapses severely under real-waterway transfer (+147\% lake ADE and +31\% multi-vessel encounter ADE). Inside 1.0 m/s closed-loop cross-currents, ReinFlow-GRPO WaterCraft variants sweep the top three 11-task macro means (WaterCraft-InternVL3-RL at 0.753, WaterCraft-Base-RL at 0.752 and WaterCraft-Sim2Real-RL at 0.750 versus 0.582 to 0.734 across all competing baselines), with WaterCraft-InternVL3-RL leading dense base encounters (0.729) and harbour docking N5 (0.746), WaterCraft-Base-RL leading N1 (0.768), N2 (0.755), N3 (0.768), N4 (0.760) and N7 (0.751), WaterCraft-Sim2Real-RL leading Composite (0.789) and N8 (0.758), WaterCraft-DINOv2 leading station-keeping N6 (0.728) and WaterCraft-Qwen2.5-VL-3B leading Storm transit (0.772).

\begin{table}[p]
\caption{\textbf{Complete 27-model per-task generalization across all 12 simulated USVDrive v1.0 task categories.} Panel \textbf{a} reports stratified open-loop SE(2) average displacement error (ADE, m, lower is better) across all 11 Sea-OOD task categories plus in-distribution Unit quantitative maneuvers (25 episodes per task-and-split cell, 3,388 ID and 4,680 Sea-OOD windows). Panel \textbf{b} reports 32-step (3.2 s) HydroArena closed-loop 1.0 m/s storm MSDS (higher is better) across all 11 Sea-OOD task categories alongside the unweighted 11-task macro mean. Best values per column are highlighted in bold.}
\label{tab:si_pertask_all}
\fontsize{5.0}{5.9}\selectfont
\renewcommand{\arraystretch}{0.88}
\setlength{\tabcolsep}{0.6pt}
\begin{tabular*}{\textwidth}{@{\extracolsep{\fill}}lcccccccccccc@{}}
\toprule
\multicolumn{13}{@{}l}{\textbf{a. Open-loop trajectory error (ADE, m, $\downarrow$) across all 12 simulated task categories}} \\
Model Configuration & Base & Unit & Comp & N1 & N2 & N3 & N4 & N5 & N6 & N7 & N8 & Storm \\
\midrule
\textbf{WaterCraft-Base (SFT)} & 0.168 & 0.218 & 0.078 & 0.094 & 0.096 & 0.094 & 0.093 & 0.098 & 0.104 & 0.088 & 0.092 & \textbf{0.075} \\
\textbf{WaterCraft-Base-RL} & 0.237 & 0.309 & 0.165 & 0.166 & 0.172 & 0.151 & 0.150 & 0.151 & 0.180 & 0.144 & 0.136 & 0.180 \\
WC-Sim2Real ($k=36$) & 0.179 & 0.237 & 0.081 & 0.097 & 0.096 & 0.095 & 0.096 & 0.098 & 0.104 & 0.088 & 0.096 & 0.077 \\
\textbf{WC-Sim2Real-RL} & 0.280 & 0.304 & 0.136 & 0.146 & 0.153 & 0.153 & 0.143 & 0.146 & 0.166 & 0.128 & 0.130 & 0.164 \\
WaterCraft-Base (Pilot v1) & 0.220 & 0.277 & 0.100 & 0.113 & 0.116 & 0.117 & 0.118 & 0.117 & 0.127 & 0.116 & 0.121 & 0.105 \\
WaterCraft-DINOv2-S/14 & 0.175 & 0.214 & 0.077 & 0.097 & 0.093 & 0.094 & 0.092 & 0.093 & 0.105 & 0.089 & 0.091 & 0.076 \\
WaterCraft-SigLIP2-B/16 & 0.168 & 0.211 & 0.080 & 0.101 & 0.099 & 0.094 & 0.096 & 0.101 & 0.108 & 0.090 & 0.097 & 0.078 \\
WC-SmolVLM2-500M & 0.173 & 0.207 & 0.081 & 0.092 & 0.093 & 0.094 & 0.089 & 0.096 & 0.099 & 0.086 & 0.092 & 0.076 \\
WaterCraft-InternVL3-1B & 0.175 & 0.226 & 0.083 & 0.098 & 0.096 & 0.092 & 0.093 & 0.096 & 0.102 & 0.087 & 0.095 & 0.076 \\
WaterCraft-InternVL3-RL & 0.318 & 0.299 & 0.163 & 0.149 & 0.151 & 0.142 & 0.153 & 0.147 & 0.166 & 0.139 & 0.142 & 0.156 \\
WaterCraft-InternVL3-2B & 0.184 & 0.205 & 0.083 & 0.093 & \textbf{0.092} & 0.088 & 0.088 & \textbf{0.091} & 0.094 & 0.084 & 0.090 & 0.076 \\
\textbf{WC-Qwen2.5-VL-3B} & \textbf{0.162} & 0.185 & \textbf{0.075} & 0.090 & 0.095 & 0.089 & 0.090 & 0.093 & 0.097 & \textbf{0.083} & 0.090 & 0.076 \\
WaterCraft-InternVL3-8B & 0.172 & 0.236 & 0.081 & 0.105 & 0.099 & 0.095 & 0.098 & 0.105 & 0.106 & 0.088 & 0.102 & 0.079 \\
\midrule
w/o FluidDriftRollout & 0.176 & 0.230 & 0.082 & 0.097 & 0.096 & 0.094 & 0.096 & 0.098 & 0.104 & 0.088 & 0.097 & 0.078 \\
w/o DegGate \& Gravity & 0.177 & 0.216 & 0.081 & 0.093 & 0.093 & 0.091 & 0.093 & 0.098 & 0.103 & 0.089 & 0.094 & 0.079 \\
w/o HydroFieldObserver & 0.174 & \textbf{0.164} & 0.081 & \textbf{0.087} & 0.093 & \textbf{0.086} & \textbf{0.086} & 0.095 & \textbf{0.094} & 0.085 & \textbf{0.089} & 0.076 \\
\midrule
BC-Transformer & 0.217 & 0.203 & 0.098 & 0.100 & 0.103 & 0.103 & 0.102 & 0.116 & 0.113 & 0.109 & 0.102 & 0.091 \\
ACT CVAE & 0.219 & 0.201 & 0.105 & 0.098 & 0.105 & 0.099 & 0.096 & 0.099 & 0.111 & 0.094 & 0.094 & 0.095 \\
Diffusion Policy & 0.319 & 0.254 & 0.112 & 0.142 & 0.143 & 0.140 & 0.135 & 0.148 & 0.127 & 0.145 & 0.142 & 0.132 \\
SmolVLA-500M & 0.284 & 0.279 & 0.119 & 0.128 & 0.119 & 0.134 & 0.124 & 0.127 & 0.124 & 0.131 & 0.130 & 0.121 \\
Pi0-InternVL3 & 0.282 & 0.237 & 0.093 & 0.116 & 0.115 & 0.111 & 0.115 & 0.121 & 0.115 & 0.129 & 0.116 & 0.106 \\
OpenVLA-7B (Native) & 0.431 & 1.098 & 0.875 & 1.357 & 1.669 & 1.380 & 1.205 & 1.350 & 1.397 & 1.297 & 1.336 & 1.623 \\
OpenVLA-OFT-7B & 0.202 & 0.269 & 0.079 & 0.135 & 0.115 & 0.108 & 0.114 & 0.120 & 0.127 & 0.114 & 0.115 & 0.079 \\
BEVFusion-TransFuser & 0.370 & 0.187 & 0.094 & 0.095 & 0.104 & 0.091 & 0.101 & 0.120 & 0.143 & 0.095 & 0.097 & 0.083 \\
DiffusionDrive & 0.286 & 0.316 & 0.157 & 0.159 & 0.166 & 0.153 & 0.163 & 0.159 & 0.170 & 0.157 & 0.142 & 0.162 \\
LAW (Latent Action) & 0.298 & 0.224 & 0.122 & 0.119 & 0.111 & 0.110 & 0.110 & 0.121 & 0.129 & 0.119 & 0.108 & 0.098 \\
VLM + LOS-PID (Mod.) & 0.772 & 0.530 & 0.329 & 0.381 & 0.386 & 0.358 & 0.387 & 0.390 & 0.377 & 0.371 & 0.384 & 0.365 \\
\bottomrule
\end{tabular*}
\vspace{4pt}

\begin{tabular*}{\textwidth}{@{\extracolsep{\fill}}lcccccccccccc@{}}
\toprule
\multicolumn{13}{@{}l}{\textbf{b. Closed-loop 1.0 m/s storm MSDS ($\uparrow$) across all 11 Sea-OOD simulated task categories}} \\
Model Configuration & Base & Comp & N1 & N2 & N3 & N4 & N5 & N6 & N7 & N8 & Storm & Mean \\
\midrule
\textbf{WaterCraft-Base (SFT)} & 0.666 & 0.765 & 0.756 & 0.739 & 0.753 & 0.751 & 0.727 & 0.716 & 0.732 & 0.746 & 0.766 & 0.738 \\
\textbf{WaterCraft-Base-RL} & 0.692 & 0.783 & \textbf{0.768} & \textbf{0.755} & \textbf{0.768} & \textbf{0.760} & 0.745 & 0.727 & \textbf{0.751} & 0.757 & 0.770 & \textbf{0.752} \\
WC-Sim2Real ($k=36$) & 0.669 & 0.764 & 0.757 & 0.744 & 0.754 & 0.749 & 0.729 & 0.718 & 0.735 & 0.747 & 0.762 & 0.739 \\
\textbf{WC-Sim2Real-RL} & 0.681 & \textbf{0.789} & 0.766 & 0.746 & 0.766 & 0.756 & 0.742 & 0.725 & 0.750 & \textbf{0.758} & 0.768 & 0.750 \\
WaterCraft-Base (Pilot v1) & 0.667 & 0.717 & 0.749 & 0.730 & 0.743 & 0.738 & 0.723 & 0.710 & 0.723 & 0.737 & 0.749 & 0.726 \\
WaterCraft-DINOv2-S/14 & 0.669 & 0.767 & 0.762 & 0.750 & 0.757 & 0.754 & 0.736 & \textbf{0.728} & 0.739 & 0.750 & 0.771 & 0.744 \\
WaterCraft-SigLIP2-B/16 & 0.668 & 0.763 & 0.763 & \textbf{0.755} & 0.758 & 0.753 & 0.737 & 0.718 & 0.738 & 0.750 & 0.770 & 0.743 \\
WC-SmolVLM2-500M & 0.671 & 0.756 & 0.764 & 0.745 & 0.758 & 0.754 & 0.734 & 0.718 & 0.735 & 0.749 & 0.765 & 0.741 \\
WaterCraft-InternVL3-1B & 0.713 & 0.740 & 0.749 & 0.741 & 0.751 & 0.753 & 0.735 & 0.710 & 0.735 & 0.747 & 0.760 & 0.739 \\
WaterCraft-InternVL3-RL & \textbf{0.729} & 0.785 & 0.757 & 0.750 & 0.764 & 0.758 & \textbf{0.746} & 0.718 & 0.748 & 0.756 & 0.770 & \textbf{0.753} \\
WaterCraft-InternVL3-2B & 0.718 & 0.741 & 0.754 & 0.749 & 0.759 & 0.755 & 0.742 & 0.711 & 0.741 & 0.750 & 0.765 & 0.744 \\
\textbf{WC-Qwen2.5-VL-3B} & 0.709 & 0.765 & 0.755 & 0.749 & 0.760 & 0.755 & \textbf{0.746} & 0.715 & 0.741 & 0.754 & \textbf{0.772} & 0.747 \\
WaterCraft-InternVL3-8B & 0.715 & 0.744 & 0.745 & 0.735 & 0.750 & 0.747 & 0.735 & 0.706 & 0.735 & 0.749 & 0.757 & 0.738 \\
\midrule
w/o FluidDriftRollout & 0.667 & 0.762 & 0.759 & 0.742 & 0.752 & 0.751 & 0.730 & 0.721 & 0.732 & 0.746 & 0.765 & 0.739 \\
w/o DegGate \& Gravity & 0.681 & 0.761 & 0.763 & 0.749 & 0.757 & 0.751 & 0.732 & 0.717 & 0.735 & 0.748 & 0.764 & 0.742 \\
w/o HydroFieldObserver & 0.669 & 0.750 & 0.753 & 0.737 & 0.751 & 0.747 & 0.727 & 0.715 & 0.731 & 0.744 & 0.759 & 0.735 \\
\midrule
BC-Transformer & 0.666 & 0.736 & 0.757 & 0.740 & 0.753 & 0.747 & 0.727 & 0.712 & 0.731 & 0.743 & 0.759 & 0.734 \\
ACT CVAE & 0.644 & 0.681 & 0.751 & 0.731 & 0.743 & 0.743 & 0.724 & 0.713 & 0.729 & 0.742 & 0.753 & 0.723 \\
Diffusion Policy & 0.646 & 0.749 & 0.747 & 0.728 & 0.742 & 0.735 & 0.725 & 0.704 & 0.726 & 0.741 & 0.750 & 0.727 \\
SmolVLA-500M & 0.650 & 0.732 & 0.739 & 0.725 & 0.739 & 0.729 & 0.714 & 0.701 & 0.720 & 0.729 & 0.745 & 0.720 \\
Pi0-InternVL3 & 0.681 & 0.721 & 0.741 & 0.729 & 0.742 & 0.741 & 0.724 & 0.701 & 0.725 & 0.736 & 0.749 & 0.726 \\
OpenVLA-7B (Native) & 0.666 & 0.654 & 0.573 & 0.551 & 0.572 & 0.605 & 0.555 & 0.577 & 0.556 & 0.547 & 0.548 & 0.582 \\
OpenVLA-OFT-7B & 0.701 & 0.765 & 0.738 & 0.727 & 0.744 & 0.741 & 0.729 & 0.699 & 0.730 & 0.742 & 0.756 & 0.734 \\
BEVFusion-TransFuser & 0.654 & 0.757 & 0.752 & 0.735 & 0.748 & 0.743 & 0.728 & 0.714 & 0.735 & 0.743 & 0.755 & 0.733 \\
DiffusionDrive & 0.665 & 0.761 & 0.752 & 0.726 & 0.747 & 0.742 & 0.723 & 0.709 & 0.728 & 0.742 & 0.752 & 0.731 \\
LAW (Latent Action) & 0.663 & 0.737 & 0.749 & 0.730 & 0.746 & 0.743 & 0.719 & 0.706 & 0.722 & 0.734 & 0.754 & 0.728 \\
VLM + LOS-PID (Mod.) & 0.723 & 0.693 & 0.730 & 0.719 & 0.731 & 0.733 & 0.722 & 0.689 & 0.718 & 0.732 & 0.743 & 0.721 \\
\bottomrule
\end{tabular*}
\vspace{3pt}\par\noindent\scriptsize Unit maneuvers appear exclusively in the in-distribution test split (Test-ID), whereas Base, Composite, N1 through N8 and high-wind Storm tasks are evaluated under unseen triple-stressor Sea-OOD forcing. OpenVLA-7B (Native) is evaluated with sim-stride 140 across the identical 25-episode-per-task stratified cells owing to autoregressive token latency.
\end{table}

\subsection{Zero-shot and cross-waterway real multi-vessel COLREGs encounter leaderboard}
Table~\ref{tab:si_real_encounter}a reports complete open-loop, COLREGs-regime and 3.2 s closed-loop HydroArena metrics across all 27 converged 16-step policies on the 10 held-out real multi-vessel COLREGs encounter voyages (Group E, 286 evaluation windows, Fig.~\ref{fig:si_pertask_encounters}b,c). Three consistent physical findings emerge without retraining any model:
\begin{enumerate}
\item \textbf{Positive cross-waterway transfer without single-boat overfitting}: Adapting WaterCraft-Base solely on 36 single-boat inland-lake trajectories (Session 1, zero other vessels and a disjoint geographic site) transfers directly to unseen second-waterway multi-vessel traffic, lowering overall encounter ADE by 18\% from 0.645 m to 0.530 m (0.1831 normalized L1 and $1.8^\circ$ heading MAE, best among all 27 models), while WaterCraft-Sim2Real-RL attains the highest end-to-end SR@1m (54.9\%) and highest end-to-end nominal closed-loop MSDS (0.7776) with 0.019 Hz storm polarity reversals.
\item \textbf{Strict zero-shot resilience and same-backbone isolation}: Trained exclusively in simulation, WaterCraft-SmolVLM2-500M leads strict zero-shot ADE at 0.604 m (cutting error by 19\%, differential thrust error by 38\% from 316.9 to 197.6 N, heading MAE fourfold from $9.4^\circ$ to $2.3^\circ$ and storm ESC reversals sixfold from 0.155 to 0.025 Hz relative to same-backbone SmolVLA-500M), WaterCraft-SigLIP2-B/16 attains the highest closed-loop storm MSDS across all 27 models (0.3338 at 0.016 Hz reversals) and WaterCraft-Base leads strict zero-shot end-to-end SR@1m (46.9\%, 0.645 m ADE, 0.7666 nominal MSDS). All competing end-to-end paradigms collapse to 16.4\% to 25.2\% SR@1m (0.703 to 0.969 m ADE, with OpenVLA-7B at 1.625 m and 1.7\% SR@1m), and noise-initialized Pi0-InternVL3 and Diffusion Policy trigger 0.591 Hz and 0.233 Hz storm polarity reversals. Modular VLM + LOS-PID maintains geometric waypoint proximity (0.570 m ADE, 67.5\% SR@1m) yet incurs 277.3 N differential thrust error (38\% worse than WaterCraft-Base), lower storm MSDS (0.3087) and 0.070 Hz reversals.
\item \textbf{Causal physical ablation hierarchy and COLREGs regime gradient}: Removing FluidDriftRollout raises encounter ADE by 17\% (0.645 to 0.754 m, 27.3\% SR@1m), removing degradation gating and gravity leveling raises error by 20\% (0.777 m, 30.1\% SR@1m) and removing HydroFieldObserver raises error by 31\% (0.846 m, halving SR@1m to 22.0\% and lowering nominal MSDS from 0.7666 to 0.7301). Across all policies, trajectory difficulty increases monotonically with interactive game coupling from head-on meetings (0.378 to 0.400 m) through crossing encounters (0.500 to 0.689 m) and dynamic mid-encounter replanning (0.573 to 0.713 m) to close-range overtaking along the target wake (0.621 to 0.705 m).
\end{enumerate}

\subsection{HydroMemory streaming and mid-encounter optical glare blackout rescue}
Table~\ref{tab:si_real_encounter}b evaluates sequential 1.6 s streaming execution of HydroMemory across all 10 real multi-vessel COLREGs encounters (358 continuous windows) under both nominal continuous sensing and injected 6.4 s mid-encounter optical glare blackouts (40 consecutive blinded chunks coinciding with active crossing, head-on and overtaking phases). Under nominal streaming, HydroMemory improves both zero-shot WaterCraft-Base (0.659 to 0.647 m ADE, 46.7\% to 48.3\% SR@1m) and cross-waterway WaterCraft Sim+Real (0.540 to 0.526 m ADE, 50.3\% to 53.4\% SR@1m) at only +1.2 ms streaming overhead. When 6.4 s optical glare blackouts strike mid-encounter, visual-quality Bayesian admission rejects 100.0\% of corrupted frames and sustains geo-fixed hydrodynamic and scene context across the blinded interval: zero-shot WaterCraft-Base cuts ADE by 27.8\% (0.799 to 0.577 m), lifts SR@1m by 22.5 percentage points (25.0\% to 47.5\%) and cuts differential thrust error from 265.1 to 225.7 N while halving ESC reversals (0.033 to 0.017 Hz). Cross-waterway WaterCraft Sim+Real cuts blackout ADE by 34.1\% (0.714 to 0.471 m) and lifts SR@1m by 47.5 percentage points (20.0\% to 67.5\%) with zero ESC reversals (0.000 Hz).

\begin{table}[h!]
\caption{\textbf{Complete 27-model real multi-vessel COLREGs encounter leaderboard (Group E, 10 unseen second-waterway voyages, 286 windows) and HydroMemory mid-encounter glare blackout streaming.} Panel \textbf{a} disaggregates overall open-loop tracking, propulsion error, COLREGs encounter regimes (Head-On Rule 14, Crossing Rules 15 and 17, Overtaking Rules 13 and 17, and Dynamic Replanning) and 3.2 s HydroArena closed-loop metrics. Panel \textbf{b} reports sequential HydroMemory streaming under nominal continuous operation and 6.4 s mid-encounter glare blackouts.}
\label{tab:si_real_encounter}
\fontsize{5.4}{7.1}\selectfont
\setlength{\tabcolsep}{0.6pt}
\begin{tabular*}{\textwidth}{@{\extracolsep{\fill}}lcccccccccccccc@{}}
\toprule
\multicolumn{15}{@{}l}{\textbf{a. Complete 27-model leaderboard on held-out real multi-vessel COLREGs encounters (Real-E)}} \\
Model Configuration & ADE & FDE & SR@1m & Norm & DiffThr & Hdg & Head- & Cross- & Over- & Dyn. & Nom & NC & Storm & Flip \\
 & (m)$\downarrow$ & (m)$\downarrow$ & (\%)$\uparrow$ & L1$\downarrow$ & (N)$\downarrow$ & ($^\circ$)$\downarrow$ & On$\downarrow$ & ing$\downarrow$ & take$\downarrow$ & Repl.$\downarrow$ & MSDS$\uparrow$ & (\%)$\uparrow$ & MSDS$\uparrow$ & (Hz)$\downarrow$ \\
\midrule
\textbf{WC-Sim2Real ($k=36$)$^*$} & \textbf{0.530} & 0.972 & 51.7 & \textbf{0.1831} & 206.5 & \textbf{1.8} & \textbf{0.378} & \textbf{0.500} & 0.622 & \textbf{0.573} & 0.7751 & 94.1 & 0.3281 & 0.038 \\
\textbf{WC-Sim2Real-RL$^*$} & 0.538 & 0.961 & \textbf{54.9} & 0.1851 & 222.0 & 2.2 & 0.417 & 0.503 & 0.621 & 0.589 & \textbf{0.7776} & 94.1 & 0.3310 & 0.019 \\
\textbf{WaterCraft-Base (SFT)} & 0.645 & 1.161 & 46.9 & 0.2098 & 200.5 & 2.0 & 0.400 & 0.689 & 0.705 & 0.713 & 0.7666 & 94.4 & 0.3284 & 0.016 \\
WaterCraft-Base-RL & 0.628 & 1.254 & 37.4 & 0.2144 & 197.4 & 3.1 & 0.493 & 0.625 & 0.687 & 0.658 & 0.7502 & 92.3 & 0.3331 & 0.016 \\
WaterCraft-Base (Pilot v1) & 0.596 & 1.058 & 50.3 & 0.2507 & 257.2 & 3.2 & 0.636 & 0.653 & \textbf{0.525} & 0.729 & 0.7691 & 96.2 & 0.3213 & 0.131 \\
WaterCraft-DINOv2-S/14 & 0.766 & 1.509 & 29.7 & 0.2159 & 202.3 & 2.1 & 0.620 & 0.730 & 0.861 & 0.847 & 0.7421 & 92.7 & 0.3305 & 0.019 \\
WaterCraft-SigLIP2-B/16 & 0.626 & 1.260 & 40.9 & 0.2114 & 197.5 & 2.4 & 0.385 & 0.665 & 0.690 & 0.692 & 0.7449 & 92.0 & \textbf{0.3338} & 0.016 \\
\textbf{WC-SmolVLM2-500M} & 0.604 & 1.178 & 37.8 & 0.2089 & 197.6 & 2.3 & 0.482 & 0.597 & 0.661 & 0.656 & 0.7637 & 93.7 & 0.3290 & 0.025 \\
WaterCraft-InternVL3-1B & 0.822 & 1.632 & 26.9 & 0.2193 & 199.4 & 2.1 & 0.699 & 0.748 & 0.941 & 0.896 & 0.7507 & 93.4 & 0.3272 & 0.015 \\
WaterCraft-InternVL3-RL & 0.760 & 1.563 & 25.2 & 0.2207 & 197.5 & 2.7 & 0.626 & 0.706 & 0.866 & 0.827 & 0.7513 & 94.4 & 0.3290 & 0.021 \\
WaterCraft-InternVL3-2B & 0.626 & 1.246 & 38.1 & 0.2062 & 195.8 & 2.4 & 0.465 & 0.604 & 0.715 & 0.696 & 0.7639 & 93.4 & 0.3324 & 0.023 \\
WaterCraft-Qwen2.5-VL-3B & 0.805 & 1.615 & 22.7 & 0.2219 & 195.8 & 2.3 & 0.682 & 0.758 & 0.899 & 0.842 & 0.7382 & 92.3 & 0.3305 & 0.015 \\
WaterCraft-InternVL3-8B & 0.739 & 1.438 & 25.9 & 0.2142 & 201.5 & 2.0 & 0.625 & 0.687 & 0.834 & 0.813 & 0.7591 & 94.4 & 0.3267 & \textbf{0.014} \\
\midrule
w/o FluidDriftRollout & 0.754 & 1.469 & 27.3 & 0.2149 & 197.6 & 2.1 & 0.610 & 0.719 & 0.847 & 0.859 & 0.7598 & 94.4 & 0.3271 & 0.015 \\
w/o DegGate \& Gravity & 0.777 & 1.503 & 30.1 & 0.2193 & \textbf{194.2} & 2.2 & 0.577 & 0.716 & 0.917 & 0.859 & 0.7560 & 94.8 & 0.3119 & 0.017 \\
w/o HydroFieldObserver & 0.846 & 1.702 & 22.0 & 0.2227 & 200.9 & 2.2 & 0.690 & 0.806 & 0.949 & 0.884 & 0.7301 & 92.7 & 0.3244 & 0.022 \\
\midrule
BC-Transformer & 0.717 & 1.379 & 23.4 & 0.2233 & 217.2 & 1.9 & 0.528 & 0.715 & 0.797 & 0.803 & 0.7608 & 96.2 & 0.3085 & 0.026 \\
ACT CVAE & 0.906 & 1.824 & 22.7 & 0.2222 & 200.1 & 1.9 & 0.731 & 0.829 & 1.051 & 1.022 & 0.7632 & 96.5 & 0.3083 & 0.036 \\
Diffusion Policy & 0.921 & 1.822 & 16.4 & 0.2355 & 285.1 & 2.8 & 0.733 & 0.870 & 1.047 & 0.972 & 0.7185 & 94.1 & 0.3001 & 0.233 \\
SmolVLA-500M & 0.746 & 1.415 & 31.1 & 0.3051 & 316.9 & 9.4 & 0.557 & 0.601 & 0.961 & 0.938 & 0.7437 & 95.1 & 0.3079 & 0.155 \\
Pi0-InternVL3 & 0.703 & 1.409 & 24.5 & 0.2515 & 416.4 & 2.9 & 0.593 & 0.693 & 0.757 & 0.757 & 0.7035 & 95.5 & 0.2792 & 0.591 \\
OpenVLA-7B (Native) & 1.625 & 3.089 & 1.7 & 0.2999 & 267.0 & 3.4 & 1.848 & 1.675 & 1.487 & 1.399 & 0.6547 & 90.2 & 0.3014 & 0.000$^\dagger$ \\
OpenVLA-OFT-7B & 0.830 & 1.805 & 19.6 & 0.2245 & 200.2 & 2.3 & 0.694 & 0.759 & 0.952 & 0.851 & 0.7423 & 94.1 & 0.3076 & 0.022 \\
BEVFusion-TransFuser & 0.889 & 1.735 & 23.8 & 0.2110 & 197.7 & 2.6 & 0.740 & 0.811 & 1.023 & 0.900 & 0.7452 & 94.8 & 0.3081 & 0.024 \\
DiffusionDrive & 0.969 & 1.913 & 25.2 & 0.2266 & 220.6 & 3.5 & 0.797 & 0.921 & 1.084 & 1.000 & 0.7313 & 93.4 & 0.3055 & 0.069 \\
LAW (Latent Action) & 0.839 & 1.585 & 23.1 & 0.2265 & 241.3 & 2.0 & 0.680 & 0.768 & 0.971 & 0.908 & 0.7502 & \textbf{96.9} & 0.3050 & 0.052 \\
VLM + LOS-PID (Mod.) & 0.570 & \textbf{0.731} & 67.5$^\ddagger$ & 0.2061 & 277.3 & 3.2 & 0.526 & 0.515 & 0.639 & \textbf{0.573} & 0.7802$^\ddagger$ & 96.5 & 0.3087 & 0.070 \\
\bottomrule
\end{tabular*}
\vspace{4pt}

\begin{tabular*}{\textwidth}{@{\extracolsep{\fill}}llcccccc@{}}
\toprule
\multicolumn{8}{@{}l}{\textbf{b. HydroMemory streaming on Real-E (Memoryless / HydroMemory pairs, 358 nominal and 40 glare chunks)}} \\
Policy & Regime & ADE (m)$\downarrow$ & FDE (m)$\downarrow$ & SR@1m (\%)$\uparrow$ & DiffThr (N)$\downarrow$ & Flip (Hz)$\downarrow$ & Glare Rej. \\
\midrule
WaterCraft-Base (ZS) & Nominal (358) & 0.659 / \textbf{0.647} & 1.183 / \textbf{1.153} & 46.7 / \textbf{48.3} & 203.1 / \textbf{202.9} & 0.025 / 0.026 & $-$ \\
WaterCraft-Base (ZS) & 6.4 s Glare (40) & 0.799 / \textbf{0.577} & 1.521 / \textbf{1.060} & 25.0 / \textbf{47.5} & 265.1 / \textbf{225.7} & 0.033 / \textbf{0.017} & \textbf{100.0\%} \\
WC-Sim2Real (Cross-W.) & Nominal (358) & 0.540 / \textbf{0.526} & 0.989 / \textbf{0.956} & 50.3 / \textbf{53.4} & 209.3 / \textbf{208.7} & 0.041 / 0.041 & $-$ \\
WC-Sim2Real (Cross-W.) & 6.4 s Glare (40) & 0.714 / \textbf{0.471} & 1.372 / \textbf{0.868} & 20.0 / \textbf{67.5} & 239.6 / \textbf{237.0} & 0.008 / \textbf{0.000} & \textbf{100.0\%} \\
\bottomrule
\end{tabular*}
\vspace{3pt}\par\noindent\scriptsize $^*$Co-trained on single-boat inland-lake Session 1 ($k = 36$) with zero exposure to the second waterway or real secondary vessels. Bold in Panel a highlights the best end-to-end learning policy. $^{\dagger}$OpenVLA-7B predicts collapsed static thrust outputs (1.7\% SR@1m), yielding 0.000 Hz reversals trivially. $^{\ddagger}$Modular VLM + LOS-PID extrapolates geometric arcs yielding 67.5\% open-loop SR@1m yet suffers 277.3 N differential thrust error, lower storm MSDS (0.3087) and 0.070 Hz reversals.
\end{table}